\documentclass[11pt]{article}

\usepackage[preprint]{acl}

\usepackage{times}
\usepackage{latexsym}
\usepackage[T1]{fontenc}
\usepackage[utf8]{inputenc}
\usepackage{microtype}
\usepackage{inconsolata}
\usepackage{graphicx}

\usepackage{booktabs}
\usepackage{multirow}
\usepackage{amsmath}
\usepackage{comment}
\usepackage{amsfonts, amssymb}
\usepackage{siunitx}
\usepackage{makecell}
\usepackage{xcolor}
\usepackage{adjustbox}
\usepackage{listings}  
\usepackage[most]{tcolorbox}
\usepackage{fontawesome}
\usepackage{hyperref}
\usepackage{simpleicons}

\definecolor{promptframe}{HTML}{B5B4AE}
\definecolor{prompttitle}{HTML}{F1F0EC}
\newtcolorbox{excerptbox}[1]{enhanced, colback=white, colframe=promptframe, boxrule=0.5pt, arc=1.5pt,
  left=4pt, right=4pt, top=3pt, bottom=3pt, toptitle=1.5pt, bottomtitle=1.5pt,
  colbacktitle=prompttitle, coltitle=black, fonttitle=\footnotesize\bfseries, title={#1},
  fontupper=\scriptsize, before upper={\raggedright}}
  
\usepackage[table]{xcolor}
\usepackage{pgf}

\newcommand{\cg}[2]{%
  \ifdim #2pt < 0pt %
    \pgfmathtruncatemacro{\pct}{min(40, max(0, -1 * #2 * 2.67))}%
    \edef\mycol{red!\pct!white}%
    \expandafter\cellcolor\expandafter{\mycol}#1\,\rotatebox[origin=c]{90}{\fontsize{4.5}{5}\selectfont\color{black!75}#2}%
  \else %
    \pgfmathtruncatemacro{\pct}{min(40, max(0, #2 * 2.67))}%
    \edef\mycol{green!\pct!white}%
    \expandafter\cellcolor\expandafter{\mycol}#1\,\rotatebox[origin=c]{90}{\fontsize{4.5}{5}\selectfont\color{black!75}+#2}%
  \fi %
}

\graphicspath{{figures/}}

\newcommand{\cLabel}{\textsc{Label}}
\newcommand{\cVotes}{\textsc{Votes}}
\newcommand{\cTargets}{\textsc{Targets}}
\newcommand{\cDemo}{\textsc{Demographics}}

\title{Guideline Induction from Disagreement for Hate Speech Classification}

\author{Paloma Piot \\
  Information Retrieval Lab \\ CITIC Research Centre \\ Universidade da Coruña \\
  \texttt{paloma.piot@udc.es} \\\And
  Eliseo Bao \\
  Information Retrieval Lab \\ CITIC Research Centre \\ Universidade da Coruña \\
  \texttt{eliseo.bao@udc.es} \\\And
  Javier Parapar \\
  Information Retrieval Lab \\ CITIC Research Centre \\ Universidade da Coruña  \\
  \texttt{javier.parapar@udc.es} \\}

\begin{document}
\maketitle

\begin{abstract}
Large language models (LLMs) can classify hate speech when prompted with a general definition. However, such definitions provide limited guidance for borderline posts on which annotators may disagree. To address this, we propose guideline induction, a method that derives example-grounded classification criteria from annotated posts and uses them in the prompts of LLM classifiers for hate speech classification. We investigate $(a)$ how the choice of induction posts (disagreement, unanimous, or randomly sampled posts) and $(b)$ how the annotation information provided to the guideline writer, including $(i)$ aggregate labels, $(ii)$ individual annotator votes, $(iii)$ target groups, and $(iv)$ annotator demographics, affect the effectiveness of the resulting guidelines. Our results show that induced guidelines improve over zero-shot prompting with a generic hate speech definition. Disagreement posts provide the strongest 80-shot demonstrations, while guidelines induced from these posts and enriched with target-group information perform best for most classifiers. The guidelines also transfer across datasets and platforms and require fewer prompt tokens than few-shot demonstrations, enabling faster inference. Overall, these findings support annotator disagreement as a valuable source for inducing explicit classification criteria that improve hate speech classification across models and datasets, although not in every annotation context. 
\end{abstract}

\noindent\textcolor{red}{\textbf{Content warning:} this paper contains examples of hateful
and offensive language.}

\section{Introduction}

Large language models are increasingly used for zero-shot and few-shot hate speech classification~\cite{plaza-del-arco-etal-2023-respectful,ghorbanpour-etal-2025-prompting}. These approaches typically provide a definition and sometimes labelled examples. Definitions can guide clear cases, but borderline posts are harder: decisions can depend on which targets count, how severe an attack must be, or whether an individual insult constitutes hate speech. Human annotators usually disagree on such cases~\cite{leonardelli-etal-2021-agreeing,sachdeva-etal-2022-measuring,fleisig-etal-2023-majority}. And such disagreement is often treated as a challenge for annotation, yet it may also identify cases that reveal which distinctions a classifier needs to make.

This raises the question of how such distinctions can be incorporated into a classifier’s decisions. Few-shot demonstrations provide labelled examples~\cite{NEURIPS2020_1457c0d6}, while fine-tuning adapts models using labelled data~\cite{antypas-camacho-collados-2023-robust}. However, neither approach inherently makes the criteria for difficult decisions explicit. This motivates our central question: \textit{can contested annotations serve as a useful source for inducing explicit classification criteria?}

\begin{figure*}[t]
  \centering
  \includegraphics[width=\textwidth]{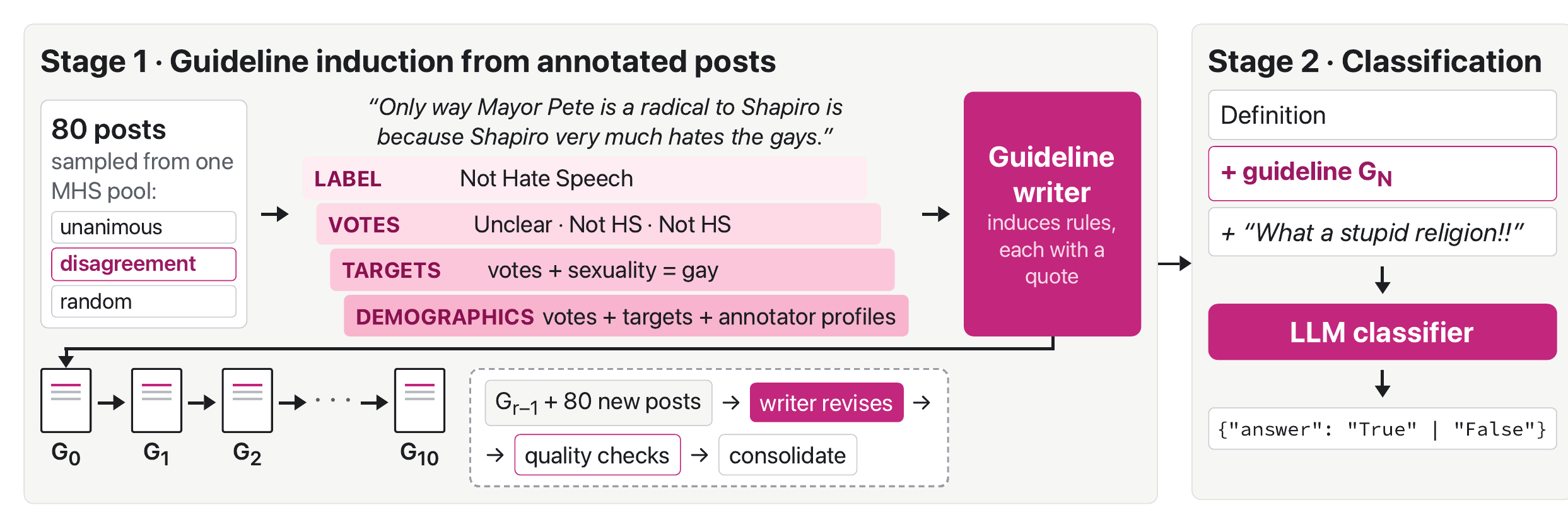}
  \caption{Overview of guideline induction. \textbf{Stage 1:} an LLM induces a seed guideline $G_0$ from 80 posts drawn from an induction pool (disagreement, unanimous or random posts), each accompanied by the annotation information of the context condition, and refines it over 10 rounds of 80 new posts from the same pool. \textbf{Stage 2:} an LLM classifier labels new posts using the definition and the induced guideline.}
  \label{fig:overview}
\end{figure*}

To investigate this, we propose guideline induction, building on task induction~\cite{honovich-etal-2023-instruction}. In this approach, an LLM derives example-grounded criteria from batches of annotated posts, iteratively refines them, and produces a guideline that classifiers use as an annotation policy (method illustrated in Figure~\ref{fig:overview}).
We evaluate guideline induction on the Measuring Hate Speech corpus (MHS)~\cite{sachdeva-etal-2022-measuring}, comparing induction from disagreement, unanimous and randomly sampled posts, and testing four annotation contexts: aggregate labels, individual votes, target groups and annotator demographics. We then assess performance on held-out MHS data and HateXplain~\cite{mathew2021hatexplain}, examine transfer across MHS platforms, and compare classification-time efficiency.

We address four research questions:
\begin{enumerate}
    \item \textbf{RQ1:} \textit{Can guidelines induced from annotated posts improve LLM-based hate speech classification over standard prompting approaches?}
    \item \textbf{RQ2:} \textit{Are posts with annotator disagreement a better source for inducing guidelines than unanimous or randomly sampled posts?}
    \item \textbf{RQ3:} \textit{What types of annotation information are most useful for inducing effective hate speech classification guidelines?}
    \item \textbf{RQ4:} \textit{To what extent do the induced guidelines generalise across corpora and social media platforms?}
\end{enumerate}

Our main contribution is to test whether guidelines induced from posts with annotator disagreement, unanimous annotations, or random samples differ in effectiveness, evaluating them on data containing both agreement and disagreement cases. Induced guidelines improve over zero-shot prompting, including on disagreement posts. Disagreement posts yield the strongest 80-shot demonstrations and, for target-aware guidelines, generally outperform the other induction sources. Overall, the results support disagreement as a useful source for inducing classification criteria, though not for every annotation context. As complementary findings, the induced guidelines transfer across datasets and platforms and use fewer prompt tokens than 80-shot demonstrations, enabling faster classification at inference time.

\section{Related Work}

\paragraph{Hate speech annotation and disagreement.}
Hate speech annotation is characterised by substantial inter-annotator disagreement, which has motivated the release of individual judgements rather than a single aggregated label in several corpora~\cite{sachdeva-etal-2022-measuring,10.1007/978-3-031-08974-9_54,belay-etal-2026-beyond}. Recent perspectivist approaches argue that such disagreement often reflects legitimate differences in interpretation rather than annotation noise, and should therefore be preserved and studied~\cite{prabhakaran-etal-2021-releasing,Frenda2024}. In hate speech and toxicity annotation, judgements vary with annotator demographics, beliefs and social background~\cite{sap-etal-2019-risk,sap-etal-2022-annotators,piot-parapar-2026-self}, and models trained on aggregated labels can inherit the resulting biases~\cite{sap-etal-2019-risk}. Disagreement is particularly common for posts that lie near the boundary between hate speech and offensive language~\cite{sap-etal-2020-social}, as well as for implicit or indirect expressions of hate~\cite{elsherief-etal-2021-latent,10.1371/journal.pone.0221152}. While prior work studies disagreement as a property of annotations or a source of demographic bias, we use it as a signal to identify posts where classifiers need more explicit decision criteria.

\paragraph{LLM-based hate speech classification.}
Recent work has explored large language models as hate speech classifiers in zero-shot and few-shot settings, showing competitive performance across languages and datasets~\cite{plaza-del-arco-etal-2023-respectful,ghorbanpour-etal-2025-prompting}. At the same time, performance depends on how the task is specified in the prompt, including the definition of hate speech provided to the model~\cite{melis-etal-2025-modular}. Different prompting strategies, model choices and contextual information can therefore lead to substantially different classification decisions~\cite{fasching-lelkes-2025-model,piot-parapar-2025-decoding}. Whereas prior work improves classification by refining prompts or supplying richer predefined definitions, we induce decision criteria directly from annotated cases and use them as an annotation policy for classification. 

\paragraph{Instruction and guideline induction.}
\citet{honovich-etal-2023-instruction} show that LLMs can induce task instructions from a small set of input-output examples. Related work has also explored automatically generating or optimising prompts for a given task~\cite{zhou-etal-2023-context,pryzant-etal-2023-automatic,ghorbanpour-etal-2025-prompting}. Our approach differs in both the source and the purpose of the induced text: rather than optimising a prompt, we use annotated posts to induce explicit classification criteria. The resulting guideline is then used as an annotation policy by the classifier. 

\section{Method}
\label{sec:method}

Our method has two stages (Figure~\ref{fig:overview}). First, a guideline writer LLM induces a guideline from a pool of annotated posts, and refines it as further batches are processed. The guideline specifies criteria for classifying a post as hate speech. The posts and annotation information provided to the writer vary across induction pools and annotation context conditions. Second, an LLM classifier uses the guideline to classify new posts.

\subsection{Guideline Induction}
\label{sec:prompt}
The induction prompt (Appendix~\ref{app:prompts-induction}) instructs the LLM to derive specific rules from linguistic patterns, recurring forms of expression, and rhetorical tactics. It provides a hate speech definition, 80 annotated posts, and grounding requirements: each criterion must describe a mechanism through which a post may be offensive and be supported by a verbatim example. The resulting guideline follows a fixed structure: a core question, hate and not-hate criteria, key vocabulary, and tricky cases. Conditions with individual votes also include disagreement patterns, vote splits, and hypotheses explaining the disagreement (Figure~\ref{fig:excerpt}).

\begin{figure}[t]
    \centering
    \definecolor{gHate}{HTML}{9E3B3B}\definecolor{gNot}{HTML}{3B7A57}\definecolor{gDis}{HTML}{3F5F8A}
    \newcommand{\gsec}[2]{\par\vspace{2pt}{\color{#1}\textbf{#2}}\par\vspace{0.5pt}}
    \newcommand{\gitem}[1]{\par\hangindent=0.7em\hangafter=1\textbullet\ #1}
    \newcommand{\gquote}[1]{\ \textcolor{black!60}{\textit{``#1''}}}
    \newcommand{\gmore}[1]{\nobreak\hfill\mbox{\textcolor{black!45}{[\ldots#1]}}}
    \begin{excerptbox}{Induced guideline $\cdot$ \cTargets{}}
        \textbf{Core question:} Does the post contain language that is derogatory, discriminatory, or violent towards an individual or group [\ldots]?
        \gsec{gHate}{Hate speech if}
        \gitem{Employs language that promotes segregation or discrimination based on race, ethnicity, or national origin}\gquote{Round up these foreing invaders from mexico and send them back}\gmore{\ 17 more}
        \gsec{gNot}{Not hate speech if}
        \gitem{Contains satire or irony that may be misinterpreted}\gquote{[\ldots] I know you're not a Christian, because Christian women do not dress like h*es.}\gmore{\ 6 more}
        \gsec{gDis}{Annotator disagreement patterns}
        \gitem{The post ``F*ck off h*mos'' received a vote of Hate Speech, Not Hate Speech, Not Hate Speech, indicating disagreement [\ldots] regarding the severity and intent of the language used.}\gmore{}
    \end{excerptbox}
    \caption{Excerpt of the \cTargets{} induced guideline; key vocabulary and tricky cases are omitted.}
    \label{fig:excerpt}
\end{figure}

\subsection{Induction Pools}
\label{sec:pool-def}
We compare three induction pools: (i) \textit{disagreement} posts, for which fewer than 75\% of annotators selected the same response; (ii) \textit{unanimous} posts, for which all annotators agree; and (iii) \textit{random} posts, sampled from the full induction split and therefore including both agreement and disagreement. The induction procedure is otherwise identical across pools. Since unanimous posts contain no disagreement, guidelines induced from them omit sections on vote splits and group-dependent disagreement (Section~\ref{sec:conditions}).

\subsection{Annotation Context Conditions}
\label{sec:conditions}

We define four annotation conditions to assess which information best supports induction.

\paragraph{\cLabel.} Each post is shown with its derived binary label only.

\paragraph{\cVotes.} Each post is shown with every annotator's response (\textit{Hate Speech}, \textit{Unclear}, or \textit{Not Hate Speech}) instead of the aggregate label.

\paragraph{\cTargets.} In addition to the votes, the writer sees the target groups annotators identified for each post (race, religion, national origin, gender, sexuality, age and disability).

\paragraph{\cDemo.} In addition to votes and target groups, the writer sees annotators' self-reported gender, age, race, religion, sexuality, education, income and political ideology. It must explain vote splits in terms of group characteristics and include types of posts on which groups disagree, without judging which group is right.

Differences between conditions reflect both added annotation information and associated sections: disagreement patterns in \cVotes{} and group-dependent cases in \cDemo.

\subsection{Guideline Refinement}
\label{sec:refinement}
We refine each seed guideline (round~0) over 10 rounds, each using 80 previously unseen posts shared across conditions. The writer retains criteria not contradicted by new examples, adds criteria for new patterns with supporting quotes, and narrows or moves contradicted criteria to tricky cases (full details in Appendix~\ref{app:prompts-refinement}). Truncated, repetitive or overlong revisions, and those with an unsupported quote (one not found in the posts shown to the writer), are rejected and regenerated, while revisions with too many criteria are condensed by merging overlapping criteria (more details in Appendix~\ref{app:quality_checks}).

\subsection{Classification}
\label{sec:classification}

In the classification stage, the classifier's user message contains the definition of hate speech (Appendix~\ref{app:prompts-definition}), the induced guideline, the question and the post. The classifier answers in JSON under guided decoding, with a single field (\texttt{\{"answer": "True"|"False"\}}). 

\section{Experimental Setup}
\label{sec:setup}
We use Measuring Hate Speech~\citep{sachdeva-etal-2022-measuring} for induction and in-domain evaluation, and HateXplain~\cite{mathew2021hatexplain} to test transfer to another corpus.

\paragraph{Labels.}

Each MHS annotator answers whether a comment is hate speech with \textit{no}, \textit{unclear} or \textit{yes}. MHS also provides a continuous hate speech score per comment, estimated with an item response theory (IRT) model that accounts for differences in annotator severity~\cite{kennedy2026measuringhatespeechspectrum}. Following the MHS authors, we label a comment as hate speech if its score exceeds $0.5$. This binary label is shown to the writer in \cLabel{} and serves as the gold label.

\paragraph{Disagreement.}
We measure disagreement on the individual responses, not on the IRT score. A comment is classified as a disagreement post if fewer than 75\% of annotators selected the same response. For example, if 3 out of 4 annotators label a comment as \textit{hate} and the fourth labels it \textit{unclear}, the comment is not a disagreement post, since 75\% agree. If only 2 out of 4 label it as \textit{hate}, it is a disagreement post. For the most recurring comments with three annotators, this rule covers any comment on which they did not all agree, such as (\textit{hate}, \textit{hate}, \textit{unclear}).

\paragraph{Induction data.}
We divided comments with at least three annotations into induction and held-out sets. From the 10,764 comments of the induction split, we build the three induction pools: 4,077 disagreement posts (39.1\% hate), 5,904 unanimous posts (19.1\% hate), and all 10,764 comments as random posts (27.9\% hate, 37.9\% disagreement). Their composition is detailed in Table~\ref{tab:pool}.

\paragraph{MHS held-out set.}
The held-out set contains 6,582 comments (27.1\% hate; 3.2 annotators per comment on average), including 2,565 disagreement and 4,017 agreement posts. None is shown to the writer or used as a demonstration.

\paragraph{HateXplain.}

HateXplain contains Twitter and Gab posts (the latter is absent from MHS), each labelled by three annotators as hate speech, offensive or normal. We label a post as hate when at least two annotators choose hate speech, treating offensive as not hate to separate hate from offensive speech as in MHS. This follows the distinction drawn by hate-speech definitions between attacks on people for a protected characteristic and merely offensive language~\cite{Davidson_Warmsley_Macy_Weber_2017}; MHS draws the same line, as its binary label (IRT score $>0.5$) leaves offensive but non-hateful posts below the hate threshold. Excluding 919 posts without a majority label leaves 19,229 posts (30.9\% hate), including 5,296 with disagreement on the binary label.

\paragraph{Models and decoding.}
As guideline writer, we use \textsc{Llama-3.3-70B-Instruct} with 4-bit quantisation, decoding with temperature $0.2$ and top-$p$ $0.9$; Appendix~\ref{app:writers} reports an ablation with five other writers. As classifiers, we use \textsc{Llama-3.1-8B-Instruct}, \textsc{Qwen3-14B}, \textsc{Mistral-Nemo-Instruct-2407} (12B), \textsc{Phi-4-mini-instruct} (3.8B) and \textsc{OLMo-3.1-32B-Instruct}, which we refer to as \textsc{Llama}, \textsc{Qwen}, \textsc{Nemo}, \textsc{Phi} and \textsc{OLMo}. The classifiers decode with temperature $0.2$, top-$p$ $0.9$, top-$k$ $20$, a fixed seed and at most 4,096 output tokens, with Qwen3's thinking mode disabled. Computational resources and estimated emissions are detailed in Appendix~\ref{app:computation}.

\paragraph{Baselines.}
We compare the guidelines with several prompting baselines (prompts in Appendix~\ref{app:prompts}). \textsc{Zero-shot} gives the hate speech definition and the question only. \textsc{$k$-shot} adds $k$ of the 80 seed posts the guidelines were induced from as labelled demonstrations ($k=10,20,\dots,80$, nested subsets; Table~\ref{tab:shots}), of which the main results report \textsc{10-shot} and \textsc{80-shot}. For the unanimous and random pools, we use \textsc{10-shot} and \textsc{80-shot} with that pool's seed posts.

\begin{table*}[t]
  \centering
  \small
  \setlength{\tabcolsep}{3.5pt}
  \begin{adjustbox}{max width=\textwidth}
  \begin{tabular}{l@{\hspace{4pt}}ccc@{\hspace{4pt}}ccc@{\hspace{4pt}}ccc@{\hspace{4pt}}ccc@{\hspace{4pt}}ccc}
\toprule
 & \multicolumn{3}{c}{\textsc{Llama}} & \multicolumn{3}{c}{\textsc{Qwen}} & \multicolumn{3}{c}{\textsc{Nemo}} & \multicolumn{3}{c}{\textsc{Phi}} & \multicolumn{3}{c}{\textsc{OLMo}} \\
\cmidrule(lr){2-4} \cmidrule(lr){5-7} \cmidrule(lr){8-10} \cmidrule(lr){11-13} \cmidrule(lr){14-16}
Condition & All & Agree. & Disagr. & All & Agree. & Disagr. & All & Agree. & Disagr. & All & Agree. & Disagr. & All & Agree. & Disagr. \\
\midrule
Zero-shot & 0.729\hphantom{$^{*\dagger}$} & 0.766\hphantom{$^{*\dagger}$} & 0.641\hphantom{$^{*\dagger}$} & 0.693\hphantom{$^{*\dagger}$} & 0.728\hphantom{$^{*\dagger}$} & 0.598\hphantom{$^{*\dagger}$} & 0.741\hphantom{$^{*\dagger}$} & 0.781\hphantom{$^{*\dagger}$} & 0.655\hphantom{$^{*\dagger}$} & 0.547\hphantom{$^{*\dagger}$} & 0.582\hphantom{$^{*\dagger}$} & 0.413\hphantom{$^{*\dagger}$} & 0.717\hphantom{$^{*\dagger}$} & 0.760\hphantom{$^{*\dagger}$} & 0.620\hphantom{$^{*\dagger}$} \\
\midrule
\multicolumn{16}{l}{\textit{10-shot}} \\
\quad Disagreement posts & \cg{0.659$^{*}$\hphantom{$^{\dagger}$}}{-9.6} & \cg{0.695$^{*}$\hphantom{$^{\dagger}$}}{-9.3} & \cg{0.551$^{*}$\hphantom{$^{\dagger}$}}{-14.0} & \cg{0.733$^{*}$\hphantom{$^{\dagger}$}}{5.8} & \cg{0.775$^{*}$\hphantom{$^{\dagger}$}}{6.5} & \cg{0.645$^{*}$\hphantom{$^{\dagger}$}}{7.9} & \cg{0.738\hphantom{$^{*\dagger}$}}{-0.4} & \cg{0.780\hphantom{$^{*\dagger}$}}{-0.1} & \cg{0.651\hphantom{$^{*\dagger}$}}{-0.6} & \cg{0.711$^{*}$\hphantom{$^{\dagger}$}}{30.0} & \cg{0.751$^{*}$\hphantom{$^{\dagger}$}}{29.0} & \cg{0.610$^{*}$\hphantom{$^{\dagger}$}}{47.7} & \cg{0.758$^{*}$\hphantom{$^{\dagger}$}}{5.7} & \cg{0.805$^{*}$\hphantom{$^{\dagger}$}}{5.9} & \cg{0.677$^{*}$\hphantom{$^{\dagger}$}}{9.2} \\
\quad Unanimous posts & \cg{0.629$^{*\dagger}$}{-13.7} & \cg{0.666$^{*\dagger}$}{-13.1} & \cg{0.506$^{*\dagger}$}{-21.1} & \cg{0.692$^{\dagger}$\hphantom{$^{*}$}}{-0.1} & \cg{0.734$^{\dagger}$\hphantom{$^{*}$}}{0.8} & \cg{0.585$^{\dagger}$\hphantom{$^{*}$}}{-2.2} & \cg{0.741\hphantom{$^{*\dagger}$}}{0.0} & \cg{0.780\hphantom{$^{*\dagger}$}}{-0.1} & \cg{0.658\hphantom{$^{*\dagger}$}}{0.5} & \cg{0.662$^{*\dagger}$}{21.0} & \cg{0.704$^{*\dagger}$}{21.0} & \cg{0.540$^{*\dagger}$}{30.8} & \cg{0.746$^{*\dagger}$}{4.0} & \cg{0.789$^{*\dagger}$}{3.8} & \cg{0.663$^{*}$\hphantom{$^{\dagger}$}}{6.9} \\
\quad Random posts & \cg{0.658$^{*}$\hphantom{$^{\dagger}$}}{-9.7} & \cg{0.693$^{*}$\hphantom{$^{\dagger}$}}{-9.5} & \cg{0.551$^{*}$\hphantom{$^{\dagger}$}}{-14.0} & \cg{0.734$^{*}$\hphantom{$^{\dagger}$}}{5.9} & \cg{0.777$^{*}$\hphantom{$^{\dagger}$}}{6.7} & \cg{0.641$^{*}$\hphantom{$^{\dagger}$}}{7.2} & \cg{0.737\hphantom{$^{*\dagger}$}}{-0.5} & \cg{0.782\hphantom{$^{*\dagger}$}}{0.1} & \cg{0.640\hphantom{$^{*\dagger}$}}{-2.3} & \cg{0.689$^{*\dagger}$}{26.0} & \cg{0.731$^{*\dagger}$}{25.6} & \cg{0.578$^{*\dagger}$}{40.0} & \cg{0.748$^{*\dagger}$}{4.3} & \cg{0.796$^{*}$\hphantom{$^{\dagger}$}}{4.7} & \cg{0.659$^{*\dagger}$}{6.3} \\
\midrule
\multicolumn{16}{l}{\textit{80-shot}} \\
\quad Disagreement posts & \cg{0.720\hphantom{$^{*\dagger}$}}{-1.2} & \cg{0.760\hphantom{$^{*\dagger}$}}{-0.8} & \cg{0.626\hphantom{$^{*\dagger}$}}{-2.3} & \cg{\textbf{0.768}$^{*}$\hphantom{$^{\dagger}$}}{10.8} & \cg{\textbf{0.818}$^{*}$\hphantom{$^{\dagger}$}}{12.4} & \cg{\textbf{0.679}$^{*}$\hphantom{$^{\dagger}$}}{13.5} & \cg{0.767$^{*}$\hphantom{$^{\dagger}$}}{3.5} & \cg{0.807$^{*}$\hphantom{$^{\dagger}$}}{3.3} & \cg{0.685$^{*}$\hphantom{$^{\dagger}$}}{4.6} & \cg{0.710$^{*}$\hphantom{$^{\dagger}$}}{29.8} & \cg{0.750$^{*}$\hphantom{$^{\dagger}$}}{28.9} & \cg{0.616$^{*}$\hphantom{$^{\dagger}$}}{49.2} & \cg{\textbf{0.769}$^{*}$\hphantom{$^{\dagger}$}}{7.3} & \cg{0.810$^{*}$\hphantom{$^{\dagger}$}}{6.6} & \cg{\textbf{0.688}$^{*}$\hphantom{$^{\dagger}$}}{11.0} \\
\quad Unanimous posts & \cg{0.678$^{*\dagger}$}{-7.0} & \cg{0.718$^{*\dagger}$}{-6.3} & \cg{0.568$^{*\dagger}$}{-11.4} & \cg{0.716$^{*\dagger}$}{3.3} & \cg{0.767$^{*\dagger}$}{5.4} & \cg{0.603$^{\dagger}$\hphantom{$^{*}$}}{0.8} & \cg{0.760$^{*}$\hphantom{$^{\dagger}$}}{2.6} & \cg{0.804$^{*}$\hphantom{$^{\dagger}$}}{2.9} & \cg{0.673\hphantom{$^{*\dagger}$}}{2.7} & \cg{0.647$^{*\dagger}$}{18.3} & \cg{0.690$^{*\dagger}$}{18.6} & \cg{0.521$^{*\dagger}$}{26.2} & \cg{0.733$^{*\dagger}$}{2.2} & \cg{0.783$^{*\dagger}$}{3.0} & \cg{0.629$^{\dagger}$\hphantom{$^{*}$}}{1.5} \\
\quad Random posts & \cg{0.683$^{*\dagger}$}{-6.3} & \cg{0.717$^{*\dagger}$}{-6.4} & \cg{0.583$^{*\dagger}$}{-9.0} & \cg{0.729$^{*\dagger}$}{5.2} & \cg{0.772$^{*\dagger}$}{6.0} & \cg{0.635$^{*\dagger}$}{6.2} & \cg{0.739$^{\dagger}$\hphantom{$^{*}$}}{-0.3} & \cg{0.776$^{\dagger}$\hphantom{$^{*}$}}{-0.6} & \cg{0.652$^{\dagger}$\hphantom{$^{*}$}}{-0.5} & \cg{0.697$^{*\dagger}$}{27.4} & \cg{0.739$^{*\dagger}$}{27.0} & \cg{0.590$^{*\dagger}$}{42.9} & \cg{0.720$^{\dagger}$\hphantom{$^{*}$}}{0.4} & \cg{0.765$^{\dagger}$\hphantom{$^{*}$}}{0.7} & \cg{0.617$^{\dagger}$\hphantom{$^{*}$}}{-0.5} \\
\midrule
\multicolumn{16}{l}{\textit{\cLabel{}, $N=10$}} \\
\quad Disagreement posts & \cg{0.728\hphantom{$^{*\dagger}$}}{-0.1} & \cg{0.764\hphantom{$^{*\dagger}$}}{-0.3} & \cg{0.646\hphantom{$^{*\dagger}$}}{0.8} & \cg{0.744$^{*}$\hphantom{$^{\dagger}$}}{7.4} & \cg{0.796$^{*}$\hphantom{$^{\dagger}$}}{9.3} & \cg{0.650$^{*}$\hphantom{$^{\dagger}$}}{8.7} & \cg{0.763$^{*}$\hphantom{$^{\dagger}$}}{3.0} & \cg{0.825$^{*}$\hphantom{$^{\dagger}$}}{5.6} & \cg{0.678\hphantom{$^{*\dagger}$}}{3.5} & \cg{0.696$^{*}$\hphantom{$^{\dagger}$}}{27.2} & \cg{0.740$^{*}$\hphantom{$^{\dagger}$}}{27.1} & \cg{0.589$^{*}$\hphantom{$^{\dagger}$}}{42.6} & \cg{0.744$^{*}$\hphantom{$^{\dagger}$}}{3.8} & \cg{0.812$^{*}$\hphantom{$^{\dagger}$}}{6.8} & \cg{0.644$^{*}$\hphantom{$^{\dagger}$}}{3.9} \\
\quad Unanimous posts & \cg{0.746$^{*\dagger}$}{2.3} & \cg{\underline{0.787}$^{*\dagger}$}{2.7} & \cg{0.664$^{*\dagger}$}{3.6} & \cg{0.738$^{*}$\hphantom{$^{\dagger}$}}{6.5} & \cg{0.791$^{*}$\hphantom{$^{\dagger}$}}{8.7} & \cg{0.645$^{*}$\hphantom{$^{\dagger}$}}{7.9} & \cg{0.761$^{*}$\hphantom{$^{\dagger}$}}{2.7} & \cg{0.822$^{*}$\hphantom{$^{\dagger}$}}{5.2} & \cg{0.677\hphantom{$^{*\dagger}$}}{3.4} & \cg{0.703$^{*\dagger}$}{28.5} & \cg{0.750$^{*\dagger}$}{28.9} & \cg{0.594$^{*}$\hphantom{$^{\dagger}$}}{43.8} & \cg{0.739$^{*}$\hphantom{$^{\dagger}$}}{3.1} & \cg{0.805$^{*}$\hphantom{$^{\dagger}$}}{5.9} & \cg{0.641\hphantom{$^{*\dagger}$}}{3.4} \\
\quad Random posts & \cg{0.723\hphantom{$^{*\dagger}$}}{-0.8} & \cg{0.759\hphantom{$^{*\dagger}$}}{-0.9} & \cg{0.639\hphantom{$^{*\dagger}$}}{-0.3} & \cg{0.726$^{*\dagger}$}{4.8} & \cg{0.772$^{*\dagger}$}{6.0} & \cg{0.630$^{*\dagger}$}{5.4} & \cg{0.765$^{*}$\hphantom{$^{\dagger}$}}{3.2} & \cg{0.814$^{*}$\hphantom{$^{\dagger}$}}{4.2} & \cg{0.686$^{*}$\hphantom{$^{\dagger}$}}{4.7} & \cg{0.684$^{*\dagger}$}{25.0} & \cg{0.724$^{*\dagger}$}{24.4} & \cg{0.577$^{*}$\hphantom{$^{\dagger}$}}{39.7} & \cg{0.741$^{*}$\hphantom{$^{\dagger}$}}{3.3} & \cg{0.789$^{*\dagger}$}{3.8} & \cg{0.654$^{*}$\hphantom{$^{\dagger}$}}{5.5} \\
\midrule
\multicolumn{16}{l}{\textit{\cVotes{}, $N=10$}} \\
\quad Disagreement posts & \cg{0.748$^{*}$\hphantom{$^{\dagger}$}}{2.6} & \cg{\textbf{0.793}$^{*}$\hphantom{$^{\dagger}$}}{3.5} & \cg{0.658\hphantom{$^{*\dagger}$}}{2.7} & \cg{0.745$^{*}$\hphantom{$^{\dagger}$}}{7.5} & \cg{0.796$^{*}$\hphantom{$^{\dagger}$}}{9.3} & \cg{0.646$^{*}$\hphantom{$^{\dagger}$}}{8.0} & \cg{0.772$^{*}$\hphantom{$^{\dagger}$}}{4.2} & \cg{\underline{0.836}$^{*}$\hphantom{$^{\dagger}$}}{7.0} & \cg{0.683$^{*}$\hphantom{$^{\dagger}$}}{4.3} & \cg{0.724$^{*}$\hphantom{$^{\dagger}$}}{32.4} & \cg{0.771$^{*}$\hphantom{$^{\dagger}$}}{32.5} & \cg{0.627$^{*}$\hphantom{$^{\dagger}$}}{51.8} & \cg{0.741$^{*}$\hphantom{$^{\dagger}$}}{3.3} & \cg{0.798$^{*}$\hphantom{$^{\dagger}$}}{5.0} & \cg{0.643$^{*}$\hphantom{$^{\dagger}$}}{3.7} \\
\quad Unanimous posts & \cg{0.736$^{\dagger}$\hphantom{$^{*}$}}{1.0} & \cg{0.773$^{\dagger}$\hphantom{$^{*}$}}{0.9} & \cg{0.651\hphantom{$^{*\dagger}$}}{1.6} & \cg{0.743$^{*}$\hphantom{$^{\dagger}$}}{7.2} & \cg{0.794$^{*}$\hphantom{$^{\dagger}$}}{9.1} & \cg{0.644$^{*}$\hphantom{$^{\dagger}$}}{7.7} & \cg{0.782$^{*}$\hphantom{$^{\dagger}$}}{5.5} & \cg{0.829$^{*}$\hphantom{$^{\dagger}$}}{6.1} & \cg{\underline{0.708}$^{*\dagger}$}{8.1} & \cg{0.667$^{*\dagger}$}{21.9} & \cg{0.714$^{*\dagger}$}{22.7} & \cg{0.541$^{*\dagger}$}{31.0} & \cg{0.746$^{*}$\hphantom{$^{\dagger}$}}{4.0} & \cg{0.799$^{*}$\hphantom{$^{\dagger}$}}{5.1} & \cg{0.655$^{*}$\hphantom{$^{\dagger}$}}{5.6} \\
\quad Random posts & \cg{0.729$^{\dagger}$\hphantom{$^{*}$}}{0.0} & \cg{0.765$^{\dagger}$\hphantom{$^{*}$}}{-0.1} & \cg{0.645\hphantom{$^{*\dagger}$}}{0.6} & \cg{0.745$^{*}$\hphantom{$^{\dagger}$}}{7.5} & \cg{0.794$^{*}$\hphantom{$^{\dagger}$}}{9.1} & \cg{0.652$^{*}$\hphantom{$^{\dagger}$}}{9.0} & \cg{0.778$^{*}$\hphantom{$^{\dagger}$}}{5.0} & \cg{0.827$^{*}$\hphantom{$^{\dagger}$}}{5.9} & \cg{0.706$^{*\dagger}$}{7.8} & \cg{0.712$^{*\dagger}$}{30.2} & \cg{0.755$^{*\dagger}$}{29.7} & \cg{0.610$^{*\dagger}$}{47.7} & \cg{0.742$^{*}$\hphantom{$^{\dagger}$}}{3.5} & \cg{0.800$^{*}$\hphantom{$^{\dagger}$}}{5.3} & \cg{0.648$^{*}$\hphantom{$^{\dagger}$}}{4.5} \\
\midrule
\multicolumn{16}{l}{\textit{\cTargets{}, $N=10$}} \\
\quad Disagreement posts$^{(9)}$ & \cg{\textbf{0.755}$^{*}$\hphantom{$^{\dagger}$}}{3.6} & \cg{\textbf{0.793}$^{*}$\hphantom{$^{\dagger}$}}{3.5} & \cg{\underline{0.678}$^{*}$\hphantom{$^{\dagger}$}}{5.8} & \cg{\underline{0.761}$^{*}$\hphantom{$^{\dagger}$}}{9.8} & \cg{\underline{0.815}$^{*}$\hphantom{$^{\dagger}$}}{12.0} & \cg{\underline{0.667}$^{*}$\hphantom{$^{\dagger}$}}{11.5} & \cg{0.771$^{*}$\hphantom{$^{\dagger}$}}{4.0} & \cg{0.828$^{*}$\hphantom{$^{\dagger}$}}{6.0} & \cg{0.684$^{*}$\hphantom{$^{\dagger}$}}{4.4} & \cg{\textbf{0.753}$^{*}$\hphantom{$^{\dagger}$}}{37.7} & \cg{\textbf{0.804}$^{*}$\hphantom{$^{\dagger}$}}{38.1} & \cg{\textbf{0.662}$^{*}$\hphantom{$^{\dagger}$}}{60.3} & \cg{0.757$^{*}$\hphantom{$^{\dagger}$}}{5.6} & \cg{\underline{0.814}$^{*}$\hphantom{$^{\dagger}$}}{7.1} & \cg{0.661$^{*}$\hphantom{$^{\dagger}$}}{6.6} \\
\quad Unanimous posts & \cg{0.710$^{*\dagger}$}{-2.6} & \cg{0.748$^{*\dagger}$}{-2.3} & \cg{0.616$^{*\dagger}$}{-3.9} & \cg{0.722$^{*\dagger}$}{4.2} & \cg{0.767$^{*\dagger}$}{5.4} & \cg{0.620$^{*\dagger}$}{3.7} & \cg{\textbf{0.790}$^{*\dagger}$}{6.6} & \cg{\textbf{0.838}$^{*}$\hphantom{$^{\dagger}$}}{7.3} & \cg{\textbf{0.716}$^{*\dagger}$}{9.3} & \cg{0.727$^{*\dagger}$}{32.9} & \cg{0.776$^{*\dagger}$}{33.3} & \cg{0.624$^{*\dagger}$}{51.1} & \cg{0.755$^{*}$\hphantom{$^{\dagger}$}}{5.3} & \cg{\underline{0.814}$^{*}$\hphantom{$^{\dagger}$}}{7.1} & \cg{0.658$^{*}$\hphantom{$^{\dagger}$}}{6.1} \\
\quad Random posts & \cg{0.717$^{*\dagger}$}{-1.6} & \cg{0.750$^{*\dagger}$}{-2.1} & \cg{0.633$^{\dagger}$\hphantom{$^{*}$}}{-1.2} & \cg{0.727$^{*\dagger}$}{4.9} & \cg{0.772$^{*\dagger}$}{6.0} & \cg{0.629$^{*\dagger}$}{5.2} & \cg{0.746$^{\dagger}$\hphantom{$^{*}$}}{0.7} & \cg{0.795$^{\dagger}$\hphantom{$^{*}$}}{1.8} & \cg{0.664$^{\dagger}$\hphantom{$^{*}$}}{1.4} & \cg{0.721$^{*\dagger}$}{31.8} & \cg{0.763$^{*\dagger}$}{31.1} & \cg{0.626$^{*\dagger}$}{51.6} & \cg{0.737$^{*\dagger}$}{2.8} & \cg{0.783$^{*\dagger}$}{3.0} & \cg{0.648$^{*}$\hphantom{$^{\dagger}$}}{4.5} \\
\midrule
\multicolumn{16}{l}{\textit{\cDemo{}, $N=10$}} \\
\quad Disagreement posts$^{(9)}$ & \cg{0.726\hphantom{$^{*\dagger}$}}{-0.4} & \cg{0.761\hphantom{$^{*\dagger}$}}{-0.7} & \cg{0.640\hphantom{$^{*\dagger}$}}{-0.2} & \cg{0.727$^{*}$\hphantom{$^{\dagger}$}}{4.9} & \cg{0.776$^{*}$\hphantom{$^{\dagger}$}}{6.6} & \cg{0.628$^{*}$\hphantom{$^{\dagger}$}}{5.0} & \cg{0.756$^{*}$\hphantom{$^{\dagger}$}}{2.0} & \cg{0.800$^{*}$\hphantom{$^{\dagger}$}}{2.4} & \cg{0.672\hphantom{$^{*\dagger}$}}{2.6} & \cg{0.654$^{*}$\hphantom{$^{\dagger}$}}{19.6} & \cg{0.696$^{*}$\hphantom{$^{\dagger}$}}{19.6} & \cg{0.536$^{*}$\hphantom{$^{\dagger}$}}{29.8} & \cg{0.752$^{*}$\hphantom{$^{\dagger}$}}{4.9} & \cg{0.804$^{*}$\hphantom{$^{\dagger}$}}{5.8} & \cg{0.662$^{*}$\hphantom{$^{\dagger}$}}{6.8} \\
\quad Unanimous posts & \cg{0.721\hphantom{$^{*\dagger}$}}{-1.1} & \cg{0.756\hphantom{$^{*\dagger}$}}{-1.3} & \cg{0.633\hphantom{$^{*\dagger}$}}{-1.2} & \cg{0.730$^{*}$\hphantom{$^{\dagger}$}}{5.3} & \cg{0.786$^{*}$\hphantom{$^{\dagger}$}}{8.0} & \cg{0.630$^{*}$\hphantom{$^{\dagger}$}}{5.4} & \cg{0.769$^{*\dagger}$}{3.8} & \cg{0.815$^{*\dagger}$}{4.4} & \cg{0.693$^{*\dagger}$}{5.8} & \cg{\underline{0.742}$^{*\dagger}$}{35.6} & \cg{\underline{0.788}$^{*\dagger}$}{35.4} & \cg{\underline{0.650}$^{*\dagger}$}{57.4} & \cg{0.742$^{*}$\hphantom{$^{\dagger}$}}{3.5} & \cg{0.796$^{*}$\hphantom{$^{\dagger}$}}{4.7} & \cg{0.653$^{*}$\hphantom{$^{\dagger}$}}{5.3} \\
\quad Random posts & \cg{\underline{0.753}$^{*\dagger}$}{3.3} & \cg{\underline{0.787}$^{*\dagger}$}{2.7} & \cg{\textbf{0.679}$^{*\dagger}$}{5.9} & \cg{0.756$^{*\dagger}$}{9.1} & \cg{0.811$^{*\dagger}$}{11.4} & \cg{0.661$^{*\dagger}$}{10.5} & \cg{\underline{0.783}$^{*\dagger}$}{5.7} & \cg{0.832$^{*\dagger}$}{6.5} & \cg{0.705$^{*\dagger}$}{7.6} & \cg{0.722$^{*\dagger}$}{32.0} & \cg{0.763$^{*\dagger}$}{31.1} & \cg{0.630$^{*\dagger}$}{52.5} & \cg{\underline{0.763}$^{*\dagger}$}{6.4} & \cg{\textbf{0.818}$^{*\dagger}$}{7.6} & \cg{\underline{0.679}$^{*}$\hphantom{$^{\dagger}$}}{9.5} \\
\bottomrule
\end{tabular}

  \end{adjustbox}
  \caption{Macro-F1 on the MHS held-out set (all comments, agreement and disagreement subsets) for \textsc{zero-shot}, \textsc{10-shot}, \textsc{80-shot} and the four guidelines ($N=10$), with demonstrations and guidelines induced from, three pools of the induction split: disagreement posts, unanimous posts and random posts. Shading: relative change over \textsc{zero-shot} (in \% of its macro-F1). $^*$: differs from \textsc{zero-shot}; $^\dagger$: differs from the disagreement-post version of the same condition (paired bootstrap, Holm-corrected $p<0.05$). Bold / underlined: best / second best per classifier and subset. $^{(9)}$: the round-9 guideline was used. Results per refinement round are in Table~\ref{tab:main-all}; HateXplain results in Table~\ref{tab:pools-hatexplain}.}
  \label{tab:pools}
\end{table*}

\paragraph{Metrics and significance.}

We report macro-F1 over the hate and not-hate classes. We test each run against \textsc{zero-shot} of the same classifier with a two-sided paired bootstrap test (10,000 resamples of the evaluation posts), and apply a Holm correction over the runs compared for each classifier and subset of posts. We call a difference significant if its corrected $p$-value is below $0.05$. Since RQ2 asks whether disagreement posts are a better source than the alternatives, we test each guideline or demonstration set obtained from unanimous or random posts against its counterpart from disagreement posts, using the same paired bootstrap test and applying a Holm correction over these comparisons for each classifier and subset.

\paragraph{Human assessment.}
Macro-F1 shows whether a guideline helps a classifier, but not whether its criteria are explicit and sound, which is the premise of guideline induction. To check this, three annotators rate each criterion of the \cTargets{} guideline ($N=10$, disagreement posts) against the generic definition of the \textsc{zero-shot} prompt: whether the criterion states a distinction that the definition leaves implicit, whether it can be applied as written, whether its scope is right, and whether its quoted post illustrates it (Appendix~\ref{app:human}).


\section{Results}
\label{sec:results}

We evaluate guideline induction against standard prompting baselines, examining how source posts and annotation information affect its effectiveness. We assess classification improvements, compare guidelines and few-shot demonstrations derived from disagreement, unanimous, and randomly sampled posts, and investigate annotation context, cross-corpus and cross-platform generalisation, and inference costs.

\subsection{Comparison with Prompting Baselines (RQ1)}

Table~\ref{tab:pools} compares the induced guidelines with zero-shot and few-shot prompting on the MHS held-out set, giving next to each score its relative change over \textsc{zero-shot}. It reports results for all three induction pools, allowing us to assess both the overall effectiveness of guideline induction and the extent to which performance depends on the source posts. Across the five classifiers, the strongest guideline settings improve significantly over \textsc{zero-shot}, although the gains vary by classifier and induction setting. The following analysis separates the effect of the induction source from that of the annotation information provided to the guideline writer.

Relative to \textsc{zero-shot}, \textsc{10-shot} with disagreement posts significantly lowers macro-F1 for Llama ($-9.6\%$), does not change it significantly for Nemo ($-0.4\%$), and raises it for Qwen ($+5.8\%$), Phi ($+30.0\%$) and OLMo ($+5.7\%$). It remains below the best guideline induced from disagreement posts for every classifier except OLMo, for which the scores are close (0.758 and 0.757).

\paragraph{Guidelines versus their induction posts.}

A guideline could help only because it passes on the labelled posts it was induced from. We therefore compare each guideline with its own 80 seed posts used as demonstrations (\textsc{80-shot}). Disagreement posts are the strongest demonstrations, outperforming unanimous and random posts for every classifier. The \cTargets{} guideline induced from them is nevertheless the best prompt overall (mean macro-F1 of 0.759 against 0.747 for its \textsc{80-shot}; Table~\ref{tab:targets-vs-shots}), matching or exceeding its demonstrations for four of the five classifiers with about 2.0--2.2k prompt tokens instead of 3.4--3.7k (Section~\ref{sec:efficiency}). Over all four annotation contexts, guidelines outperform their own demonstrations more often for unanimous and random posts (15 and 16 of 20 comparisons) than for disagreement posts (five of 20), whose demonstrations already score highest. Disagreement posts are therefore valuable both as demonstrations and as a source of compact, target-aware criteria.

\begin{table}[!htb]
  \centering
  \small
  \setlength{\tabcolsep}{4pt}
  \begin{adjustbox}{max width=\columnwidth}
  \begin{tabular}{lccc}
    \toprule
    Induction pool & \textsc{80-shot} & \cTargets{} guideline & Guideline $\geq$ \textsc{80-shot} \\
    \midrule
    Disagreement & \textbf{0.747} & \textbf{0.759} & 4 of 5 \\
    Unanimous & 0.707 & 0.741 & 5 of 5 \\
    Random & 0.714 & 0.730 & 5 of 5 \\
    \bottomrule
  \end{tabular}
  \end{adjustbox}
  \caption{Mean macro-F1 over the five classifiers on MHS held-out of \textsc{80-shot} and the \cTargets{} guideline ($N=10$) from the same pool, and the number of classifiers for which the guideline is significantly better or not significantly different.}
  \label{tab:targets-vs-shots}
\end{table}

\subsection{Source of the Induction Posts (RQ2)}
\label{sec:pools}

We next examine whether the source posts affect the effectiveness of the induced criteria (Table~\ref{tab:pools}). We compare disagreement, unanimous, and randomly sampled posts for both guideline induction and \textsc{80-shot} prompting, distinguishing the effect of the source posts from that of the method used to present them to the classifier. Repeating the \cTargets{} induction with three seeds per pool (Appendix~\ref{app:seeds}), disagreement posts remain the best source on average (mean macro-F1 of 0.753, against 0.743) and give the most stable guidelines across runs.

For \textsc{80-shot} prompting, disagreement posts yield the strongest results for all five classifiers on MHS. They significantly outperform random posts for every classifier and unanimous posts for four of the five. The pattern is similar on HateXplain (Table~\ref{tab:pools-hatexplain}), where disagreement-based demonstrations significantly outperform both alternatives for all five classifiers. With only 10 demonstrations, disagreement posts are significantly better than unanimous posts for four classifiers (all except Nemo) and than random posts for Phi and OLMo.

The effect on guideline induction is more dependent on annotation context. For \cTargets{}, guidelines induced from disagreement posts significantly outperform those induced from random posts for all five classifiers, and those induced from unanimous posts for three. Nemo performs better with unanimous posts, while the difference for OLMo is not significant. By contrast, \cDemo{} guidelines perform better when induced from random posts than from disagreement posts for all five classifiers. The results therefore suggest that disagreement is a particularly useful source for demonstrations and for \cTargets{} guidelines, but that its effectiveness depends on the annotation information used during induction. 

Taken together, these comparisons identify disagreement posts as the strongest source for \textsc{80-shot} demonstrations and \cTargets{} guidelines. We therefore use \cTargets{} guidelines induced from disagreement posts as the reference configuration in the following analyses, while noting where the conclusions depend on the induction source.

\subsection{Effect of Annotation Context (RQ3)}
\label{sec:context}

Having established the role of the induction source, we now examine which annotation information best supports guideline induction. We compare \cLabel{}, \cVotes{}, \cTargets{} and \cDemo{}, focusing on guidelines induced from disagreement posts (Table~\ref{tab:pools}; Table~\ref{tab:main-all}).

Within the disagreement-pool experiments, \cTargets{} is the best condition for every classifier. However, the three conditions without demographics are close: at their best round, \cLabel, \cVotes{} and \cTargets{} lie within 1.8 points of each other for Llama, 1.1 for Qwen, 0.8 for Nemo, 2.8 for Phi and 1.6 for OLMo. Knowing which groups annotators identified as targets thus helps most on the borderline posts that guideline induction is intended to address. \cTargets{} is also the most reliable condition in this setting: it is the only one whose refined guidelines ($N=5$ and $N=10$) improve significantly over \textsc{zero-shot} for every classifier on both the full test set and the disagreement subset.

Annotator demographics do not improve performance: \cDemo{} is the weakest condition for most classifiers and, for Llama, never differs significantly from \textsc{zero-shot}. On disagreement posts, \cDemo{} lowers the share of posts predicted as hate for Qwen, Nemo, Phi and OLMo (from 63--91\% with \textsc{zero-shot} to 53--78\%), but not for Llama (66.6\% with both prompts). One possible explanation is that demographic sections describe some groups judging a post as hate and others not, without indicating which judgement to follow. This may inform the writer about annotators but be unhelpful to a classifier that must assign a label. The \cDemo{} guideline is also 45\% longer than \cTargets{} and is the only condition that improves significantly for all five classifiers when induced from random posts, which contain fewer contested posts to explain (Section~\ref{sec:pools}).

\begin{table*}[t]
  \centering
  \small
  \setlength{\tabcolsep}{3.5pt}
  \begin{adjustbox}{max width=\textwidth}
  \begin{tabular}{l@{\hspace{4pt}}ccc@{\hspace{4pt}}ccc@{\hspace{4pt}}ccc@{\hspace{4pt}}ccc@{\hspace{4pt}}ccc}
\toprule
 & \multicolumn{3}{c}{\textsc{Llama}} & \multicolumn{3}{c}{\textsc{Qwen}} & \multicolumn{3}{c}{\textsc{Nemo}} & \multicolumn{3}{c}{\textsc{Phi}} & \multicolumn{3}{c}{\textsc{OLMo}} \\
\cmidrule(lr){2-4} \cmidrule(lr){5-7} \cmidrule(lr){8-10} \cmidrule(lr){11-13} \cmidrule(lr){14-16}
Condition & All & Agree. & Disagr. & All & Agree. & Disagr. & All & Agree. & Disagr. & All & Agree. & Disagr. & All & Agree. & Disagr. \\
\midrule
Zero-shot & 0.666\hphantom{$^{*\dagger}$} & 0.662\hphantom{$^{*\dagger}$} & 0.539\hphantom{$^{*\dagger}$} & 0.641\hphantom{$^{*\dagger}$} & 0.635\hphantom{$^{*\dagger}$} & 0.530\hphantom{$^{*\dagger}$} & 0.681\hphantom{$^{*\dagger}$} & 0.682\hphantom{$^{*\dagger}$} & 0.550\hphantom{$^{*\dagger}$} & 0.458\hphantom{$^{*\dagger}$} & 0.427\hphantom{$^{*\dagger}$} & 0.425\hphantom{$^{*\dagger}$} & 0.660\hphantom{$^{*\dagger}$} & 0.654\hphantom{$^{*\dagger}$} & 0.530\hphantom{$^{*\dagger}$} \\
\midrule
\multicolumn{16}{l}{\textit{80-shot}} \\
\quad Disagreement posts & \cg{0.656$^{*}$\hphantom{$^{\dagger}$}}{-1.5} & \cg{0.651$^{*}$\hphantom{$^{\dagger}$}}{-1.7} & \cg{0.533\hphantom{$^{*\dagger}$}}{-1.1} & \cg{\textbf{0.715}$^{*}$\hphantom{$^{\dagger}$}}{11.5} & \cg{\textbf{0.731}$^{*}$\hphantom{$^{\dagger}$}}{15.1} & \cg{\textbf{0.583}$^{*}$\hphantom{$^{\dagger}$}}{10.0} & \cg{0.727$^{*}$\hphantom{$^{\dagger}$}}{6.8} & \cg{0.741$^{*}$\hphantom{$^{\dagger}$}}{8.7} & \cg{0.587$^{*}$\hphantom{$^{\dagger}$}}{6.7} & \cg{0.648$^{*}$\hphantom{$^{\dagger}$}}{41.5} & \cg{0.642$^{*}$\hphantom{$^{\dagger}$}}{50.4} & \cg{0.536$^{*}$\hphantom{$^{\dagger}$}}{26.1} & \cg{\underline{0.734}$^{*}$\hphantom{$^{\dagger}$}}{11.2} & \cg{\underline{0.748}$^{*}$\hphantom{$^{\dagger}$}}{14.4} & \cg{\underline{0.588}$^{*}$\hphantom{$^{\dagger}$}}{10.9} \\
\quad Unanimous posts & \cg{0.600$^{*\dagger}$}{-9.9} & \cg{0.587$^{*\dagger}$}{-11.3} & \cg{0.491$^{*\dagger}$}{-8.9} & \cg{0.645$^{\dagger}$\hphantom{$^{*}$}}{0.6} & \cg{0.639$^{\dagger}$\hphantom{$^{*}$}}{0.6} & \cg{0.528$^{\dagger}$\hphantom{$^{*}$}}{-0.4} & \cg{0.713$^{*\dagger}$}{4.7} & \cg{0.719$^{*\dagger}$}{5.4} & \cg{0.581$^{*}$\hphantom{$^{\dagger}$}}{5.6} & \cg{0.555$^{*\dagger}$}{21.2} & \cg{0.537$^{*\dagger}$}{25.8} & \cg{0.468$^{*\dagger}$}{10.1} & \cg{0.695$^{*\dagger}$}{5.3} & \cg{0.697$^{*\dagger}$}{6.6} & \cg{0.561$^{*\dagger}$}{5.8} \\
\quad Random posts & \cg{0.615$^{*\dagger}$}{-7.7} & \cg{0.602$^{*\dagger}$}{-9.1} & \cg{0.505$^{*\dagger}$}{-6.3} & \cg{0.668$^{*\dagger}$}{4.2} & \cg{0.667$^{*\dagger}$}{5.0} & \cg{0.546$^{*\dagger}$}{3.0} & \cg{0.675$^{*\dagger}$}{-0.9} & \cg{0.676$^{*\dagger}$}{-0.9} & \cg{0.542$^{\dagger}$\hphantom{$^{*}$}}{-1.5} & \cg{0.629$^{*\dagger}$}{37.3} & \cg{0.618$^{*\dagger}$}{44.7} & \cg{0.523$^{*\dagger}$}{23.1} & \cg{0.692$^{*\dagger}$}{4.8} & \cg{0.694$^{*\dagger}$}{6.1} & \cg{0.556$^{*\dagger}$}{4.9} \\
\midrule
\multicolumn{16}{l}{\textit{\cTargets{}, $N=10$}} \\
\quad Disagreement posts$^{(9)}$ & \cg{\underline{0.694}$^{*}$\hphantom{$^{\dagger}$}}{4.2} & \cg{\underline{0.697}$^{*}$\hphantom{$^{\dagger}$}}{5.3} & \cg{\underline{0.568}$^{*}$\hphantom{$^{\dagger}$}}{5.4} & \cg{0.697$^{*}$\hphantom{$^{\dagger}$}}{8.7} & \cg{0.704$^{*}$\hphantom{$^{\dagger}$}}{10.9} & \cg{0.572$^{*}$\hphantom{$^{\dagger}$}}{7.9} & \cg{0.757$^{*}$\hphantom{$^{\dagger}$}}{11.2} & \cg{\underline{0.780}$^{*}$\hphantom{$^{\dagger}$}}{14.4} & \cg{0.603$^{*}$\hphantom{$^{\dagger}$}}{9.6} & \cg{\textbf{0.700}$^{*}$\hphantom{$^{\dagger}$}}{52.8} & \cg{\textbf{0.711}$^{*}$\hphantom{$^{\dagger}$}}{66.5} & \cg{\textbf{0.585}$^{*}$\hphantom{$^{\dagger}$}}{37.6} & \cg{0.720$^{*}$\hphantom{$^{\dagger}$}}{9.1} & \cg{0.728$^{*}$\hphantom{$^{\dagger}$}}{11.3} & \cg{0.585$^{*}$\hphantom{$^{\dagger}$}}{10.4} \\
\quad Unanimous posts & \cg{0.640$^{*\dagger}$}{-3.9} & \cg{0.632$^{*\dagger}$}{-4.5} & \cg{0.522$^{*\dagger}$}{-3.2} & \cg{0.646$^{\dagger}$\hphantom{$^{*}$}}{0.8} & \cg{0.640$^{\dagger}$\hphantom{$^{*}$}}{0.8} & \cg{0.531$^{\dagger}$\hphantom{$^{*}$}}{0.2} & \cg{\textbf{0.763}$^{*\dagger}$}{12.0} & \cg{\textbf{0.786}$^{*\dagger}$}{15.2} & \cg{\textbf{0.615}$^{*\dagger}$}{11.8} & \cg{0.641$^{*\dagger}$}{40.0} & \cg{0.636$^{*\dagger}$}{48.9} & \cg{0.535$^{*\dagger}$}{25.9} & \cg{0.723$^{*}$\hphantom{$^{\dagger}$}}{9.5} & \cg{0.731$^{*}$\hphantom{$^{\dagger}$}}{11.8} & \cg{0.587$^{*}$\hphantom{$^{\dagger}$}}{10.8} \\
\quad Random posts & \cg{0.648$^{*\dagger}$}{-2.7} & \cg{0.641$^{*\dagger}$}{-3.2} & \cg{0.526$^{*\dagger}$}{-2.4} & \cg{0.666$^{*\dagger}$}{3.9} & \cg{0.663$^{*\dagger}$}{4.4} & \cg{0.549$^{*\dagger}$}{3.6} & \cg{0.733$^{*\dagger}$}{7.6} & \cg{0.747$^{*\dagger}$}{9.5} & \cg{0.586$^{*\dagger}$}{6.5} & \cg{0.668$^{*\dagger}$}{45.9} & \cg{0.669$^{*\dagger}$}{56.7} & \cg{0.547$^{*\dagger}$}{28.7} & \cg{0.717$^{*}$\hphantom{$^{\dagger}$}}{8.6} & \cg{0.724$^{*}$\hphantom{$^{\dagger}$}}{10.7} & \cg{0.576$^{*}$\hphantom{$^{\dagger}$}}{8.7} \\
\midrule
\multicolumn{16}{l}{\textit{\cDemo{}, $N=10$}} \\
\quad Disagreement posts$^{(9)}$ & \cg{0.665\hphantom{$^{*\dagger}$}}{-0.2} & \cg{0.662\hphantom{$^{*\dagger}$}}{0.0} & \cg{0.545\hphantom{$^{*\dagger}$}}{1.1} & \cg{0.677$^{*}$\hphantom{$^{\dagger}$}}{5.6} & \cg{0.679$^{*}$\hphantom{$^{\dagger}$}}{6.9} & \cg{0.552$^{*}$\hphantom{$^{\dagger}$}}{4.2} & \cg{0.718$^{*}$\hphantom{$^{\dagger}$}}{5.4} & \cg{0.728$^{*}$\hphantom{$^{\dagger}$}}{6.7} & \cg{0.572$^{*}$\hphantom{$^{\dagger}$}}{4.0} & \cg{0.572$^{*}$\hphantom{$^{\dagger}$}}{24.9} & \cg{0.555$^{*}$\hphantom{$^{\dagger}$}}{30.0} & \cg{0.492$^{*}$\hphantom{$^{\dagger}$}}{15.8} & \cg{0.723$^{*}$\hphantom{$^{\dagger}$}}{9.5} & \cg{0.733$^{*}$\hphantom{$^{\dagger}$}}{12.1} & \cg{0.586$^{*}$\hphantom{$^{\dagger}$}}{10.6} \\
\quad Unanimous posts & \cg{0.664\hphantom{$^{*\dagger}$}}{-0.3} & \cg{0.660\hphantom{$^{*\dagger}$}}{-0.3} & \cg{0.540\hphantom{$^{*\dagger}$}}{0.2} & \cg{0.680$^{*}$\hphantom{$^{\dagger}$}}{6.1} & \cg{0.682$^{*}$\hphantom{$^{\dagger}$}}{7.4} & \cg{0.550$^{*}$\hphantom{$^{\dagger}$}}{3.8} & \cg{0.742$^{*\dagger}$}{9.0} & \cg{0.757$^{*\dagger}$}{11.0} & \cg{0.600$^{*\dagger}$}{9.1} & \cg{\underline{0.680}$^{*\dagger}$}{48.5} & \cg{\underline{0.683}$^{*\dagger}$}{60.0} & \cg{\underline{0.565}$^{*\dagger}$}{32.9} & \cg{0.722$^{*}$\hphantom{$^{\dagger}$}}{9.4} & \cg{0.730$^{*}$\hphantom{$^{\dagger}$}}{11.6} & \cg{0.587$^{*}$\hphantom{$^{\dagger}$}}{10.8} \\
\quad Random posts & \cg{\textbf{0.695}$^{*\dagger}$}{4.4} & \cg{\textbf{0.699}$^{*\dagger}$}{5.6} & \cg{\textbf{0.573}$^{*\dagger}$}{6.3} & \cg{\underline{0.702}$^{*\dagger}$}{9.5} & \cg{\underline{0.710}$^{*\dagger}$}{11.8} & \cg{\underline{0.575}$^{*\dagger}$}{8.5} & \cg{\underline{0.758}$^{*\dagger}$}{11.3} & \cg{\underline{0.780}$^{*\dagger}$}{14.4} & \cg{\underline{0.607}$^{*\dagger}$}{10.4} & \cg{0.655$^{*\dagger}$}{43.0} & \cg{0.651$^{*\dagger}$}{52.5} & \cg{0.550$^{*\dagger}$}{29.4} & \cg{\textbf{0.743}$^{*\dagger}$}{12.6} & \cg{\textbf{0.762}$^{*\dagger}$}{16.5} & \cg{\textbf{0.604}$^{*\dagger}$}{14.0} \\
\bottomrule
\end{tabular}

  \end{adjustbox}
  \caption{Macro-F1 on HateXplain (Twitter and Gab; all posts, agreement and disagreement subsets) for \textsc{zero-shot}, \textsc{80-shot} and the \cTargets{} and \cDemo{} guidelines induced from MHS ($N=10$), from the three induction pools. Marks as in Table~\ref{tab:pools}.}
  \label{tab:pools-hatexplain}
\end{table*}

\subsection{Effect of Refinement}

The effect of refinement varies by classifier (Table~\ref{tab:main-all}). Llama's \cTargets{} guideline improves from 0.725 at the seed stage to 0.755 after ten rounds, while Qwen, Nemo, Phi and OLMo change little; for Phi, the other conditions decline by 1.2--3.2 points from the seed. Averaged over the five classifiers, \cTargets{} reaches its highest macro-F1 at $N=10$ (0.750 at the seed, 0.758 at $N=5$, 0.759 at $N=10$), but most of the gain comes in the first five rounds, and the other conditions show smaller gains or declines on average. Most of the benefit of a guideline is therefore already present in the seed.

\subsection{Generalisation across Corpora and Platforms (RQ4)}
\label{sec:rq3}

We next evaluate whether the best-performing configuration identified above (\cTargets{} guidelines induced from disagreement posts) generalises beyond the MHS setting. We first test transfer to HateXplain and then assess transfer across social media platforms within MHS.

\paragraph{Transfer to HateXplain.}
\label{para:ood}
To test whether a guideline induced from MHS carries over to another corpus and platform, we apply the \cTargets{} guideline derived from disagreement posts at $N=10$. 
The guideline improves significantly over \textsc{zero-shot} for all five classifiers, with gains ranging from 2.8 points for Llama (0.666 to 0.694) to 24.2 for Phi (0.458 to 0.700), and from 2.9 to 16.0 points on the disagreement subset. As on MHS, the guideline reduces over-flagging: \textsc{zero-shot} labels 58--83\% of the posts as hate, against a gold rate of 30.9\%, and the guideline lowers this to 47--56\%, while hate-class precision rises for every classifier. Removing the offensive-majority posts does not change these conclusions: the \cTargets{} guideline still improves over \textsc{zero-shot} for every classifier (mean macro-F1 0.825 against 0.755; Appendix~\ref{app:full}).

Compared with \textsc{80-shot}, the guideline is significantly better for Llama ($+3.8$), Nemo ($+2.9$) and Phi ($+5.3$), and significantly worse for Qwen ($-1.7$) and OLMo
($-1.4$). As on MHS, \textsc{80-shot} falls below \textsc{zero-shot} for Llama (0.656). Since both corpora use binary labels that separate hate from offensive speech, these results show transfer across corpora under a similar labelling scheme.

\paragraph{Transfer across platforms.}
\label{para:platform-transfer}

\begin{table*}[t]
  \centering
  \small
  \begin{adjustbox}{max width=\textwidth}
\begin{tabular}{lccccc}
\toprule
Condition & \textsc{Llama} & \textsc{Qwen} & \textsc{Nemo} & \textsc{Phi} & \textsc{OLMo} \\
\midrule
\multicolumn{6}{l}{\textit{Induced from Reddit; tested on Twitter and YouTube ($n=3{,}890$)}} \\
Zero-shot & 0.700\hphantom{$^{*\dagger\ddagger}$} & 0.666\hphantom{$^{*\dagger\ddagger}$} & 0.712\hphantom{$^{*\dagger\ddagger}$} & 0.512\hphantom{$^{*\dagger\ddagger}$} & 0.687\hphantom{$^{*\dagger\ddagger}$} \\
80-shot (Reddit posts) & \cg{0.697\hphantom{$^{*\dagger\ddagger}$}}{-0.4} & \cg{0.736\rlap{$^{*}$}\hphantom{$^{*\dagger\ddagger}$}}{10.5} & \cg{0.712\hphantom{$^{*\dagger\ddagger}$}}{0.0} & \cg{0.635\rlap{$^{*}$}\hphantom{$^{*\dagger\ddagger}$}}{24.0} & \cg{0.730\rlap{$^{*}$}\hphantom{$^{*\dagger\ddagger}$}}{6.3} \\
\cTargets{} (all platforms) & \cg{\textbf{0.741}\rlap{$^{*(9)}$}\hphantom{$^{*\dagger\ddagger}$}}{5.9} & \cg{\textbf{0.737}\rlap{$^{*(9)}$}\hphantom{$^{*\dagger\ddagger}$}}{10.7} & \cg{0.750\rlap{$^{*(9)}$}\hphantom{$^{*\dagger\ddagger}$}}{5.3} & \cg{\textbf{0.730}\rlap{$^{*(9)}$}\hphantom{$^{*\dagger\ddagger}$}}{42.6} & \cg{0.730\rlap{$^{*(9)}$}\hphantom{$^{*\dagger\ddagger}$}}{6.3} \\
\cTargets{} (Reddit only) & \cg{0.718\rlap{$^{*\dagger\ddagger}$}\hphantom{$^{*\dagger\ddagger}$}}{2.6} & \cg{0.727\rlap{$^{*\dagger}$}\hphantom{$^{*\dagger\ddagger}$}}{9.2} & \cg{\textbf{0.754}\rlap{$^{*\ddagger}$}\hphantom{$^{*\dagger\ddagger}$}}{5.9} & \cg{0.680\rlap{$^{*\dagger\ddagger}$}\hphantom{$^{*\dagger\ddagger}$}}{32.8} & \cg{\textbf{0.731}\rlap{$^{*}$}\hphantom{$^{*\dagger\ddagger}$}}{6.4} \\
\midrule
\multicolumn{6}{l}{\textit{Induced from Twitter; tested on Reddit and YouTube ($n=4{,}179$)}} \\
Zero-shot & 0.746\hphantom{$^{*\dagger\ddagger}$} & 0.711\hphantom{$^{*\dagger\ddagger}$} & 0.756\hphantom{$^{*\dagger\ddagger}$} & 0.566\hphantom{$^{*\dagger\ddagger}$} & 0.735\hphantom{$^{*\dagger\ddagger}$} \\
80-shot (Twitter posts) & \cg{0.734\rlap{$^{*}$}\hphantom{$^{*\dagger\ddagger}$}}{-1.6} & \cg{0.770\rlap{$^{*}$}\hphantom{$^{*\dagger\ddagger}$}}{8.3} & \cg{0.771\rlap{$^{*}$}\hphantom{$^{*\dagger\ddagger}$}}{2.0} & \cg{0.228\rlap{$^{*}$}\hphantom{$^{*\dagger\ddagger}$}}{-59.7} & \cg{\textbf{0.784}\rlap{$^{*}$}\hphantom{$^{*\dagger\ddagger}$}}{6.7} \\
\cTargets{} (all platforms) & \cg{\textbf{0.763}\rlap{$^{*(9)}$}\hphantom{$^{*\dagger\ddagger}$}}{2.3} & \cg{\textbf{0.775}\rlap{$^{*(9)}$}\hphantom{$^{*\dagger\ddagger}$}}{9.0} & \cg{\textbf{0.785}\rlap{$^{*(9)}$}\hphantom{$^{*\dagger\ddagger}$}}{3.8} & \cg{\textbf{0.770}\rlap{$^{*(9)}$}\hphantom{$^{*\dagger\ddagger}$}}{36.0} & \cg{0.778\rlap{$^{*(9)}$}\hphantom{$^{*\dagger\ddagger}$}}{5.9} \\
\cTargets{} (Twitter only) & \cg{0.759\rlap{$^{*\ddagger}$}\hphantom{$^{*\dagger\ddagger}$}}{1.7} & \cg{0.756\rlap{$^{*\dagger}$}\hphantom{$^{*\dagger\ddagger}$}}{6.3} & \cg{0.782\rlap{$^{*}$}\hphantom{$^{*\dagger\ddagger}$}}{3.4} & \cg{0.761\rlap{$^{*\dagger\ddagger}$}\hphantom{$^{*\dagger\ddagger}$}}{34.5} & \cg{0.769\rlap{$^{*\ddagger}$}\hphantom{$^{*\dagger\ddagger}$}}{4.6} \\
\midrule
\multicolumn{6}{l}{\textit{Induced from YouTube; tested on Reddit and Twitter ($n=5{,}095$)}} \\
Zero-shot & 0.734\hphantom{$^{*\dagger\ddagger}$} & 0.703\hphantom{$^{*\dagger\ddagger}$} & 0.748\hphantom{$^{*\dagger\ddagger}$} & 0.557\hphantom{$^{*\dagger\ddagger}$} & 0.728\hphantom{$^{*\dagger\ddagger}$} \\
80-shot (YouTube posts) & \cg{0.738\hphantom{$^{*\dagger\ddagger}$}}{0.5} & \cg{0.765\rlap{$^{*}$}\hphantom{$^{*\dagger\ddagger}$}}{8.8} & \cg{0.775\rlap{$^{*}$}\hphantom{$^{*\dagger\ddagger}$}}{3.6} & \cg{0.667\rlap{$^{*}$}\hphantom{$^{*\dagger\ddagger}$}}{19.7} & \cg{0.760\rlap{$^{*}$}\hphantom{$^{*\dagger\ddagger}$}}{4.4} \\
\cTargets{} (all platforms) & \cg{\textbf{0.760}\rlap{$^{*(9)}$}\hphantom{$^{*\dagger\ddagger}$}}{3.5} & \cg{\textbf{0.766}\rlap{$^{*(9)}$}\hphantom{$^{*\dagger\ddagger}$}}{9.0} & \cg{\textbf{0.777}\rlap{$^{*(9)}$}\hphantom{$^{*\dagger\ddagger}$}}{3.9} & \cg{\textbf{0.753}\rlap{$^{*(9)}$}\hphantom{$^{*\dagger\ddagger}$}}{35.2} & \cg{\textbf{0.762}\rlap{$^{*(9)}$}\hphantom{$^{*\dagger\ddagger}$}}{4.7} \\
\cTargets{} (YouTube only) & \cg{0.740\rlap{$^{\dagger}$}\hphantom{$^{*\dagger\ddagger}$}}{0.8} & \cg{0.741\rlap{$^{*\dagger\ddagger}$}\hphantom{$^{*\dagger\ddagger}$}}{5.4} & \cg{0.768\rlap{$^{*}$}\hphantom{$^{*\dagger\ddagger}$}}{2.7} & \cg{0.713\rlap{$^{*\dagger\ddagger}$}\hphantom{$^{*\dagger\ddagger}$}}{28.0} & \cg{0.738\rlap{$^{\dagger\ddagger}$}\hphantom{$^{*\dagger\ddagger}$}}{1.4} \\
\bottomrule
\end{tabular}

  \end{adjustbox}
  \caption{Platform ablation: macro-F1 on held-out MHS comments from the two platforms not used for induction, for \cTargets{} ($N=10$) induced from all platforms or one platform, compared with \textsc{zero-shot} and \textsc{80-shot} using that platform's seed posts. $^*$: differs from \textsc{zero-shot}; $^\dagger$: differs from the all-platform guideline; $^\ddagger$: differs from \textsc{80-shot} using the same platform's seed posts (paired bootstrap, Holm-corrected $p<0.05$). $^{(9)}$: the round-9 guideline was used. Results for rounds 0, 5 and 10 are in Tables~\ref{tab:platform-reddit}--\ref{tab:platform-youtube}.}
  \label{tab:platform-transfer}
\end{table*}

To test cross-platform transfer, we induce \cTargets{} guideline, derived from the disagreement pool, from each MHS platform separately, using the same 80-post seed and ten rounds of 80 new posts, and evaluate on the other two platforms. The induction pools contain 1,514 Reddit, 1,490 Twitter and 1,055 YouTube disagreement posts. We compare each single-platform guideline with the all-platform guideline, \textsc{zero-shot} and \textsc{80-shot} using that platform's seed posts (Table~\ref{tab:platform-transfer}).

Single-platform guidelines transfer to other platforms. At $N=10$, they significantly improve over \textsc{zero-shot} for every classifier when induced from Reddit or Twitter, and for three of five classifiers when induced from YouTube. With macro-F1 averaged across the five classifiers, the all-platform guideline performs better overall, but the single-platform versions retain about 80\% of its gain over \textsc{zero-shot} for Reddit, 90\% for Twitter and two-thirds for YouTube. Compared with \textsc{80-shot} from the same platform, the guideline is significantly better in 6 of 15 comparisons and worse in 3; model-level results for rounds 0, 5 and 10 are reported in Tables~\ref{tab:platform-reddit}--\ref{tab:platform-youtube}.

\subsection{Inference Cost}
\label{sec:efficiency}

\begin{table}[t]
  \centering
  \small
  \begin{adjustbox}{max width=\columnwidth}
  \begin{tabular}{l S[table-format=3.0] S[table-format=4.0] S[table-format=4.0] S[table-format=3.1] S[table-format=3.1] S[table-format=2.0]}
\toprule
 & \multicolumn{3}{c}{Prompt tokens / post} & \multicolumn{3}{c}{s / 1k posts} \\
\cmidrule(lr){2-4} \cmidrule(lr){5-7}
Classifier & {ZS} & {80-shot} & {Guide.} & {80-shot} & {Guide.} & {\%}\\
\midrule
\textsc{Llama} & 218 & 3515 & 2055 & 237.9 & 138.4 & 72\% \\
\textsc{Qwen} & 200 & 3568 & 2044 & 451.4 & 256.5 & 76\% \\
\textsc{Nemo} & 191 & 3743 & 2168 & 385.1 & 218.3 & 76\% \\
\textsc{Phi} & 187 & 3426 & 2015 & 123.0 & 71.1 & 73\% \\
\textsc{OLMo} & 196 & 3495 & 2033 & 984.6 & 556.9 & 77\% \\
\bottomrule
\end{tabular}

  \end{adjustbox}
  \caption{Inference cost of \textsc{zero-shot} (ZS), \textsc{80-shot} and the \cTargets{} guideline ($N=10$): mean prompt tokens per post, and seconds per 1,000 posts in one offline batch. Gain: \% increase in throughput relative to \textsc{80-shot}.}
  \label{tab:efficiency}
\end{table}

We compare inference for \cTargets{} ($N=10$) and \textsc{80-shot} by labelling the same 1,000 posts (Table~\ref{tab:efficiency}). The guideline uses 2.0--2.2k tokens, 41--43\% fewer than the 3.4--3.7k-token \textsc{80-shot} prompt, and enables 72--77\% more posts to be labelled per second. The round-9 guideline summarises 800 posts in fewer tokens than the 80 demonstrations. The two prompts are therefore built from different amounts of annotated data, so this saving concerns inference cost rather than data efficiency. From the same 80 posts, the seed guideline ($N=0$) is close to \textsc{80-shot} and higher for three of the five classifiers (Table~\ref{tab:main-all}), whereas showing all 800 posts as demonstrations would need about 33k prompt tokens per post, about 16 times the guideline.

\section{Discussion and Conclusion}
\label{sec:conclusion}
We investigated whether contested annotations can provide explicit classification criteria for LLM-based hate speech classification. In a human assessment by three annotators, 22 of the 25 criteria of the \cTargets{} guideline state a distinction that the generic definition leaves implicit (Appendix~\ref{app:human}). Induced guidelines improve over \textsc{zero-shot} prompting, including on posts with annotator disagreement. Disagreement posts yield the strongest \textsc{80-shot} demonstrations for every classifier. Disagreement-derived \cTargets{} guidelines also significantly outperform random-derived guidelines for all five classifiers on MHS and unanimous-derived guidelines for three. However, Nemo favours unanimous posts, and \cDemo{} follows a different pattern. Disagreement is therefore not universally the best source, but can be particularly useful for inducing target-aware criteria.

The \cTargets{} guideline performs better than or on par with \textsc{80-shot} prompting for most classifiers, using 41--43\% fewer prompt tokens and enabling 72--77\% more posts to be labelled per second. The guidelines also generalise to HateXplain and across MHS platforms, although induction using all platforms performs best overall. These findings suggest that induced criteria can offer a compact alternative to large sets of labelled demonstrations.

Target-group information produces the strongest guidelines, whereas annotator demographics provide no consistent benefit. More annotation context is therefore not necessarily more useful: target-group information can clarify relevant classification distinctions, while demographic explanations of disagreement do not reliably improve the resulting guidelines.

Overall, annotator disagreement can serve not only as a source of uncertainty but also as a resource for developing explicit, example-grounded criteria. Its value depends on how contested cases are used, with target-aware guideline induction proving useful across several settings despite exceptions across models and annotation contexts. Further work should investigate which forms of disagreement are most informative and how their benefits can be extended to other settings. 

\section*{Limitations}
\label{sec:limitations}
This study focuses on English hate speech classification using a binary hate-versus-not-hate label scheme and a single aggregated gold label. We use disagreement to locate difficult decisions rather than to model individual perspectives; although we report results on disagreement posts separately, evaluating the guidelines against individual annotators' judgements is left for future work. Although HateXplain provides an additional corpus and platform setting, its labels are compatible with those used in MHS. Further work is therefore needed to assess whether induced guidelines transfer to other languages, cultural contexts, and annotation schemes.

Our experiments cover five open-weight classifiers (3.8B--32B parameters) and one guideline writer based on Llama-3.3-70B-Instruct, although guidelines from five other writers of 3B to 32B parameters also improve over \textsc{zero-shot} (Appendix~\ref{app:writers}). While the results show consistent improvements over zero-shot prompting, the relative benefits of different induction sources and annotation contexts vary across classifiers. The largest gains are for the weakest classifiers, which over-flag hate speech most; the guidelines reduce this over-flagging by making explicit both which posts are hate speech (e.g.\ dehumanising comparisons) and which are not (e.g.\ generic profanity, criticism of institutions or discussion of social issues), so stronger classifiers, with fewer such errors, may benefit less. Evaluating additional models and annotation settings would help establish how broadly these findings generalise.

The induction pools also differ in their proportion of hate speech (39.1\% for disagreement posts, 19.1\% for unanimous posts, and 27.9\% for randomly sampled posts). Thus, differences between pools may partly reflect class composition as well as disagreement, and matching hate prevalence (Appendix~\ref{app:hate-rate}) does not control for differences in content, target groups or severity, so the pool comparison is observational rather than causal. In addition, each condition uses a single sampled pool (except \cTargets{}, repeated with three induction runs per pool in Appendix~\ref{app:seeds}), and the annotation context and refinement round are selected based on MHS performance. However, the evaluation on HateXplain provides an additional test of the selected guidelines on a corpus not used for this selection.

Finally, our efficiency analysis focuses on classification-time token use and throughput, rather than the full cost of annotation and guideline induction. Future work could extend this approach to additional languages and annotation schemes, investigate the robustness of induction across samples, and explore ways to validate and update guidelines as annotation needs evolve. 

\section*{Ethical Considerations}

Hate speech classification involves normative decisions about harmful expression and the boundaries of acceptable speech. The criteria induced in this study reflect the annotations and label definitions provided to the models, rather than a universal or value-neutral definition of hate speech. In particular, annotator disagreement may reflect different interpretations of a post, and should not automatically be treated as evidence that one interpretation is incorrect. Our approach uses such disagreement to identify difficult cases and derive explicit classification criteria, but these criteria remain dependent on the annotation context from which they are induced.

The use of target-group information and annotator demographics also raises ethical considerations. Information about the groups targeted by a post can help clarify the context relevant to classification, but demographic attributes should not be assumed to determine an annotator's views or interpretation. Our findings show that adding demographic information does not consistently improve the resulting guidelines, providing no basis for assuming that more demographic detail necessarily leads to fairer classification.

Automated hate speech classifiers can produce both false positives, which may restrict legitimate expression, and false negatives, which may leave harmful content unflagged. Although explicit, example-grounded guidelines may help make classification criteria clearer, they do not guarantee fair or appropriate decisions. The resulting guidelines and predictions should therefore be understood in relation to their annotation policy and intended use, rather than as definitive judgments of a post's acceptability. Their use in content moderation should account for the consequences of classification errors and retain appropriate human oversight for consequential decisions.

Finally, the induced guidelines quote hateful posts from MHS verbatim. We release them as a gated dataset on Hugging Face under CC BY 4.0, the license of MHS, with a content warning. Access is approved manually and requires accepting terms of responsible use, such as retaining human oversight when they are used for content moderation. The code and prompts, which contain no posts, are released separately.

\section*{Acknowledgments}
The authors thank the funding from the Horizon Europe research and innovation programme under the Marie Skłodowska-Curie Grant Agreement No. 101073351.  The authors also thank the financial support supplied by the grants PID2022-137061OB-C21 and PID2025-167749OB-C22 funded by MI-CIU/AEI/10.13039/501100011033 and by “ERDF/EU”. The authors also thank the funding supplied by the Consellería de Cultura, Educación, Formación Profesional e Universidades (accreditations ED431G 2023/01 and ED431C 2025/49) and the European Regional Development Fund, which acknowledges the CITIC, as a center accredited for excellence within the Galician University System and a member of the CIGUS Network, receives subsidies from the Department of Education, Science, Universities, and Vocational Training of the Xunta de Galicia. Additionally, it is co-financed by the EU through the FEDER Galicia 2021-27 operational program (Ref. ED431G 2023/01).

\paragraph{AI usage.} AI tools were used solely to assist with the language and writing of the paper. All authors take full responsibility for the correctness of the methods, results, and final manuscript.

\bibliography{custom}

@inproceedings{melis-etal-2025-modular,
    title = "A Modular Taxonomy for Hate Speech Definitions and Its Impact on Zero-Shot {LLM} Classification Performance",
    author = "Melis, Matteo  and
      Lapesa, Gabriella  and
      Assenmacher, Dennis",
    editor = "Calabrese, Agostina  and
      de Kock, Christine  and
      Nozza, Debora  and
      Plaza-del-Arco, Flor Miriam  and
      Talat, Zeerak  and
      Vargas, Francielle",
    booktitle = "Proceedings of the The 9th Workshop on Online Abuse and Harms (WOAH)",
    month = aug,
    year = "2025",
    address = "Vienna, Austria",
    publisher = "Association for Computational Linguistics",
    url = "https://aclanthology.org/2025.woah-1.45/",
    pages = "490--521",
    ISBN = "979-8-89176-105-6"
}

@inproceedings{sap-etal-2019-risk,
    title = "The Risk of Racial Bias in Hate Speech Detection",
    author = "Sap, Maarten  and
      Card, Dallas  and
      Gabriel, Saadia  and
      Choi, Yejin  and
      Smith, Noah A.",
    editor = "Korhonen, Anna  and
      Traum, David  and
      M{\`a}rquez, Llu{\'i}s",
    booktitle = "Proceedings of the 57th Annual Meeting of the Association for Computational Linguistics",
    month = jul,
    year = "2019",
    address = "Florence, Italy",
    publisher = "Association for Computational Linguistics",
    url = "https://aclanthology.org/P19-1163/",
    doi = "10.18653/v1/P19-1163",
    pages = "1668--1678"
}

@inproceedings{elsherief-etal-2021-latent,
    title = "Latent Hatred: A Benchmark for Understanding Implicit Hate Speech",
    author = "ElSherief, Mai  and
      Ziems, Caleb  and
      Muchlinski, David  and
      Anupindi, Vaishnavi  and
      Seybolt, Jordyn  and
      De Choudhury, Munmun  and
      Yang, Diyi",
    editor = "Moens, Marie-Francine  and
      Huang, Xuanjing  and
      Specia, Lucia  and
      Yih, Scott Wen-tau",
    booktitle = "Proceedings of the 2021 Conference on Empirical Methods in Natural Language Processing",
    month = nov,
    year = "2021",
    address = "Online and Punta Cana, Dominican Republic",
    publisher = "Association for Computational Linguistics",
    url = "https://aclanthology.org/2021.emnlp-main.29/",
    doi = "10.18653/v1/2021.emnlp-main.29",
    pages = "345--363"
}

@article{10.1371/journal.pone.0221152,
    doi = {10.1371/journal.pone.0221152},
    author = {MacAvaney, Sean AND Yao, Hao-Ren AND Yang, Eugene AND Russell, Katina AND Goharian, Nazli AND Frieder, Ophir},
    journal = {PLOS ONE},
    publisher = {Public Library of Science},
    title = {Hate speech detection: Challenges and solutions},
    year = {2019},
    month = {08},
    volume = {14},
    url = {https://doi.org/10.1371/journal.pone.0221152},
    pages = {1-16},
    number = {8},

}

@inproceedings{sap-etal-2020-social,
    title = "Social Bias Frames: Reasoning about Social and Power Implications of Language",
    author = "Sap, Maarten  and
      Gabriel, Saadia  and
      Qin, Lianhui  and
      Jurafsky, Dan  and
      Smith, Noah A.  and
      Choi, Yejin",
    editor = "Jurafsky, Dan  and
      Chai, Joyce  and
      Schluter, Natalie  and
      Tetreault, Joel",
    booktitle = "Proceedings of the 58th Annual Meeting of the Association for Computational Linguistics",
    month = jul,
    year = "2020",
    address = "Online",
    publisher = "Association for Computational Linguistics",
    url = "https://aclanthology.org/2020.acl-main.486/",
    doi = "10.18653/v1/2020.acl-main.486",
    pages = "5477--5490"
}

@inproceedings{plaza-del-arco-etal-2023-respectful,
    title = "Respectful or Toxic? Using Zero-Shot Learning with Language Models to Detect Hate Speech",
    author = "{Plaza-del-Arco}, Flor Miriam  and
      Nozza, Debora  and
      Hovy, Dirk",
    editor = {Chung, Yi-Ling  and
      R{\"o}ttger, Paul  and
      Nozza, Debora  and
      Talat, Zeerak  and
      Mostafazadeh Davani, Aida},
    booktitle = "The 7th Workshop on Online Abuse and Harms (WOAH)",
    month = jul,
    year = "2023",
    address = "Toronto, Canada",
    publisher = "Association for Computational Linguistics",
    url = "https://aclanthology.org/2023.woah-1.6/",
    doi = "10.18653/v1/2023.woah-1.6",
    pages = "60--68"
}

@inproceedings{pei-etal-2022-potato,
    title = "{POTATO}: The Portable Text Annotation Tool",
    author = "Pei, Jiaxin  and
      Ananthasubramaniam, Aparna  and
      Wang, Xingyao  and
      Zhou, Naitian  and
      Dedeloudis, Apostolos  and
      Sargent, Jackson  and
      Jurgens, David",
    booktitle = "Proceedings of the 2022 Conference on Empirical Methods in Natural Language Processing: System Demonstrations",
    month = dec,
    year = "2022",
    address = "Abu Dhabi, UAE",
    publisher = "Association for Computational Linguistics",
    url = "https://aclanthology.org/2022.emnlp-demos.33/",
    doi = "10.18653/v1/2022.emnlp-demos.33",
    pages = "327--337"
}

@inproceedings{ghorbanpour-etal-2025-prompting,
    title = "Can Prompting {LLM}s Unlock Hate Speech Detection across Languages? A Zero-shot and Few-shot Study",
    author = "Ghorbanpour, Faeze  and
      Dementieva, Daryna  and
      Fraser, Alexander",
    editor = "Calabrese, Agostina  and
      de Kock, Christine  and
      Nozza, Debora  and
      Plaza-del-Arco, Flor Miriam  and
      Talat, Zeerak  and
      Vargas, Francielle",
    booktitle = "Proceedings of the The 9th Workshop on Online Abuse and Harms (WOAH)",
    month = aug,
    year = "2025",
    address = "Vienna, Austria",
    publisher = "Association for Computational Linguistics",
    url = "https://aclanthology.org/2025.woah-1.39/",
    pages = "413--425",
    ISBN = "979-8-89176-105-6"
}

@inproceedings{leonardelli-etal-2021-agreeing,
    title = "Agreeing to Disagree: Annotating Offensive Language Datasets with Annotators' Disagreement",
    author = "Leonardelli, Elisa  and
      Menini, Stefano  and
      Palmero Aprosio, Alessio  and
      Guerini, Marco  and
      Tonelli, Sara",
    editor = "Moens, Marie-Francine  and
      Huang, Xuanjing  and
      Specia, Lucia  and
      Yih, Scott Wen-tau",
    booktitle = "Proceedings of the 2021 Conference on Empirical Methods in Natural Language Processing",
    month = nov,
    year = "2021",
    address = "Online and Punta Cana, Dominican Republic",
    publisher = "Association for Computational Linguistics",
    url = "https://aclanthology.org/2021.emnlp-main.822/",
    doi = "10.18653/v1/2021.emnlp-main.822",
    pages = "10528--10539"
}

@inproceedings{sachdeva-etal-2022-measuring,
    title = "The Measuring Hate Speech Corpus: Leveraging Rasch Measurement Theory for Data Perspectivism",
    author = "Sachdeva, Pratik S.  and
      Barreto, Renata  and
      Bacon, Geoff  and
      Sahn, Alexander  and
      von Vacano, Claudia  and
      Kennedy, Chris",
    editor = "Abercrombie, Gavin  and
      Basile, Valerio  and
      Tonelli, Sara  and
      Rieser, Verena  and
      Uma, Alexandra",
    booktitle = "Proceedings of the 1st Workshop on Perspectivist Approaches to NLP @LREC2022",
    month = jun,
    year = "2022",
    address = "Marseille, France",
    publisher = "European Language Resources Association",
    url = "https://aclanthology.org/2022.nlperspectives-1.11/",
    pages = "83--94"
}

@inproceedings{fleisig-etal-2023-majority,
    title = "When the Majority is Wrong: Modeling Annotator Disagreement for Subjective Tasks",
    author = "Fleisig, Eve  and
      Abebe, Rediet  and
      Klein, Dan",
    editor = "Bouamor, Houda  and
      Pino, Juan  and
      Bali, Kalika",
    booktitle = "Proceedings of the 2023 Conference on Empirical Methods in Natural Language Processing",
    month = dec,
    year = "2023",
    address = "Singapore",
    publisher = "Association for Computational Linguistics",
    url = "https://aclanthology.org/2023.emnlp-main.415/",
    doi = "10.18653/v1/2023.emnlp-main.415",
    pages = "6715--6726"
}

@inproceedings{NEURIPS2020_1457c0d6,
 author = {Brown, Tom and Mann, Benjamin and Ryder, Nick and Subbiah, Melanie and Kaplan, Jared D and Dhariwal, Prafulla and Neelakantan, Arvind and Shyam, Pranav and Sastry, Girish and Askell, Amanda and Agarwal, Sandhini and Herbert-Voss, Ariel and Krueger, Gretchen and Henighan, Tom and Child, Rewon and Ramesh, Aditya and Ziegler, Daniel and Wu, Jeffrey and Winter, Clemens and Hesse, Chris and Chen, Mark and Sigler, Eric and Litwin, Mateusz and Gray, Scott and Chess, Benjamin and Clark, Jack and Berner, Christopher and McCandlish, Sam and Radford, Alec and Sutskever, Ilya and Amodei, Dario},
 booktitle = {Advances in Neural Information Processing Systems},
 editor = {H. Larochelle and M. Ranzato and R. Hadsell and M.F. Balcan and H. Lin},
 pages = {1877--1901},
 publisher = {Curran Associates, Inc.},
 title = {Language Models are Few-Shot Learners},
 url = {https://proceedings.neurips.cc/paper_files/paper/2020/file/1457c0d6bfcb4967418bfb8ac142f64a-Paper.pdf},
 volume = {33},
 year = {2020}
}

@inproceedings{antypas-camacho-collados-2023-robust,
    title = "Robust Hate Speech Detection in Social Media: A Cross-Dataset Empirical Evaluation",
    author = "Antypas, Dimosthenis  and
      Camacho-Collados, Jose",
    editor = {Chung, Yi-Ling  and
      R{\"o}ttger, Paul  and
      Nozza, Debora  and
      Talat, Zeerak  and
      Mostafazadeh Davani, Aida},
    booktitle = "The 7th Workshop on Online Abuse and Harms (WOAH)",
    month = jul,
    year = "2023",
    address = "Toronto, Canada",
    publisher = "Association for Computational Linguistics",
    url = "https://aclanthology.org/2023.woah-1.25/",
    doi = "10.18653/v1/2023.woah-1.25",
    pages = "231--242"
}

@inproceedings{honovich-etal-2023-instruction,
    title = "Instruction Induction: From Few Examples to Natural Language Task Descriptions",
    author = "Honovich, Or  and
      Shaham, Uri  and
      Bowman, Samuel R.  and
      Levy, Omer",
    editor = "Rogers, Anna  and
      Boyd-Graber, Jordan  and
      Okazaki, Naoaki",
    booktitle = "Proceedings of the 61st Annual Meeting of the Association for Computational Linguistics (Volume 1: Long Papers)",
    month = jul,
    year = "2023",
    address = "Toronto, Canada",
    publisher = "Association for Computational Linguistics",
    url = "https://aclanthology.org/2023.acl-long.108/",
    doi = "10.18653/v1/2023.acl-long.108",
    pages = "1935--1952"
}

@inproceedings{mathew2021hatexplain,
  title={Hatexplain: A benchmark dataset for explainable hate speech detection},
  author={Mathew, Binny and Saha, Punyajoy and Yimam, Seid Muhie and Biemann, Chris and Goyal, Pawan and Mukherjee, Animesh},
  booktitle={Proceedings of the AAAI Conference on Artificial Intelligence},
  volume={35},
  number={17},
  pages={14867--14875},
  year={2021}
}

@misc{kennedy2026measuringhatespeechspectrum,
      title={Measuring a hate speech spectrum with faceted Rasch item response theory and perspective-aware, explainable-by-design deep learning}, 
      author={Chris J. Kennedy and Geoff Bacon and Alexander Sahn and Claudia von Vacano},
      year={2026},
      eprint={2009.10277},
      archivePrefix={arXiv},
      primaryClass={cs.CL},
      url={https://arxiv.org/abs/2009.10277}, 
}

@inproceedings{piot-parapar-2026-self,
    title = "From Self to Other: Evaluating Demographic Perspective-Taking in {LLM} Hate Speech Annotation",
    author = "Piot, Paloma  and
      Parapar, Javier",
    editor = "Lee, Hung-Yi  and
      Dev, Sunipa  and
      Li, Junyi Jessy  and
      Elliott, Desmond",
    booktitle = "Proceedings of the 2026 Conference on Empirical Methods in Natural Language Processing",
    month = oct,
    year = "2026",
    address = "Budapest, Hungary",
    publisher = "Association for Computational Linguistics",
    url = "https://aclanthology.org/2026.emnlp-main.4/",
    doi = "10.18653/2026.emnlp-main.4",
    pages = "64--80",
    ISBN = "979-8-89176-459-0"
}

@InProceedings{10.1007/978-3-031-08974-9_54,
author="Kralj Novak, Petra
and Scantamburlo, Teresa
and Pelicon, Andra{\v{z}}
and Cinelli, Matteo
and Mozeti{\v{c}}, Igor
and Zollo, Fabiana",
editor="Ciucci, Davide
and Couso, In{\'e}s
and Medina, Jes{\'u}s
and {\'{S}}l{\k{e}}zak, Dominik
and Petturiti, Davide
and Bouchon-Meunier, Bernadette
and Yager, Ronald R.",
title="Handling Disagreement in Hate Speech Modelling",
booktitle="Information Processing and Management of Uncertainty in Knowledge-Based Systems",
year="2022",
publisher="Springer International Publishing",
address="Cham",
pages="681--695",
isbn="978-3-031-08974-9"
}

@inproceedings{prabhakaran-etal-2021-releasing,
    title = "On Releasing Annotator-Level Labels and Information in Datasets",
    author = "Prabhakaran, Vinodkumar  and
      Mostafazadeh Davani, Aida  and
      Diaz, Mark",
    editor = "Bonial, Claire  and
      Xue, Nianwen",
    booktitle = "Proceedings of the Joint 15th Linguistic Annotation Workshop (LAW) and 3rd Designing Meaning Representations (DMR) Workshop",
    month = nov,
    year = "2021",
    address = "Punta Cana, Dominican Republic",
    publisher = "Association for Computational Linguistics",
    url = "https://aclanthology.org/2021.law-1.14/",
    doi = "10.18653/v1/2021.law-1.14",
    pages = "133--138"
}

@article{Frenda2024,
  title = {Perspectivist approaches to natural language processing: a survey},
  volume = {59},
  ISSN = {1574-0218},
  url = {http://dx.doi.org/10.1007/s10579-024-09766-4},
  DOI = {10.1007/s10579-024-09766-4},
  number = {2},
  journal = {Language Resources and Evaluation},
  publisher = {Springer Science and Business Media LLC},
  author = {Frenda,  Simona and Abercrombie,  Gavin and Basile,  Valerio and Pedrani,  Alessandro and Panizzon,  Raffaella and Cignarella,  Alessandra Teresa and Marco,  Cristina and Bernardi,  Davide},
  year = {2024},
  month = Aug,
  pages = {1719–1746}
}

@inproceedings{sap-etal-2022-annotators,
    title = "Annotators with Attitudes: How Annotator Beliefs And Identities Bias Toxic Language Detection",
    author = "Sap, Maarten  and
      Swayamdipta, Swabha  and
      Vianna, Laura  and
      Zhou, Xuhui  and
      Choi, Yejin  and
      Smith, Noah A.",
    editor = "Carpuat, Marine  and
      de Marneffe, Marie-Catherine  and
      Meza Ruiz, Ivan Vladimir",
    booktitle = "Proceedings of the 2022 Conference of the North American Chapter of the Association for Computational Linguistics: Human Language Technologies",
    month = jul,
    year = "2022",
    address = "Seattle, United States",
    publisher = "Association for Computational Linguistics",
    url = "https://aclanthology.org/2022.naacl-main.431/",
    doi = "10.18653/v1/2022.naacl-main.431",
    pages = "5884--5906"
}

@article{belay-etal-2026-beyond,
    title = "Beyond Majority Voting: Agreement-Based Clustering to Model Annotator Perspectives in Subjective {NLP} Tasks",
    author = "Belay, Tadesse Destaw  and
      Ahmad, Ibrahim Said  and
      Abdulmumin, Idris  and
      Ayele, Abinew Ali  and
      Gelbukh, Alexander  and
      Ric{\'a}rdez-V{\'a}zquez, Eusebio  and
      Kolesnikova, Olga  and
      Muhammad, Shamsuddeen Hassan  and
      Yimam, Seid Muhie",
    journal = "Transactions of the Association for Computational Linguistics",
    volume = "14",
    year = "2026",
    address = "Cambridge, MA",
    publisher = "MIT Press",
    url = "https://aclanthology.org/2026.tacl-1.61/",
    doi = "10.1162/tacl.a.731",
    pages = "1348--1364"
}

@inproceedings{fasching-lelkes-2025-model,
    title = "Model-Dependent Moderation: Inconsistencies in Hate Speech Detection Across {LLM}-based Systems",
    author = "Fasching, Neil  and
      Lelkes, Yphtach",
    editor = "Che, Wanxiang  and
      Nabende, Joyce  and
      Shutova, Ekaterina  and
      Pilehvar, Mohammad Taher",
    booktitle = "Findings of the Association for Computational Linguistics: ACL 2025",
    month = jul,
    year = "2025",
    address = "Vienna, Austria",
    publisher = "Association for Computational Linguistics",
    url = "https://aclanthology.org/2025.findings-acl.1144/",
    doi = "10.18653/v1/2025.findings-acl.1144",
    pages = "22271--22285",
    ISBN = "979-8-89176-256-5"
}

@inproceedings{piot-parapar-2025-decoding,
    title = "Decoding Hate: Exploring Language Models' Reactions to Hate Speech",
    author = "Piot, Paloma  and
      Parapar, Javier",
    editor = "Chiruzzo, Luis  and
      Ritter, Alan  and
      Wang, Lu",
    booktitle = "Proceedings of the 2025 Conference of the Nations of the Americas Chapter of the Association for Computational Linguistics: Human Language Technologies (Volume 1: Long Papers)",
    month = apr,
    year = "2025",
    address = "Albuquerque, New Mexico",
    publisher = "Association for Computational Linguistics",
    url = "https://aclanthology.org/2025.naacl-long.45/",
    doi = "10.18653/v1/2025.naacl-long.45",
    pages = "973--990",
    ISBN = "979-8-89176-189-6"
}

@inproceedings{zhou-etal-2023-context,
    title = "Context-faithful Prompting for Large Language Models",
    author = "Zhou, Wenxuan  and
      Zhang, Sheng  and
      Poon, Hoifung  and
      Chen, Muhao",
    editor = "Bouamor, Houda  and
      Pino, Juan  and
      Bali, Kalika",
    booktitle = "Findings of the Association for Computational Linguistics: EMNLP 2023",
    month = dec,
    year = "2023",
    address = "Singapore",
    publisher = "Association for Computational Linguistics",
    url = "https://aclanthology.org/2023.findings-emnlp.968/",
    doi = "10.18653/v1/2023.findings-emnlp.968",
    pages = "14544--14556"
}

@inproceedings{pryzant-etal-2023-automatic,
    title = "Automatic Prompt Optimization with ``Gradient Descent'' and Beam Search",
    author = "Pryzant, Reid  and
      Iter, Dan  and
      Li, Jerry  and
      Lee, Yin  and
      Zhu, Chenguang  and
      Zeng, Michael",
    editor = "Bouamor, Houda  and
      Pino, Juan  and
      Bali, Kalika",
    booktitle = "Proceedings of the 2023 Conference on Empirical Methods in Natural Language Processing",
    month = dec,
    year = "2023",
    address = "Singapore",
    publisher = "Association for Computational Linguistics",
    url = "https://aclanthology.org/2023.emnlp-main.494/",
    doi = "10.18653/v1/2023.emnlp-main.494",
    pages = "7957--7968"
}

@article{Davidson_Warmsley_Macy_Weber_2017, title={Automated Hate Speech Detection and the Problem of Offensive Language}, volume={11}, url={https://ojs.aaai.org/index.php/ICWSM/article/view/14955}, DOI={10.1609/icwsm.v11i1.14955}, abstractNote={ &lt;p&gt; A key challenge for automatic hate-speech detection on social media is the separation of hate speech from other instances of offensive language. Lexical detection methods tend to have low precision because they classify all messages containing particular terms as hate speech and previous work using supervised learning has failed to distinguish between the two categories. We used a crowd-sourced hate speech lexicon to collect tweets containing hate speech keywords. We use crowd-sourcing to label a sample of these tweets into three categories: those containing hate speech, only offensive language, and those with neither. We train a multi-class classifier to distinguish between these different categories. Close analysis of the predictions and the errors shows when we can reliably separate hate speech from other offensive language and when this differentiation is more difficult. We find that racist and homophobic tweets are more likely to be classified as hate speech but that sexist tweets are generally classified as offensive. Tweets without explicit hate keywords are also more difficult to classify. &lt;/p&gt; }, number={1}, journal={Proceedings of the International AAAI Conference on Web and Social Media}, author={Davidson, Thomas and Warmsley, Dana and Macy, Michael and Weber, Ingmar}, year={2017}, month={May}, pages={512-515} }

@article{lacoste2019,
  title={Quantifying the Carbon Emissions of Machine Learning},
  author={Lacoste, Alexandre and Luccioni, Alexandra and Schmidt, Victor and Dandres, Thomas},
  journal={arXiv preprint arXiv:1910.09700},
  year={2019}
}

\appendix

\section{Additional Results}
\label{app:full}

This appendix reports additional experimental results, implementation details, and prompts. We first report the composition of the induction pool and the full MHS evaluation results (Tables~\ref{tab:pool} and~\ref{tab:main-all}), and the macro-F1 of \textsc{$k$-shot} prompting with nested subsets of the 80 seed posts (Table~\ref{tab:shots}). We then break down HateXplain results by target group and platform and analyse false positives on offensive and normal posts (Tables~\ref{tab:ood-targets}--\ref{tab:ood-offensive}). Finally, we report platform-ablation results at rounds 0, 5 and 10 (Tables~\ref{tab:platform-reddit}--\ref{tab:platform-youtube}), describe guideline quality checks and consolidation, analyse errors by target group and platform, and provide the prompts used for guideline induction, refinement, consolidation, and classification.

\begin{table}[h]
  \centering
  \small
  \setlength{\tabcolsep}{4pt}
  \begin{adjustbox}{max width=\columnwidth}
  \begin{tabular}{l rrr r}
    \toprule
    & \multicolumn{3}{c}{Induction pool} & \\
    \cmidrule(lr){2-4}
    & Disagr. & Unan. & Random & MHS \\
    \midrule
    Posts & 4,077 & 5,904 & 10,764 & 17,346 \\
    Hate speech & 39.1 & 19.1 & 27.9 & 27.6 \\
    Disagreement posts & 100.0 & 0.0 & 37.9 & 38.3 \\
    \midrule
    \multicolumn{5}{l}{\textit{Platform}} \\
    Reddit & 37.1 & 41.6 & 39.5 & 40.0 \\
    Twitter & 36.5 & 36.0 & 36.1 & 36.3 \\
    YouTube & 25.9 & 22.4 & 23.7 & 23.3 \\
    \midrule
    \multicolumn{5}{l}{\textit{Target category / group}} \\
    Race & 46.5 & 41.0 & 43.9 & 43.1 \\
    \quad Black people & 14.6 & 14.3 & 14.6 & 14.2 \\
    \quad Middle Eastern people & 8.8 & 6.3 & 7.8 & 7.7 \\
    \quad White people & 8.4 & 5.7 & 7.0 & 7.0 \\
    \quad Asian people & 5.3 & 7.3 & 6.4 & 6.2 \\
    \quad Latinx people & 5.0 & 4.0 & 4.4 & 4.1 \\
    Gender & 42.1 & 39.2 & 40.3 & 40.9 \\
    \quad Women & 25.8 & 18.7 & 21.6 & 22.1 \\
    \quad Men & 13.0 & 13.5 & 13.5 & 13.9 \\
    Origin & 29.3 & 25.2 & 27.4 & 26.7 \\
    \quad A specific country & 15.2 & 13.7 & 14.5 & 14.4 \\
    \quad Immigrants & 10.5 & 8.5 & 9.5 & 9.1 \\
    Religion & 23.4 & 19.7 & 21.8 & 21.9 \\
    \quad Muslims & 8.8 & 6.5 & 7.6 & 7.7 \\
    \quad Christians & 5.1 & 6.3 & 6.0 & 6.0 \\
    \quad Jews & 4.9 & 2.4 & 3.6 & 3.6 \\
    Sexuality & 23.1 & 30.8 & 27.5 & 27.3 \\
    \quad Gay people & 10.1 & 12.7 & 11.6 & 11.5 \\
    \quad Bisexual people & 5.2 & 10.9 & 8.5 & 8.6 \\
    \quad Straight people & 5.0 & 2.8 & 3.8 & 3.8 \\
    Age & 4.3 & 3.6 & 4.1 & 3.8 \\
    Disability & 3.7 & 2.5 & 3.3 & 3.2 \\
    \bottomrule
  \end{tabular}
  \end{adjustbox}
  \caption{Composition of the three induction pools of the induction split (Section~\ref{sec:pool-def}) and of all MHS comments with at least three annotations, in \% of posts. Disagr.: disagreement posts; Unan.: unanimous posts; Random: all comments of the induction split. Target groups: the majority answer per category; a post can count in several categories.}
  \label{tab:pool}
\end{table}

\begin{table*}[t]
  \centering
  \small
  \setlength{\tabcolsep}{3.5pt}
  \begin{adjustbox}{max width=\textwidth}

\begin{tabular}{l@{\hspace{4pt}}ccc@{\hspace{4pt}}ccc@{\hspace{4pt}}ccc@{\hspace{4pt}}ccc@{\hspace{4pt}}ccc}
\toprule
 & \multicolumn{3}{c}{\textsc{Llama}} & \multicolumn{3}{c}{\textsc{Qwen}} & \multicolumn{3}{c}{\textsc{Nemo}} & \multicolumn{3}{c}{\textsc{Phi}} & \multicolumn{3}{c}{\textsc{OLMo}} \\
\cmidrule(lr){2-4} \cmidrule(lr){5-7} \cmidrule(lr){8-10} \cmidrule(lr){11-13} \cmidrule(lr){14-16}
Condition & All & Agree. & Disagr. & All & Agree. & Disagr. & All & Agree. & Disagr. & All & Agree. & Disagr. & All & Agree. & Disagr. \\
\midrule
\multicolumn{16}{l}{\textit{Baselines}} \\
Zero-shot & 0.729\hphantom{$^*$} & 0.766\hphantom{$^*$} & 0.641\hphantom{$^*$} & 0.693\hphantom{$^*$} & 0.728\hphantom{$^*$} & 0.598\hphantom{$^*$} & 0.741\hphantom{$^*$} & 0.781\hphantom{$^*$} & 0.655\hphantom{$^*$} & 0.547\hphantom{$^*$} & 0.582\hphantom{$^*$} & 0.413\hphantom{$^*$} & 0.717\hphantom{$^*$} & 0.760\hphantom{$^*$} & 0.620\hphantom{$^*$} \\
10-shot & \cg{0.659$^*$}{-9.6} & \cg{0.695$^*$}{-9.3} & \cg{0.551$^*$}{-14.0} & \cg{0.733$^*$}{5.8} & \cg{0.775$^*$}{6.5} & \cg{0.645$^*$}{7.9} & \cg{0.738\hphantom{$^*$}}{-0.4} & \cg{0.780\hphantom{$^*$}}{-0.1} & \cg{0.651\hphantom{$^*$}}{-0.6} & \cg{0.711$^*$}{30.0} & \cg{0.751$^*$}{29.0} & \cg{0.610$^*$}{47.7} & \cg{\underline{0.758}$^*$}{5.7} & \cg{0.805$^*$}{5.9} & \cg{\underline{0.677}$^*$}{9.2} \\
80-shot (seed posts) & \cg{0.720\hphantom{$^*$}}{-1.2} & \cg{0.760\hphantom{$^*$}}{-0.8} & \cg{0.626\hphantom{$^*$}}{-2.3} & \cg{\textbf{0.768}$^*$}{10.8} & \cg{\textbf{0.818}$^*$}{12.4} & \cg{\textbf{0.679}$^*$}{13.5} & \cg{0.767$^*$}{3.5} & \cg{0.807$^*$}{3.3} & \cg{\underline{0.685}$^*$}{4.6} & \cg{0.710$^*$}{29.8} & \cg{0.750$^*$}{28.9} & \cg{0.616$^*$}{49.2} & \cg{\textbf{0.769}$^*$}{7.3} & \cg{0.810$^*$}{6.6} & \cg{\textbf{0.688}$^*$}{11.0} \\
\midrule
\multicolumn{16}{l}{\textit{Seed guideline (round 0)}} \\
\cLabel{} & \cg{0.718\hphantom{$^*$}}{-1.5} & \cg{0.760\hphantom{$^*$}}{-0.8} & \cg{0.619$^*$}{-3.4} & \cg{0.751$^*$}{8.4} & \cg{0.810$^*$}{11.3} & \cg{0.649$^*$}{8.5} & \cg{0.769$^*$}{3.8} & \cg{0.830$^*$}{6.3} & \cg{0.683$^*$}{4.3} & \cg{0.725$^*$}{32.5} & \cg{0.782$^*$}{34.4} & \cg{0.614$^*$}{48.7} & \cg{0.743$^*$}{3.6} & \cg{0.812$^*$}{6.8} & \cg{0.642$^*$}{3.5} \\
\cVotes{} & \cg{0.736\hphantom{$^*$}}{1.0} & \cg{0.782$^*$}{2.1} & \cg{0.642\hphantom{$^*$}}{0.2} & \cg{0.745$^*$}{7.5} & \cg{0.802$^*$}{10.2} & \cg{0.642$^*$}{7.4} & \cg{0.760$^*$}{2.6} & \cg{0.816$^*$}{4.5} & \cg{0.666\hphantom{$^*$}}{1.7} & \cg{0.736$^*$}{34.6} & \cg{0.788$^*$}{35.4} & \cg{0.635$^*$}{53.8} & \cg{0.740$^*$}{3.2} & \cg{0.801$^*$}{5.4} & \cg{0.638$^*$}{2.9} \\
\cTargets{} & \cg{0.725\hphantom{$^*$}}{-0.5} & \cg{0.767\hphantom{$^*$}}{0.1} & \cg{0.631\hphantom{$^*$}}{-1.6} & \cg{0.755$^*$}{8.9} & \cg{0.811$^*$}{11.4} & \cg{0.655$^*$}{9.5} & \cg{0.771$^*$}{4.0} & \cg{0.829$^*$}{6.1} & \cg{0.680$^*$}{3.8} & \cg{0.750$^*$}{37.1} & \cg{\textbf{0.804}$^*$}{38.1} & \cg{\underline{0.656}$^*$}{58.8} & \cg{0.751$^*$}{4.7} & \cg{0.812$^*$}{6.8} & \cg{0.650$^*$}{4.8} \\
\cDemo{} & \cg{0.725\hphantom{$^*$}}{-0.5} & \cg{0.762\hphantom{$^*$}}{-0.5} & \cg{0.639\hphantom{$^*$}}{-0.3} & \cg{0.721$^*$}{4.0} & \cg{0.769$^*$}{5.6} & \cg{0.624$^*$}{4.3} & \cg{0.757$^*$}{2.2} & \cg{0.798$^*$}{2.2} & \cg{0.681$^*$}{4.0} & \cg{0.686$^*$}{25.4} & \cg{0.728$^*$}{25.1} & \cg{0.581$^*$}{40.7} & \cg{0.734$^*$}{2.4} & \cg{0.784$^*$}{3.2} & \cg{0.644$^*$}{3.9} \\
\midrule
\multicolumn{16}{l}{\textit{Refined, $N=5$}} \\
\cLabel{} & \cg{0.737\hphantom{$^*$}}{1.1} & \cg{0.776\hphantom{$^*$}}{1.3} & \cg{0.653\hphantom{$^*$}}{1.9} & \cg{0.751$^*$}{8.4} & \cg{0.808$^*$}{11.0} & \cg{0.653$^*$}{9.2} & \cg{0.760$^*$}{2.6} & \cg{0.824$^*$}{5.5} & \cg{0.671\hphantom{$^*$}}{2.4} & \cg{0.712$^*$}{30.2} & \cg{0.759$^*$}{30.4} & \cg{0.609$^*$}{47.5} & \cg{0.747$^*$}{4.2} & \cg{\textbf{0.815}$^*$}{7.2} & \cg{0.648$^*$}{4.5} \\
\cVotes{} & \cg{\underline{0.749}$^*$}{2.7} & \cg{\underline{0.791}$^*$}{3.3} & \cg{0.664$^*$}{3.6} & \cg{0.750$^*$}{8.2} & \cg{0.802$^*$}{10.2} & \cg{0.652$^*$}{9.0} & \cg{0.771$^*$}{4.0} & \cg{0.832$^*$}{6.5} & \cg{0.683$^*$}{4.3} & \cg{0.733$^*$}{34.0} & \cg{0.781$^*$}{34.2} & \cg{0.637$^*$}{54.2} & \cg{0.738$^*$}{2.9} & \cg{0.794$^*$}{4.5} & \cg{0.640$^*$}{3.2} \\
\cTargets{} & \cg{\underline{0.749}$^*$}{2.7} & \cg{0.787$^*$}{2.7} & \cg{\underline{0.667}$^*$}{4.1} & \cg{0.760$^*$}{9.7} & \cg{\textbf{0.818}$^*$}{12.4} & \cg{0.663$^*$}{10.9} & \cg{\textbf{0.777}$^*$}{4.9} & \cg{\underline{0.834}$^*$}{6.8} & \cg{\textbf{0.692}$^*$}{5.6} & \cg{\underline{0.752}$^*$}{37.5} & \cg{\underline{0.803}$^*$}{38.0} & \cg{\textbf{0.662}$^*$}{60.3} & \cg{0.752$^*$}{4.9} & \cg{0.809$^*$}{6.4} & \cg{0.655$^*$}{5.6} \\
\cDemo{} & \cg{0.731\hphantom{$^*$}}{0.3} & \cg{0.765\hphantom{$^*$}}{-0.1} & \cg{0.648\hphantom{$^*$}}{1.1} & \cg{0.724$^*$}{4.5} & \cg{0.767$^*$}{5.4} & \cg{0.630$^*$}{5.4} & \cg{0.761$^*$}{2.7} & \cg{0.802$^*$}{2.7} & \cg{0.684$^*$}{4.4} & \cg{0.638$^*$}{16.6} & \cg{0.678$^*$}{16.5} & \cg{0.518$^*$}{25.4} & \cg{0.746$^*$}{4.0} & \cg{0.794$^*$}{4.5} & \cg{0.659$^*$}{6.3} \\
\midrule
\multicolumn{16}{l}{\textit{Refined, $N=10$}} \\
\cLabel{} & \cg{0.728\hphantom{$^*$}}{-0.1} & \cg{0.764\hphantom{$^*$}}{-0.3} & \cg{0.646\hphantom{$^*$}}{0.8} & \cg{0.744$^*$}{7.4} & \cg{0.796$^*$}{9.3} & \cg{0.650$^*$}{8.7} & \cg{0.763$^*$}{3.0} & \cg{0.825$^*$}{5.6} & \cg{0.678\hphantom{$^*$}}{3.5} & \cg{0.696$^*$}{27.2} & \cg{0.740$^*$}{27.1} & \cg{0.589$^*$}{42.6} & \cg{0.744$^*$}{3.8} & \cg{0.812$^*$}{6.8} & \cg{0.644$^*$}{3.9} \\
\cVotes{} & \cg{0.748$^*$}{2.6} & \cg{\textbf{0.793}$^*$}{3.5} & \cg{0.658\hphantom{$^*$}}{2.7} & \cg{0.745$^*$}{7.5} & \cg{0.796$^*$}{9.3} & \cg{0.646$^*$}{8.0} & \cg{\underline{0.772}$^*$}{4.2} & \cg{\textbf{0.836}$^*$}{7.0} & \cg{0.683$^*$}{4.3} & \cg{0.724$^*$}{32.4} & \cg{0.771$^*$}{32.5} & \cg{0.627$^*$}{51.8} & \cg{0.741$^*$}{3.3} & \cg{0.798$^*$}{5.0} & \cg{0.643$^*$}{3.7} \\
\cTargets{}$^{(9)}$ & \cg{\textbf{0.755}$^*$}{3.6} & \cg{\textbf{0.793}$^*$}{3.5} & \cg{\textbf{0.678}$^*$}{5.8} & \cg{\underline{0.761}$^*$}{9.8} & \cg{\underline{0.815}$^*$}{12.0} & \cg{\underline{0.667}$^*$}{11.5} & \cg{0.771$^*$}{4.0} & \cg{0.828$^*$}{6.0} & \cg{0.684$^*$}{4.4} & \cg{\textbf{0.753}$^*$}{37.7} & \cg{\textbf{0.804}$^*$}{38.1} & \cg{\textbf{0.662}$^*$}{60.3} & \cg{0.757$^*$}{5.6} & \cg{\underline{0.814}$^*$}{7.1} & \cg{0.661$^*$}{6.6} \\
\cDemo{}$^{(9)}$ & \cg{0.726\hphantom{$^*$}}{-0.4} & \cg{0.761\hphantom{$^*$}}{-0.7} & \cg{0.640\hphantom{$^*$}}{-0.2} & \cg{0.727$^*$}{4.9} & \cg{0.776$^*$}{6.6} & \cg{0.628$^*$}{5.0} & \cg{0.756$^*$}{2.0} & \cg{0.800$^*$}{2.4} & \cg{0.672\hphantom{$^*$}}{2.6} & \cg{0.654$^*$}{19.6} & \cg{0.696$^*$}{19.6} & \cg{0.536$^*$}{29.8} & \cg{0.752$^*$}{4.9} & \cg{0.804$^*$}{5.8} & \cg{0.662$^*$}{6.8} \\
\bottomrule
\end{tabular}

  \end{adjustbox}
  \caption{Macro-F1 on the MHS held-out set (all comments, agreement and disagreement subsets) for the guidelines induced from disagreement posts at the seed (round 0) and after $N=5$ and $N=10$ refinement rounds, with the baselines. Marks as in Table~\ref{tab:pools}; $^{(k)}$: refinement rejected the later rounds, so the round-$k$ guideline was used.}
  \label{tab:main-all}
\end{table*}

\begin{table*}[t]
  \centering
  \small
\begin{tabular}{l S[table-format=2.0] S[table-format=1.3, table-space-text-post={$^{*}$}] S[table-format=1.3, table-space-text-post={$^{*}$}] S[table-format=1.3, table-space-text-post={$^{*}$}] S[table-format=1.3, table-space-text-post={$^{*}$}] S[table-format=1.3, table-space-text-post={$^{*}$}] }
\toprule
Prompt & {Hate} & {\textsc{Llama}} & {\textsc{Qwen}} & {\textsc{Nemo}} & {\textsc{Phi}} & {\textsc{OLMo}} \\
\midrule
Zero-shot & {--} & 0.729 & 0.693 & 0.741 & 0.547 & 0.717 \\
10-shot & 3 & 0.659$^{*}$ & 0.733$^{*}$ & 0.738 & 0.711$^{*}$ & 0.758$^{*}$ \\
20-shot & 7 & 0.687$^{*}$ & 0.758$^{*}$ & 0.761$^{*}$ & 0.731$^{*}$ & 0.764$^{*}$ \\
30-shot & 10 & 0.692$^{*}$ & 0.768$^{*}$ & 0.765$^{*}$ & \bfseries 0.758$^{*}$ & \bfseries 0.776$^{*}$ \\
40-shot & 14 & 0.686$^{*}$ & 0.772$^{*}$ & 0.775$^{*}$ & 0.751$^{*}$ & 0.771$^{*}$ \\
50-shot & 17 & 0.696$^{*}$ & 0.779$^{*}$ & \bfseries 0.787$^{*}$ & 0.740$^{*}$ & 0.764$^{*}$ \\
60-shot & 20 & 0.708$^{*}$ & \bfseries 0.790$^{*}$ & 0.786$^{*}$ & 0.748$^{*}$ & 0.767$^{*}$ \\
70-shot & 24 & 0.729 & 0.779$^{*}$ & 0.772$^{*}$ & 0.719$^{*}$ & 0.773$^{*}$ \\
80-shot & 27 & 0.720 & 0.768$^{*}$ & 0.767$^{*}$ & 0.710$^{*}$ & 0.769$^{*}$ \\
\midrule
Best guideline & {--} & \bfseries 0.755$^{*}$ & 0.761$^{*}$ & 0.777$^{*}$ & 0.753$^{*}$ & 0.757$^{*}$ \\
\bottomrule
\end{tabular}

  \caption{Macro-F1 on all MHS held-out comments with $k$ of the 80 seed posts as
           demonstrations (nested subsets at the 80 posts' hate rate; Hate: hateful
           demonstrations), with \textsc{zero-shot} and the best guideline. Bold: best per
           classifier. $^*$: differs from \textsc{zero-shot} (paired bootstrap,
           Holm-corrected $p<0.05$; the subsets $k<80$ form their own family).}
  \label{tab:shots}
\end{table*}

\begin{table*}[t]
  \centering
  \small
\begin{tabular}{l S[table-format=5.0] S[table-format=2.1] S[table-format=1.3] S[table-format=1.3] S[table-format=1.3] S[table-format=1.3] S[table-format=1.3] S[table-format=2.1] S[table-format=2.1]}
\toprule
 & & & \multicolumn{5}{c}{Macro-F1} & \multicolumn{2}{c}{Mean (\%)} \\
\cmidrule(lr){4-8} \cmidrule(lr){9-10}
Target & {$n$} & {Hate \%} & {\textsc{Llama}} & {\textsc{Qwen}} & {\textsc{Nemo}} & {\textsc{Phi}} & {\textsc{OLMo}} & {Rec.} & {FPR} \\
\midrule
White people & 430 & 20.2 & 0.574 & 0.580 & 0.661 & 0.588 & 0.600 & 78.9 & 39.4 \\
Women & 1507 & 24.9 & 0.556 & 0.592 & 0.724 & 0.531 & 0.650 & 89.1 & 46.5 \\
Latinx people & 275 & 74.5 & 0.648 & 0.629 & 0.597 & 0.649 & 0.614 & 89.2 & 65.4 \\
Gay people & 1837 & 39.1 & 0.628 & 0.614 & 0.679 & 0.629 & 0.631 & 91.3 & 53.7 \\
Jews & 1902 & 72.7 & 0.651 & 0.658 & 0.630 & 0.628 & 0.640 & 93.6 & 68.1 \\
Black people & 3106 & 71.3 & 0.645 & 0.609 & 0.675 & 0.681 & 0.642 & 94.4 & 66.7 \\
Middle Eastern people & 622 & 67.4 & 0.673 & 0.694 & 0.677 & 0.656 & 0.678 & 92.1 & 59.4 \\
Muslims & 1998 & 57.0 & 0.681 & 0.689 & 0.693 & 0.668 & 0.711 & 84.3 & 47.0 \\
Asian people & 363 & 41.6 & 0.659 & 0.719 & 0.717 & 0.650 & 0.705 & 83.2 & 40.9 \\
Immigrants & 848 & 20.6 & 0.712 & 0.741 & 0.752 & 0.725 & 0.739 & 80.6 & 21.5 \\
\bottomrule
\end{tabular}

  \caption{HateXplain by target group (communities named by at least two annotators, mapped to the MHS groups; groups with at least 100 posts), lowest macro-F1 first. Columns as in Table~\ref{tab:targets}; means over the five classifiers.}
  \label{tab:ood-targets}
\end{table*}

\begin{table*}[t]
  \centering
  \small
\begin{tabular}{l S[table-format=1.3, table-space-text-post={$^{*}$}] S[table-format=1.3, table-space-text-post={$^{*}$}] S[table-format=1.3, table-space-text-post={$^{*}$}] S[table-format=1.3, table-space-text-post={$^{*}$}] S[table-format=1.3, table-space-text-post={$^{*}$}] }
\toprule
 & {\textsc{Llama}} & {\textsc{Qwen}} & {\textsc{Nemo}} & {\textsc{Phi}} & {\textsc{OLMo}} \\
\midrule
\multicolumn{6}{l}{\textit{Twitter} ($n=8{,}778$; 8.0\% hate)} \\
\quad Zero-shot & 0.520 & 0.494 & 0.546 & 0.305 & 0.518 \\
\quad \cTargets{} ($N=10$) & 0.540$^{*}$ & 0.541$^{*}$ & 0.628$^{*}$ & 0.544$^{*}$ & 0.571$^{*}$ \\
\midrule
\multicolumn{6}{l}{\textit{Gab} ($n=10{,}423$; 50.1\% hate)} \\
\quad Zero-shot & 0.674 & 0.657 & 0.667 & 0.512 & 0.659 \\
\quad \cTargets{} ($N=10$) & 0.713$^{*}$ & 0.722$^{*}$ & 0.740$^{*}$ & 0.730$^{*}$ & 0.728$^{*}$ \\
\bottomrule
\end{tabular}

  \caption{HateXplain by platform: macro-F1 of \textsc{zero-shot} and of the \cTargets{} guideline ($N=10$). Marks as in Table~\ref{tab:platforms}.}
  \label{tab:ood-platforms}
\end{table*}

\begin{table*}[t]
  \centering
  \small
\begin{tabular}{l S[table-format=2.1] S[table-format=2.1] S[table-format=2.1] S[table-format=2.1] S[table-format=2.1] S[table-format=2.1] }
\toprule
 & \multicolumn{2}{c}{All posts} & \multicolumn{2}{c}{Jews} & \multicolumn{2}{c}{Black people} \\
\cmidrule(lr){2-3} \cmidrule(lr){4-5} \cmidrule(lr){6-7}
Classifier & {Off.} & {Norm.} & {Off.} & {Norm.} & {Off.} & {Norm.} \\
\midrule
\textsc{Llama} & 60.1 & 26.1 & 78.3 & 35.3 & 71.8 & 58.5 \\
\textsc{Qwen} & 59.1 & 23.9 & 76.6 & 36.1 & 77.1 & 69.4 \\
\textsc{Nemo} & 45.3 & 17.0 & 80.3 & 40.3 & 66.8 & 49.2 \\
\textsc{Phi} & 49.4 & 23.3 & 71.3 & 37.8 & 57.9 & 45.1 \\
\textsc{OLMo} & 55.3 & 22.1 & 78.8 & 39.5 & 73.9 & 60.1 \\
\midrule
Posts ($n$) & {5{,}480} & {7{,}814} & {401} & {119} & {698} & {193} \\
\bottomrule
\end{tabular}

  \caption{HateXplain: false-positive rate (\%) of the \cTargets{} guideline ($N=10$) on the non-hateful posts that the annotator majority labelled offensive (Off.) or normal (Norm.), on all posts and on posts about Jews and Black people. Last row: number of non-hateful posts in each column.}
  \label{tab:ood-offensive}
\end{table*}

\begin{table*}[t]
  \centering
  \small
  \setlength{\tabcolsep}{3.5pt}
  \begin{adjustbox}{max width=\textwidth}
\begin{tabular}{l@{\hspace{4pt}}cc@{\hspace{4pt}}cc@{\hspace{4pt}}cc@{\hspace{4pt}}cc@{\hspace{4pt}}cc}
\toprule
 & \multicolumn{2}{c}{\textsc{Llama}} & \multicolumn{2}{c}{\textsc{Qwen}} & \multicolumn{2}{c}{\textsc{Nemo}} & \multicolumn{2}{c}{\textsc{Phi}} & \multicolumn{2}{c}{\textsc{OLMo}} \\
\cmidrule(lr){2-3} \cmidrule(lr){4-5} \cmidrule(lr){6-7} \cmidrule(lr){8-9} \cmidrule(lr){10-11}
Condition & All & Dis. & All & Dis. & All & Dis. & All & Dis. & All & Dis. \\
\midrule
\multicolumn{11}{l}{\textit{Baselines}} \\
Zero-shot & 0.700\hphantom{$^{*\dagger\ddagger}$} & 0.617\hphantom{$^{*\dagger\ddagger}$} & 0.666\hphantom{$^{*\dagger\ddagger}$} & 0.570\hphantom{$^{*\dagger\ddagger}$} & 0.712\hphantom{$^{*\dagger\ddagger}$} & 0.634\hphantom{$^{*\dagger\ddagger}$} & 0.512\hphantom{$^{*\dagger\ddagger}$} & 0.393\hphantom{$^{*\dagger\ddagger}$} & 0.687\hphantom{$^{*\dagger\ddagger}$} & 0.596\hphantom{$^{*\dagger\ddagger}$} \\
80-shot (all platforms) & \cg{0.702\hphantom{$^{*\dagger\ddagger}$}}{0.3} & \cg{0.616\hphantom{$^{*\dagger\ddagger}$}}{-0.2} & \cg{0.746\rlap{$^{*}$}\hphantom{$^{*\dagger\ddagger}$}}{12.0} & \cg{0.654\rlap{$^{*}$}\hphantom{$^{*\dagger\ddagger}$}}{14.7} & \cg{0.748\rlap{$^{*}$}\hphantom{$^{*\dagger\ddagger}$}}{5.1} & \cg{0.672\rlap{$^{*}$}\hphantom{$^{*\dagger\ddagger}$}}{6.0} & \cg{0.684\rlap{$^{*}$}\hphantom{$^{*\dagger\ddagger}$}}{33.6} & \cg{0.595\rlap{$^{*}$}\hphantom{$^{*\dagger\ddagger}$}}{51.4} & \cg{0.747\rlap{$^{*}$}\hphantom{$^{*\dagger\ddagger}$}}{8.7} & \cg{0.664\rlap{$^{*}$}\hphantom{$^{*\dagger\ddagger}$}}{11.4} \\
80-shot (Reddit posts) & \cg{0.697\hphantom{$^{*\dagger\ddagger}$}}{-0.4} & \cg{0.613\hphantom{$^{*\dagger\ddagger}$}}{-0.6} & \cg{0.736\rlap{$^{*}$}\hphantom{$^{*\dagger\ddagger}$}}{10.5} & \cg{0.648\rlap{$^{*}$}\hphantom{$^{*\dagger\ddagger}$}}{13.7} & \cg{0.712\hphantom{$^{*\dagger\ddagger}$}}{0.0} & \cg{0.627\hphantom{$^{*\dagger\ddagger}$}}{-1.1} & \cg{0.635\rlap{$^{*}$}\hphantom{$^{*\dagger\ddagger}$}}{24.0} & \cg{0.525\rlap{$^{*}$}\hphantom{$^{*\dagger\ddagger}$}}{33.6} & \cg{0.730\rlap{$^{*}$}\hphantom{$^{*\dagger\ddagger}$}}{6.3} & \cg{0.649\rlap{$^{*}$}\hphantom{$^{*\dagger\ddagger}$}}{8.9} \\
\midrule
\multicolumn{11}{l}{\textit{Seed guideline (round 0)}} \\
\cTargets{} (all platforms) & \cg{0.705\hphantom{$^{*\dagger\ddagger}$}}{0.7} & \cg{0.606\hphantom{$^{*\dagger\ddagger}$}}{-1.8} & \cg{0.730\rlap{$^{*}$}\hphantom{$^{*\dagger\ddagger}$}}{9.6} & \cg{0.631\rlap{$^{*}$}\hphantom{$^{*\dagger\ddagger}$}}{10.7} & \cg{0.748\rlap{$^{*}$}\hphantom{$^{*\dagger\ddagger}$}}{5.1} & \cg{0.653\hphantom{$^{*\dagger\ddagger}$}}{3.0} & \cg{0.729\rlap{$^{*}$}\hphantom{$^{*\dagger\ddagger}$}}{42.4} & \cg{0.634\rlap{$^{*}$}\hphantom{$^{*\dagger\ddagger}$}}{61.3} & \cg{0.729\rlap{$^{*}$}\hphantom{$^{*\dagger\ddagger}$}}{6.1} & \cg{0.628\rlap{$^{*}$}\hphantom{$^{*\dagger\ddagger}$}}{5.4} \\
\cTargets{} (Reddit only) & \cg{0.711\rlap{$^{\ddagger}$}\hphantom{$^{*\dagger\ddagger}$}}{1.6} & \cg{0.623\hphantom{$^{*\dagger\ddagger}$}}{1.0} & \cg{0.714\rlap{$^{*\dagger\ddagger}$}\hphantom{$^{*\dagger\ddagger}$}}{7.2} & \cg{0.620\rlap{$^{*\ddagger}$}\hphantom{$^{*\dagger\ddagger}$}}{8.8} & \cg{0.758\rlap{$^{*\ddagger}$}\hphantom{$^{*\dagger\ddagger}$}}{6.5} & \cg{0.677\rlap{$^{*\dagger\ddagger}$}\hphantom{$^{*\dagger\ddagger}$}}{6.8} & \cg{0.655\rlap{$^{*\dagger\ddagger}$}\hphantom{$^{*\dagger\ddagger}$}}{27.9} & \cg{0.543\rlap{$^{*\dagger}$}\hphantom{$^{*\dagger\ddagger}$}}{38.2} & \cg{0.733\rlap{$^{*}$}\hphantom{$^{*\dagger\ddagger}$}}{6.7} & \cg{0.647\rlap{$^{*}$}\hphantom{$^{*\dagger\ddagger}$}}{8.6} \\
\midrule
\multicolumn{11}{l}{\textit{Refined, $N=5$}} \\
\cTargets{} (all platforms) & \cg{0.734\rlap{$^{*}$}\hphantom{$^{*\dagger\ddagger}$}}{4.9} & \cg{0.652\rlap{$^{*}$}\hphantom{$^{*\dagger\ddagger}$}}{5.7} & \cg{0.739\rlap{$^{*}$}\hphantom{$^{*\dagger\ddagger}$}}{11.0} & \cg{0.642\rlap{$^{*}$}\hphantom{$^{*\dagger\ddagger}$}}{12.6} & \cg{0.758\rlap{$^{*}$}\hphantom{$^{*\dagger\ddagger}$}}{6.5} & \cg{0.675\rlap{$^{*}$}\hphantom{$^{*\dagger\ddagger}$}}{6.5} & \cg{0.729\rlap{$^{*}$}\hphantom{$^{*\dagger\ddagger}$}}{42.4} & \cg{0.637\rlap{$^{*}$}\hphantom{$^{*\dagger\ddagger}$}}{62.1} & \cg{0.725\rlap{$^{*}$}\hphantom{$^{*\dagger\ddagger}$}}{5.5} & \cg{0.632\rlap{$^{*}$}\hphantom{$^{*\dagger\ddagger}$}}{6.0} \\
\cTargets{} (Reddit only) & \cg{0.706\rlap{$^{\dagger}$}\hphantom{$^{*\dagger\ddagger}$}}{0.9} & \cg{0.627\rlap{$^{\dagger}$}\hphantom{$^{*\dagger\ddagger}$}}{1.6} & \cg{0.717\rlap{$^{*\dagger\ddagger}$}\hphantom{$^{*\dagger\ddagger}$}}{7.7} & \cg{0.627\rlap{$^{*}$}\hphantom{$^{*\dagger\ddagger}$}}{10.0} & \cg{0.739\rlap{$^{*\dagger\ddagger}$}\hphantom{$^{*\dagger\ddagger}$}}{3.8} & \cg{0.657\rlap{$^{\ddagger}$}\hphantom{$^{*\dagger\ddagger}$}}{3.6} & \cg{0.661\rlap{$^{*\dagger\ddagger}$}\hphantom{$^{*\dagger\ddagger}$}}{29.1} & \cg{0.559\rlap{$^{*\dagger\ddagger}$}\hphantom{$^{*\dagger\ddagger}$}}{42.2} & \cg{0.732\rlap{$^{*}$}\hphantom{$^{*\dagger\ddagger}$}}{6.6} & \cg{0.650\rlap{$^{*}$}\hphantom{$^{*\dagger\ddagger}$}}{9.1} \\
\midrule
\multicolumn{11}{l}{\textit{Refined, $N=10$}} \\
\cTargets{} (all platforms) & \cg{0.741\rlap{$^{*(9)}$}\hphantom{$^{*\dagger\ddagger}$}}{5.9} & \cg{0.663\rlap{$^{*(9)}$}\hphantom{$^{*\dagger\ddagger}$}}{7.5} & \cg{0.737\rlap{$^{*(9)}$}\hphantom{$^{*\dagger\ddagger}$}}{10.7} & \cg{0.644\rlap{$^{*(9)}$}\hphantom{$^{*\dagger\ddagger}$}}{13.0} & \cg{0.750\rlap{$^{*(9)}$}\hphantom{$^{*\dagger\ddagger}$}}{5.3} & \cg{0.665\rlap{$^{*(9)}$}\hphantom{$^{*\dagger\ddagger}$}}{4.9} & \cg{0.730\rlap{$^{*(9)}$}\hphantom{$^{*\dagger\ddagger}$}}{42.6} & \cg{0.640\rlap{$^{*(9)}$}\hphantom{$^{*\dagger\ddagger}$}}{62.8} & \cg{0.730\rlap{$^{*(9)}$}\hphantom{$^{*\dagger\ddagger}$}}{6.3} & \cg{0.636\rlap{$^{*(9)}$}\hphantom{$^{*\dagger\ddagger}$}}{6.7} \\
\cTargets{} (Reddit only) & \cg{0.718\rlap{$^{*\dagger\ddagger}$}\hphantom{$^{*\dagger\ddagger}$}}{2.6} & \cg{0.638\rlap{$^{\dagger\ddagger}$}\hphantom{$^{*\dagger\ddagger}$}}{3.4} & \cg{0.727\rlap{$^{*\dagger}$}\hphantom{$^{*\dagger\ddagger}$}}{9.2} & \cg{0.635\rlap{$^{*}$}\hphantom{$^{*\dagger\ddagger}$}}{11.4} & \cg{0.754\rlap{$^{*\ddagger}$}\hphantom{$^{*\dagger\ddagger}$}}{5.9} & \cg{0.680\rlap{$^{*\ddagger}$}\hphantom{$^{*\dagger\ddagger}$}}{7.3} & \cg{0.680\rlap{$^{*\dagger\ddagger}$}\hphantom{$^{*\dagger\ddagger}$}}{32.8} & \cg{0.582\rlap{$^{*\dagger\ddagger}$}\hphantom{$^{*\dagger\ddagger}$}}{48.1} & \cg{0.731\rlap{$^{*}$}\hphantom{$^{*\dagger\ddagger}$}}{6.4} & \cg{0.645\rlap{$^{*}$}\hphantom{$^{*\dagger\ddagger}$}}{8.2} \\
\bottomrule
\end{tabular}

  \end{adjustbox}
    \caption{Platform ablation, guideline induced from Reddit posts only: macro-F1 on the MHS held-out comments from Twitter and YouTube, all comments ($n=3{,}890$) and the disagreement subset (Disagr., $n=1{,}577$), at rounds 0, 5 and 10. Marks as in Table~\ref{tab:platform-transfer}.}
  \label{tab:platform-reddit}
\end{table*}

\begin{table*}[t]
  \centering
  \small
  \setlength{\tabcolsep}{3.5pt}
  \begin{adjustbox}{max width=\textwidth}
\begin{tabular}{l@{\hspace{4pt}}cc@{\hspace{4pt}}cc@{\hspace{4pt}}cc@{\hspace{4pt}}cc@{\hspace{4pt}}cc}
\toprule
 & \multicolumn{2}{c}{\textsc{Llama}} & \multicolumn{2}{c}{\textsc{Qwen}} & \multicolumn{2}{c}{\textsc{Nemo}} & \multicolumn{2}{c}{\textsc{Phi}} & \multicolumn{2}{c}{\textsc{OLMo}} \\
\cmidrule(lr){2-3} \cmidrule(lr){4-5} \cmidrule(lr){6-7} \cmidrule(lr){8-9} \cmidrule(lr){10-11}
Condition & All & Dis. & All & Dis. & All & Dis. & All & Dis. & All & Dis. \\
\midrule
\multicolumn{11}{l}{\textit{Baselines}} \\
Zero-shot & 0.746\hphantom{$^{*\dagger\ddagger}$} & 0.657\hphantom{$^{*\dagger\ddagger}$} & 0.711\hphantom{$^{*\dagger\ddagger}$} & 0.621\hphantom{$^{*\dagger\ddagger}$} & 0.756\hphantom{$^{*\dagger\ddagger}$} & 0.667\hphantom{$^{*\dagger\ddagger}$} & 0.566\hphantom{$^{*\dagger\ddagger}$} & 0.432\hphantom{$^{*\dagger\ddagger}$} & 0.735\hphantom{$^{*\dagger\ddagger}$} & 0.636\hphantom{$^{*\dagger\ddagger}$} \\
80-shot (all platforms) & \cg{0.732\rlap{$^{*}$}\hphantom{$^{*\dagger\ddagger}$}}{-1.9} & \cg{0.640\hphantom{$^{*\dagger\ddagger}$}}{-2.6} & \cg{0.783\rlap{$^{*}$}\hphantom{$^{*\dagger\ddagger}$}}{10.1} & \cg{0.703\rlap{$^{*}$}\hphantom{$^{*\dagger\ddagger}$}}{13.2} & \cg{0.777\rlap{$^{*}$}\hphantom{$^{*\dagger\ddagger}$}}{2.8} & \cg{0.689\rlap{$^{*}$}\hphantom{$^{*\dagger\ddagger}$}}{3.3} & \cg{0.729\rlap{$^{*}$}\hphantom{$^{*\dagger\ddagger}$}}{28.8} & \cg{0.640\rlap{$^{*}$}\hphantom{$^{*\dagger\ddagger}$}}{48.1} & \cg{0.780\rlap{$^{*}$}\hphantom{$^{*\dagger\ddagger}$}}{6.1} & \cg{0.701\rlap{$^{*}$}\hphantom{$^{*\dagger\ddagger}$}}{10.2} \\
80-shot (Twitter posts) & \cg{0.734\rlap{$^{*}$}\hphantom{$^{*\dagger\ddagger}$}}{-1.6} & \cg{0.651\hphantom{$^{*\dagger\ddagger}$}}{-0.9} & \cg{0.770\rlap{$^{*}$}\hphantom{$^{*\dagger\ddagger}$}}{8.3} & \cg{0.707\rlap{$^{*}$}\hphantom{$^{*\dagger\ddagger}$}}{13.8} & \cg{0.771\rlap{$^{*}$}\hphantom{$^{*\dagger\ddagger}$}}{2.0} & \cg{0.690\rlap{$^{*}$}\hphantom{$^{*\dagger\ddagger}$}}{3.4} & \cg{0.228\rlap{$^{*}$}\hphantom{$^{*\dagger\ddagger}$}}{-59.7} & \cg{0.298\rlap{$^{*}$}\hphantom{$^{*\dagger\ddagger}$}}{-31.0} & \cg{0.784\rlap{$^{*}$}\hphantom{$^{*\dagger\ddagger}$}}{6.7} & \cg{0.710\rlap{$^{*}$}\hphantom{$^{*\dagger\ddagger}$}}{11.6} \\
\midrule
\multicolumn{11}{l}{\textit{Seed guideline (round 0)}} \\
\cTargets{} (all platforms) & \cg{0.741\hphantom{$^{*\dagger\ddagger}$}}{-0.7} & \cg{0.656\hphantom{$^{*\dagger\ddagger}$}}{-0.2} & \cg{0.774\rlap{$^{*}$}\hphantom{$^{*\dagger\ddagger}$}}{8.9} & \cg{0.684\rlap{$^{*}$}\hphantom{$^{*\dagger\ddagger}$}}{10.1} & \cg{0.791\rlap{$^{*}$}\hphantom{$^{*\dagger\ddagger}$}}{4.6} & \cg{0.708\rlap{$^{*}$}\hphantom{$^{*\dagger\ddagger}$}}{6.1} & \cg{0.768\rlap{$^{*}$}\hphantom{$^{*\dagger\ddagger}$}}{35.7} & \cg{0.677\rlap{$^{*}$}\hphantom{$^{*\dagger\ddagger}$}}{56.7} & \cg{0.768\rlap{$^{*}$}\hphantom{$^{*\dagger\ddagger}$}}{4.5} & \cg{0.670\rlap{$^{*}$}\hphantom{$^{*\dagger\ddagger}$}}{5.3} \\
\cTargets{} (Twitter only) & \cg{0.730\rlap{$^{*\dagger}$}\hphantom{$^{*\dagger\ddagger}$}}{-2.1} & \cg{0.646\hphantom{$^{*\dagger\ddagger}$}}{-1.7} & \cg{0.769\rlap{$^{*}$}\hphantom{$^{*\dagger\ddagger}$}}{8.2} & \cg{0.687\rlap{$^{*}$}\hphantom{$^{*\dagger\ddagger}$}}{10.6} & \cg{0.782\rlap{$^{*}$}\hphantom{$^{*\dagger\ddagger}$}}{3.4} & \cg{0.696\rlap{$^{*}$}\hphantom{$^{*\dagger\ddagger}$}}{4.3} & \cg{0.759\rlap{$^{*\dagger\ddagger}$}\hphantom{$^{*\dagger\ddagger}$}}{34.1} & \cg{0.675\rlap{$^{*\ddagger}$}\hphantom{$^{*\dagger\ddagger}$}}{56.3} & \cg{0.775\rlap{$^{*}$}\hphantom{$^{*\dagger\ddagger}$}}{5.4} & \cg{0.690\rlap{$^{*}$}\hphantom{$^{*\dagger\ddagger}$}}{8.5} \\
\midrule
\multicolumn{11}{l}{\textit{Refined, $N=5$}} \\
\cTargets{} (all platforms) & \cg{0.758\rlap{$^{*}$}\hphantom{$^{*\dagger\ddagger}$}}{1.6} & \cg{0.682\rlap{$^{*}$}\hphantom{$^{*\dagger\ddagger}$}}{3.8} & \cg{0.776\rlap{$^{*}$}\hphantom{$^{*\dagger\ddagger}$}}{9.1} & \cg{0.689\rlap{$^{*}$}\hphantom{$^{*\dagger\ddagger}$}}{11.0} & \cg{0.791\rlap{$^{*}$}\hphantom{$^{*\dagger\ddagger}$}}{4.6} & \cg{0.709\rlap{$^{*}$}\hphantom{$^{*\dagger\ddagger}$}}{6.3} & \cg{0.770\rlap{$^{*}$}\hphantom{$^{*\dagger\ddagger}$}}{36.0} & \cg{0.682\rlap{$^{*}$}\hphantom{$^{*\dagger\ddagger}$}}{57.9} & \cg{0.770\rlap{$^{*}$}\hphantom{$^{*\dagger\ddagger}$}}{4.8} & \cg{0.676\rlap{$^{*}$}\hphantom{$^{*\dagger\ddagger}$}}{6.3} \\
\cTargets{} (Twitter only) & \cg{0.759\rlap{$^{*\ddagger}$}\hphantom{$^{*\dagger\ddagger}$}}{1.7} & \cg{0.689\rlap{$^{*\ddagger}$}\hphantom{$^{*\dagger\ddagger}$}}{4.9} & \cg{0.777\rlap{$^{*}$}\hphantom{$^{*\dagger\ddagger}$}}{9.3} & \cg{0.702\rlap{$^{*}$}\hphantom{$^{*\dagger\ddagger}$}}{13.0} & \cg{0.785\rlap{$^{*\ddagger}$}\hphantom{$^{*\dagger\ddagger}$}}{3.8} & \cg{0.705\rlap{$^{*}$}\hphantom{$^{*\dagger\ddagger}$}}{5.7} & \cg{0.758\rlap{$^{*\dagger\ddagger}$}\hphantom{$^{*\dagger\ddagger}$}}{33.9} & \cg{0.676\rlap{$^{*\ddagger}$}\hphantom{$^{*\dagger\ddagger}$}}{56.5} & \cg{0.767\rlap{$^{*\ddagger}$}\hphantom{$^{*\dagger\ddagger}$}}{4.4} & \cg{0.676\rlap{$^{*\ddagger}$}\hphantom{$^{*\dagger\ddagger}$}}{6.3} \\
\midrule
\multicolumn{11}{l}{\textit{Refined, $N=10$}} \\
\cTargets{} (all platforms) & \cg{0.763\rlap{$^{*(9)}$}\hphantom{$^{*\dagger\ddagger}$}}{2.3} & \cg{0.689\rlap{$^{*(9)}$}\hphantom{$^{*\dagger\ddagger}$}}{4.9} & \cg{0.775\rlap{$^{*(9)}$}\hphantom{$^{*\dagger\ddagger}$}}{9.0} & \cg{0.689\rlap{$^{*(9)}$}\hphantom{$^{*\dagger\ddagger}$}}{11.0} & \cg{0.785\rlap{$^{*(9)}$}\hphantom{$^{*\dagger\ddagger}$}}{3.8} & \cg{0.698\rlap{$^{*(9)}$}\hphantom{$^{*\dagger\ddagger}$}}{4.6} & \cg{0.770\rlap{$^{*(9)}$}\hphantom{$^{*\dagger\ddagger}$}}{36.0} & \cg{0.682\rlap{$^{*(9)}$}\hphantom{$^{*\dagger\ddagger}$}}{57.9} & \cg{0.778\rlap{$^{*(9)}$}\hphantom{$^{*\dagger\ddagger}$}}{5.9} & \cg{0.686\rlap{$^{*(9)}$}\hphantom{$^{*\dagger\ddagger}$}}{7.9} \\
\cTargets{} (Twitter only) & \cg{0.759\rlap{$^{*\ddagger}$}\hphantom{$^{*\dagger\ddagger}$}}{1.7} & \cg{0.686\rlap{$^{*\ddagger}$}\hphantom{$^{*\dagger\ddagger}$}}{4.4} & \cg{0.756\rlap{$^{*\dagger}$}\hphantom{$^{*\dagger\ddagger}$}}{6.3} & \cg{0.676\rlap{$^{*\ddagger}$}\hphantom{$^{*\dagger\ddagger}$}}{8.9} & \cg{0.782\rlap{$^{*}$}\hphantom{$^{*\dagger\ddagger}$}}{3.4} & \cg{0.705\rlap{$^{*}$}\hphantom{$^{*\dagger\ddagger}$}}{5.7} & \cg{0.761\rlap{$^{*\dagger\ddagger}$}\hphantom{$^{*\dagger\ddagger}$}}{34.5} & \cg{0.676\rlap{$^{*\ddagger}$}\hphantom{$^{*\dagger\ddagger}$}}{56.5} & \cg{0.769\rlap{$^{*\ddagger}$}\hphantom{$^{*\dagger\ddagger}$}}{4.6} & \cg{0.679\rlap{$^{*\ddagger}$}\hphantom{$^{*\dagger\ddagger}$}}{6.8} \\
\bottomrule
\end{tabular}

  \end{adjustbox}
  \caption{Platform ablation, guideline induced from Twitter posts only: macro-F1 on the MHS held-out comments from Reddit and YouTube, all comments ($n=4{,}179$) and the disagreement subset (Disagr., $n=1{,}601$), at rounds 0, 5 and 10. Marks as in Table~\ref{tab:platform-transfer}.}
  \label{tab:platform-twitter}
\end{table*}

\begin{table*}[t]
  \centering
  \small
  \setlength{\tabcolsep}{3.5pt}
  \begin{adjustbox}{max width=\textwidth}
\begin{tabular}{l@{\hspace{4pt}}cc@{\hspace{4pt}}cc@{\hspace{4pt}}cc@{\hspace{4pt}}cc@{\hspace{4pt}}cc}
\toprule
 & \multicolumn{2}{c}{\textsc{Llama}} & \multicolumn{2}{c}{\textsc{Qwen}} & \multicolumn{2}{c}{\textsc{Nemo}} & \multicolumn{2}{c}{\textsc{Phi}} & \multicolumn{2}{c}{\textsc{OLMo}} \\
\cmidrule(lr){2-3} \cmidrule(lr){4-5} \cmidrule(lr){6-7} \cmidrule(lr){8-9} \cmidrule(lr){10-11}
Condition & All & Dis. & All & Dis. & All & Dis. & All & Dis. & All & Dis. \\
\midrule
\multicolumn{11}{l}{\textit{Baselines}} \\
Zero-shot & 0.734\hphantom{$^{*\dagger\ddagger}$} & 0.645\hphantom{$^{*\dagger\ddagger}$} & 0.703\hphantom{$^{*\dagger\ddagger}$} & 0.602\hphantom{$^{*\dagger\ddagger}$} & 0.748\hphantom{$^{*\dagger\ddagger}$} & 0.659\hphantom{$^{*\dagger\ddagger}$} & 0.557\hphantom{$^{*\dagger\ddagger}$} & 0.411\hphantom{$^{*\dagger\ddagger}$} & 0.728\hphantom{$^{*\dagger\ddagger}$} & 0.628\hphantom{$^{*\dagger\ddagger}$} \\
80-shot (all platforms) & \cg{0.725\hphantom{$^{*\dagger\ddagger}$}}{-1.2} & \cg{0.626\hphantom{$^{*\dagger\ddagger}$}}{-2.9} & \cg{0.766\rlap{$^{*}$}\hphantom{$^{*\dagger\ddagger}$}}{9.0} & \cg{0.675\rlap{$^{*}$}\hphantom{$^{*\dagger\ddagger}$}}{12.1} & \cg{0.773\rlap{$^{*}$}\hphantom{$^{*\dagger\ddagger}$}}{3.3} & \cg{0.691\rlap{$^{*}$}\hphantom{$^{*\dagger\ddagger}$}}{4.9} & \cg{0.712\rlap{$^{*}$}\hphantom{$^{*\dagger\ddagger}$}}{27.8} & \cg{0.612\rlap{$^{*}$}\hphantom{$^{*\dagger\ddagger}$}}{48.9} & \cg{0.771\rlap{$^{*}$}\hphantom{$^{*\dagger\ddagger}$}}{5.9} & \cg{0.685\rlap{$^{*}$}\hphantom{$^{*\dagger\ddagger}$}}{9.1} \\
80-shot (YouTube posts) & \cg{0.738\hphantom{$^{*\dagger\ddagger}$}}{0.5} & \cg{0.656\hphantom{$^{*\dagger\ddagger}$}}{1.7} & \cg{0.765\rlap{$^{*}$}\hphantom{$^{*\dagger\ddagger}$}}{8.8} & \cg{0.669\rlap{$^{*}$}\hphantom{$^{*\dagger\ddagger}$}}{11.1} & \cg{0.775\rlap{$^{*}$}\hphantom{$^{*\dagger\ddagger}$}}{3.6} & \cg{0.690\rlap{$^{*}$}\hphantom{$^{*\dagger\ddagger}$}}{4.7} & \cg{0.667\rlap{$^{*}$}\hphantom{$^{*\dagger\ddagger}$}}{19.7} & \cg{0.549\rlap{$^{*}$}\hphantom{$^{*\dagger\ddagger}$}}{33.6} & \cg{0.760\rlap{$^{*}$}\hphantom{$^{*\dagger\ddagger}$}}{4.4} & \cg{0.662\rlap{$^{*}$}\hphantom{$^{*\dagger\ddagger}$}}{5.4} \\
\midrule
\multicolumn{11}{l}{\textit{Seed guideline (round 0)}} \\
\cTargets{} (all platforms) & \cg{0.727\hphantom{$^{*\dagger\ddagger}$}}{-1.0} & \cg{0.630\hphantom{$^{*\dagger\ddagger}$}}{-2.3} & \cg{0.757\rlap{$^{*}$}\hphantom{$^{*\dagger\ddagger}$}}{7.7} & \cg{0.651\rlap{$^{*}$}\hphantom{$^{*\dagger\ddagger}$}}{8.1} & \cg{0.773\rlap{$^{*}$}\hphantom{$^{*\dagger\ddagger}$}}{3.3} & \cg{0.682\hphantom{$^{*\dagger\ddagger}$}}{3.5} & \cg{0.751\rlap{$^{*}$}\hphantom{$^{*\dagger\ddagger}$}}{34.8} & \cg{0.654\rlap{$^{*}$}\hphantom{$^{*\dagger\ddagger}$}}{59.1} & \cg{0.755\rlap{$^{*}$}\hphantom{$^{*\dagger\ddagger}$}}{3.7} & \cg{0.654\rlap{$^{*}$}\hphantom{$^{*\dagger\ddagger}$}}{4.1} \\
\cTargets{} (YouTube only) & \cg{0.737\rlap{$^{\dagger}$}\hphantom{$^{*\dagger\ddagger}$}}{0.4} & \cg{0.646\hphantom{$^{*\dagger\ddagger}$}}{0.2} & \cg{0.735\rlap{$^{*\dagger\ddagger}$}\hphantom{$^{*\dagger\ddagger}$}}{4.6} & \cg{0.628\rlap{$^{*\dagger\ddagger}$}\hphantom{$^{*\dagger\ddagger}$}}{4.3} & \cg{0.771\rlap{$^{*}$}\hphantom{$^{*\dagger\ddagger}$}}{3.1} & \cg{0.685\rlap{$^{*}$}\hphantom{$^{*\dagger\ddagger}$}}{3.9} & \cg{0.711\rlap{$^{*\dagger\ddagger}$}\hphantom{$^{*\dagger\ddagger}$}}{27.6} & \cg{0.603\rlap{$^{*\dagger\ddagger}$}\hphantom{$^{*\dagger\ddagger}$}}{46.7} & \cg{0.735\rlap{$^{\dagger\ddagger}$}\hphantom{$^{*\dagger\ddagger}$}}{1.0} & \cg{0.633\rlap{$^{\ddagger}$}\hphantom{$^{*\dagger\ddagger}$}}{0.8} \\
\midrule
\multicolumn{11}{l}{\textit{Refined, $N=5$}} \\
\cTargets{} (all platforms) & \cg{0.752\rlap{$^{*}$}\hphantom{$^{*\dagger\ddagger}$}}{2.5} & \cg{0.667\hphantom{$^{*\dagger\ddagger}$}}{3.4} & \cg{0.765\rlap{$^{*}$}\hphantom{$^{*\dagger\ddagger}$}}{8.8} & \cg{0.658\rlap{$^{*}$}\hphantom{$^{*\dagger\ddagger}$}}{9.3} & \cg{0.781\rlap{$^{*}$}\hphantom{$^{*\dagger\ddagger}$}}{4.4} & \cg{0.696\rlap{$^{*}$}\hphantom{$^{*\dagger\ddagger}$}}{5.6} & \cg{0.752\rlap{$^{*}$}\hphantom{$^{*\dagger\ddagger}$}}{35.0} & \cg{0.661\rlap{$^{*}$}\hphantom{$^{*\dagger\ddagger}$}}{60.8} & \cg{0.759\rlap{$^{*}$}\hphantom{$^{*\dagger\ddagger}$}}{4.3} & \cg{0.658\rlap{$^{*}$}\hphantom{$^{*\dagger\ddagger}$}}{4.8} \\
\cTargets{} (YouTube only) & \cg{0.744\hphantom{$^{*\dagger\ddagger}$}}{1.4} & \cg{0.652\hphantom{$^{*\dagger\ddagger}$}}{1.1} & \cg{0.746\rlap{$^{*\dagger\ddagger}$}\hphantom{$^{*\dagger\ddagger}$}}{6.1} & \cg{0.641\rlap{$^{*\dagger\ddagger}$}\hphantom{$^{*\dagger\ddagger}$}}{6.5} & \cg{0.765\rlap{$^{*\dagger}$}\hphantom{$^{*\dagger\ddagger}$}}{2.3} & \cg{0.674\rlap{$^{\dagger}$}\hphantom{$^{*\dagger\ddagger}$}}{2.3} & \cg{0.710\rlap{$^{*\dagger\ddagger}$}\hphantom{$^{*\dagger\ddagger}$}}{27.5} & \cg{0.601\rlap{$^{*\dagger\ddagger}$}\hphantom{$^{*\dagger\ddagger}$}}{46.2} & \cg{0.744\rlap{$^{*\dagger\ddagger}$}\hphantom{$^{*\dagger\ddagger}$}}{2.2} & \cg{0.639\hphantom{$^{*\dagger\ddagger}$}}{1.8} \\
\midrule
\multicolumn{11}{l}{\textit{Refined, $N=10$}} \\
\cTargets{} (all platforms) & \cg{0.760\rlap{$^{*(9)}$}\hphantom{$^{*\dagger\ddagger}$}}{3.5} & \cg{0.681\rlap{$^{*(9)}$}\hphantom{$^{*\dagger\ddagger}$}}{5.6} & \cg{0.766\rlap{$^{*(9)}$}\hphantom{$^{*\dagger\ddagger}$}}{9.0} & \cg{0.663\rlap{$^{*(9)}$}\hphantom{$^{*\dagger\ddagger}$}}{10.1} & \cg{0.777\rlap{$^{*(9)}$}\hphantom{$^{*\dagger\ddagger}$}}{3.9} & \cg{0.689\rlap{$^{*(9)}$}\hphantom{$^{*\dagger\ddagger}$}}{4.6} & \cg{0.753\rlap{$^{*(9)}$}\hphantom{$^{*\dagger\ddagger}$}}{35.2} & \cg{0.662\rlap{$^{*(9)}$}\hphantom{$^{*\dagger\ddagger}$}}{61.1} & \cg{0.762\rlap{$^{*(9)}$}\hphantom{$^{*\dagger\ddagger}$}}{4.7} & \cg{0.663\rlap{$^{*(9)}$}\hphantom{$^{*\dagger\ddagger}$}}{5.6} \\
\cTargets{} (YouTube only) & \cg{0.740\rlap{$^{\dagger}$}\hphantom{$^{*\dagger\ddagger}$}}{0.8} & \cg{0.649\rlap{$^{\dagger}$}\hphantom{$^{*\dagger\ddagger}$}}{0.6} & \cg{0.741\rlap{$^{*\dagger\ddagger}$}\hphantom{$^{*\dagger\ddagger}$}}{5.4} & \cg{0.638\rlap{$^{*\dagger\ddagger}$}\hphantom{$^{*\dagger\ddagger}$}}{6.0} & \cg{0.768\rlap{$^{*}$}\hphantom{$^{*\dagger\ddagger}$}}{2.7} & \cg{0.678\hphantom{$^{*\dagger\ddagger}$}}{2.9} & \cg{0.713\rlap{$^{*\dagger\ddagger}$}\hphantom{$^{*\dagger\ddagger}$}}{28.0} & \cg{0.604\rlap{$^{*\dagger\ddagger}$}\hphantom{$^{*\dagger\ddagger}$}}{47.0} & \cg{0.738\rlap{$^{\dagger\ddagger}$}\hphantom{$^{*\dagger\ddagger}$}}{1.4} & \cg{0.636\rlap{$^{\dagger\ddagger}$}\hphantom{$^{*\dagger\ddagger}$}}{1.3} \\
\bottomrule
\end{tabular}

  \end{adjustbox}
  \caption{Platform ablation, guideline induced from YouTube posts only: macro-F1 on the MHS held-out comments from Reddit and Twitter, all comments ($n=5{,}095$) and the disagreement subset (Disagr., $n=1{,}952$), at rounds 0, 5 and 10. Marks as in Table~\ref{tab:platform-transfer}.}
  \label{tab:platform-youtube}
\end{table*}

\section{Quality Checks and Consolidation}
\label{app:quality_checks}

Without any checks, revised guidelines tend to gain criteria in every round. Some revisions also fall into repetition loops or are cut off at the output limit, and a truncated guideline then becomes the input of the next round. We therefore reject a revision that $(i)$~is truncated, $(ii)$~lacks a required section, $(iii)$~contains unfilled placeholders from the format template, $(iv)$~repeats lines, $(v)$~is more than $1.5\times$ as long as the guideline it revises, or $(vi)$~has more than 20 \textsc{hate} or 12 \textsc{not hate} criteria. Before applying the last check, we try to bring the revision back to the format's targets of 15 and 10 criteria. When a revision passes checks $(i)-(v)$ but exceeds these targets, a follow-up call (prompt in Appendix~\ref{app:prompts-refinement}) asks the writer to condense it by merging overlapping criteria, keeping one of the original quotes for each criterion and copying the other sections unchanged. The condensed revision replaces the revision if it passes the same checks, has fewer criteria, and contains no new quote. A rejected revision is regenerated at temperature $0.5$, then $0.7$ and then $0.9$, and if every attempt is rejected, the round keeps the previous guideline.

Two further checks apply to the seed and to every revision. First, in every condition and induction pool, each quote must come from a post the writer has been shown: we search these posts for each quote and reject the guideline if a quote is not found, allowing only minor edits such as a corrected spelling, and a criterion that cites several quotes passes only if each of them is found. Second, for \cDemo, whose prompt also asks the writer to explain each disagreement by the annotators' characteristics (Appendices~\ref{app:prompts-induction} and~\ref{app:prompts-refinement}), at most half of the disagreement explanations may leave out these characteristics. A rejected output is retried up to six times (nine for the seed).  The quote check is needed because the writer otherwise invents quotes. In earlier runs without it, which are not reported, 36 of the 65 \cDemo{} criteria at rounds 0, 5 and 10 quoted no post the writer had seen, and the guidelines induced from unanimous or random posts invented part of their quotes, especially for the \textsc{not hate} criteria. Across the runs of Table~\ref{tab:pools}, 4 of the 120 revisions were rejected (only for \cTargets{} and \cDemo{} from disagreement posts was the last revision rejected), so their $N=10$ guideline is that of round~9 (marked $^{(9)}$). All other guidelines reported in this paper passed the check.

\section{Hate Prevalence of the Induction Pools}
\label{app:hate-rate}

The induction pools differ in hate prevalence: 39.1\% of disagreement posts, 19.1\% of unanimous posts, and 27.9\% of randomly sampled posts are hateful. This imbalance could partly explain the advantage of disagreement posts, as exposure to more hateful examples may help the guideline writer identify hate-speech patterns. To examine this possibility, we induce three additional \cTargets{} guidelines with matched prevalence across the pools: disagreement posts subsampled to 19.1\% hate, and unanimous and random posts subsampled to 39.1\% hate. For each condition, we retain all posts from the less prevalent class and randomly sample a fixed number from the other class. All other induction settings remain unchanged, including the 80 seed posts and the quality checks described in Appendix~\ref{app:quality_checks}. We refine each guideline for 10 rounds, as in the main experiments, and evaluate the resulting guidelines ($N=10$) on the MHS held-out set (Table~\ref{tab:hate-rate}).

The results suggest that hate prevalence alone does not account for the advantage of disagreement posts. At the same prevalence of 39.1\%, guidelines induced from disagreement posts achieve the highest mean macro-F1 (0.759, against 0.741 for unanimous and 0.725 for random posts), and significantly outperform those from unanimous posts for four of the five classifiers and those from random posts for all five (paired bootstrap, Holm-corrected per classifier, $p<0.05$). Raising the prevalence of random posts from 27.9\% to 39.1\% does not improve their guidelines (0.725 vs.\ 0.730), and raising that of unanimous posts improves them only for Llama and Qwen.

At the lower prevalence of 19.1\%, however, unanimous posts give the better guideline for three of the five classifiers (mean macro-F1 of 0.741 vs.\ 0.727), and lowering the prevalence of disagreement posts reduces macro-F1 for all five classifiers. Disagreement posts are therefore most useful when hateful posts are well represented, as they are in the natural disagreement pool. These comparisons control only for hate prevalence, not for content or target groups, so they provide descriptive rather than causal evidence.

\begin{table*}[t]
  \centering
  \small
\begin{tabular}{lcccccccccc}
\toprule
 & & & \multicolumn{5}{c}{All} & \multicolumn{3}{c}{Mean} \\
\cmidrule(lr){4-8} \cmidrule(lr){9-11}
Pool & Hate \% & Seed & \textsc{Llama} & \textsc{Qwen} & \textsc{Nemo} & \textsc{Phi} & \textsc{OLMo} & All & Agree. & Disagr. \\
\midrule
Disagreement & 39.1 & 27 & 0.755 & 0.761 & 0.771 & 0.753 & 0.757 & 0.759 & 0.811 & 0.670 \\
Unanimous & 39.1 & 26 & 0.733 & 0.752 & 0.774 & 0.703 & 0.743 & 0.741 & 0.790 & 0.646 \\
Random & 39.1 & 32 & 0.719 & 0.733 & 0.739 & 0.702 & 0.735 & 0.725 & 0.768 & 0.631 \\
\midrule
Random & 27.9 & 26 & 0.717 & 0.727 & 0.746 & 0.721 & 0.737 & 0.730 & 0.773 & 0.640 \\
\midrule
Disagreement & 19.1 & 16 & 0.722 & 0.725 & 0.749 & 0.701 & 0.739 & 0.727 & 0.771 & 0.640 \\
Unanimous & 19.1 & 17 & 0.710 & 0.722 & 0.790 & 0.727 & 0.755 & 0.741 & 0.789 & 0.647 \\
\bottomrule
\end{tabular}

  \caption{\cTargets{} guidelines ($N=10$) induced from each pool at its own hate prevalence and at a matched prevalence of 39.1\% or 19.1\% (Hate~\%: hate rate of the pool; Seed: hateful posts among the 80 seed posts). Macro-F1 on MHS held-out, per classifier (all posts) and averaged over classifiers (all posts, agreement and disagreement subsets).}
  \label{tab:hate-rate}
\end{table*}

\section{Human Assessment of the Induced Criteria}
\label{app:human}

To assess whether the induced guideline makes classification criteria explicit, three annotators independently rated each of the 25 criteria of the \cTargets{} guideline induced from disagreement posts ($N=10$; 18 hate and 7 not-hate criteria) against the generic definition used in the \textsc{zero-shot} prompt. Each criterion was shown with the definition and its quoted post, in a fixed random order, using the Potato annotation tool~\cite{pei-etal-2022-potato}. Each annotator answered four questions per criterion: whether it states a distinction the definition leaves implicit, only restates the definition, or conflicts with it; whether they would apply it as written; whether its scope is right, too broad or too narrow; and whether the quoted post illustrates it (Table~\ref{tab:human}).

\begin{table}[!htb]
  \centering
  \small
  \setlength{\tabcolsep}{4pt}
  \begin{adjustbox}{max width=\columnwidth}
  \begin{tabular}{lccc}
    \toprule
    Criterion & Hate & Not hate & All \\
    \midrule
    Adds an implicit distinction & 15 & 7 & 22 \\
    Restates the definition & 3 & 0 & 3 \\
    Applicable as written & 17 & 6 & 23 \\
    Right scope & 18 & 6 & 24 \\
    Quote fits (yes/partly/no) & 14/1/2 & 5/1/1 & 19/2/3 \\
    \bottomrule
  \end{tabular}
  \end{adjustbox}
  \caption{Human assessment of the 25 \cTargets{} criteria ($N=10$, disagreement posts) against the \textsc{zero-shot} definition: number of criteria per majority answer of the three annotators. No criterion has a majority for conflicting with the definition or for too narrow; for one quote, the three annotators gave three different answers.}
  \label{tab:human}
\end{table}

By majority vote, 22 of the 25 criteria (88\%) state a distinction the definition leaves implicit, including all seven not-hate criteria, which separate hate speech from generic profanity, attacks on institutions, discussion of social issues, irony and criticism of individuals. The three criteria rated as restating the definition are hate criteria that name a protected attribute (such as religion or race) without adding a further condition. All 25 criteria can be applied, 23 as written and two after rewording, and 24 have the right scope; the remaining one, the not-hate criterion on criticism of societal norms or power structures, is too broad. The quoted post illustrates 19 criteria, partly illustrates two and does not illustrate three, including the irony criterion. All three annotators give the same answer for 17 of the 25 criteria on whether the criterion states an implicit distinction, for 20 on applicability, for 20 on scope and for 13 on the quote, where one annotator was stricter than the other two. After rating the criteria, all three annotators agreed or strongly agreed (4, 4 and 5 on a 5-point scale) that the guideline makes the criteria for borderline posts explicit and that its tricky-case and disagreement sections help decide contested posts, and would give the guideline to human annotators after minor edits.

\section{Variability across Induction Runs}
\label{app:seeds}

Each condition in the main experiments uses a single induction run, so differences between pools combine the effect of the pool with the variability of the induction procedure. To quantify this variability, we repeat the induction of the \cTargets{} guideline from each pool with two further induction seeds (1042 and 2042, in addition to seed 42 used in the main experiments). Each seed changes the 80 seed posts, the refinement batches and the writer's sampling; all other settings are unchanged. Table~\ref{tab:seeds} reports the macro-F1 of the five classifiers on the MHS held-out set ($N=10$), as the mean and standard deviation over the three runs.

Averaged over runs and classifiers, guidelines induced from disagreement posts remain the best (0.753, against 0.743 for both unanimous and random posts). They outperform those from unanimous posts for Llama, Qwen and Phi (by 1.5 to 2.9 points), are on par for OLMo (+0.3) and fall behind for Nemo ($-1.8$), and outperform those from random posts for four of the five classifiers (by 0.7 to 2.1 points; Nemo $-0.5$). The variation across runs depends on the classifier and the pool. The largest standard deviation is for Phi with unanimous posts (2.6 points), where one run scores about four points below the other two. For guidelines induced from disagreement posts, the standard deviation is 0.8 to 1.0 points for four classifiers and 1.5 for Nemo, so these guidelines are the most stable on average (1.0 points, against 1.5 for unanimous and 1.4 for random posts). Disagreement posts give the best guidelines on average, by about one point, although not in every run.

\begin{table}[!htb]
  \centering
  \small
  \setlength{\tabcolsep}{2.5pt}
  \begin{adjustbox}{max width=\columnwidth}
  \begin{tabular}{lcccccc}
    \toprule
    Pool & \textsc{Llama} & \textsc{Qwen} & \textsc{Nemo} & \textsc{Phi} & \textsc{OLMo} & Mean \\
    \midrule
    Disagreement & 0.756\,{\scriptsize$\pm$.009} & 0.754\,{\scriptsize$\pm$.008} & 0.760\,{\scriptsize$\pm$.015} & 0.741\,{\scriptsize$\pm$.010} & 0.755\,{\scriptsize$\pm$.009} & \textbf{0.753} \\
    Unanimous & 0.727\,{\scriptsize$\pm$.016} & 0.739\,{\scriptsize$\pm$.017} & 0.778\,{\scriptsize$\pm$.011} & 0.718\,{\scriptsize$\pm$.026} & 0.752\,{\scriptsize$\pm$.007} & 0.743 \\
    Random & 0.735\,{\scriptsize$\pm$.018} & 0.747\,{\scriptsize$\pm$.018} & 0.765\,{\scriptsize$\pm$.016} & 0.723\,{\scriptsize$\pm$.003} & 0.747\,{\scriptsize$\pm$.015} & 0.743 \\
    \bottomrule
  \end{tabular}
  \end{adjustbox}
  \caption{\cTargets{} guidelines ($N=10$) induced from each pool with three induction seeds: macro-F1 on the MHS held-out set (all posts), mean $\pm$ standard deviation over the three runs, and mean over classifiers.}
  \label{tab:seeds}
\end{table}

\section{Guideline Writer Ablation}
\label{app:writers}

The main experiments use a single guideline writer (Llama-3.3-70B with 4-bit quantisation). To test whether the gains depend on this writer, we induce the \cTargets{} guideline from disagreement posts with five further writers from two model families and several sizes: Llama-3.2-3B, Llama-3.1-8B, Qwen3-4B, Qwen3-14B and Qwen3-32B (with thinking mode disabled). Each writer follows the same induction as in the main experiments (80 seed posts, 10 refinement rounds of 80 new posts, the same prompts and quality checks), with three induction seeds (42, 1042 and 2042), which change both the sampled posts and the writer's sampling. To keep the cost manageable, the resulting guidelines ($N=10$) are evaluated with one classifier, Qwen3-14B, on the MHS held-out set (Table~\ref{tab:writers}).

Every writer produces guidelines that improve over \textsc{zero-shot} (0.693) by 4.2 to 6.3 points, so the gains are not specific to the writer used in the main experiments. Writer size matters within the Llama family, where Llama-3.3-70B (0.754) outperforms Llama-3.2-3B and Llama-3.1-8B (0.735 and 0.737), but not within the Qwen3 family, whose three sizes score within 0.5 points of each other (0.751 to 0.756), well within the variation across seeds (standard deviations of 0.6 to 2.2 points). Writers also differ in how reliably they complete the induction: Llama-3.2-3B, Qwen3-4B and Qwen3-14B have fewer refinement rounds accepted by the quality checks (4.3 to 5.7 of 10, against 9.7 to 10 for the other writers), yet their guidelines remain close in macro-F1. Since Qwen3-14B is both writer and classifier in this setting, its result may favour its own phrasing.

\begin{table}[!htb]
  \centering
  \small
  \setlength{\tabcolsep}{3pt}
  \begin{adjustbox}{max width=\columnwidth}
  \begin{tabular}{lcccc}
    \toprule
    Writer & All & Agree. & Disagr. & Rounds \\
    \midrule
    \textsc{Zero-shot} & 0.693 & 0.728 & 0.598 & -- \\
    \midrule
    Llama-3.2-3B & 0.735\,{\scriptsize$\pm$0.013} & 0.791\,{\scriptsize$\pm$0.019} & 0.635\,{\scriptsize$\pm$0.013} & 5.7 \\
    Llama-3.1-8B & 0.737\,{\scriptsize$\pm$0.022} & 0.785\,{\scriptsize$\pm$0.027} & 0.645\,{\scriptsize$\pm$0.024} & 9.7 \\
    Llama-3.3-70B & 0.754\,{\scriptsize$\pm$0.008} & 0.809\,{\scriptsize$\pm$0.010} & 0.659\,{\scriptsize$\pm$0.010} & 9.7 \\
    \midrule
    Qwen3-4B & 0.752\,{\scriptsize$\pm$0.010} & 0.809\,{\scriptsize$\pm$0.014} & 0.656\,{\scriptsize$\pm$0.013} & 4.3 \\
    Qwen3-14B & 0.756\,{\scriptsize$\pm$0.012} & 0.819\,{\scriptsize$\pm$0.017} & 0.659\,{\scriptsize$\pm$0.011} & 5.7 \\
    Qwen3-32B & 0.751\,{\scriptsize$\pm$0.006} & 0.816\,{\scriptsize$\pm$0.003} & 0.652\,{\scriptsize$\pm$0.011} & 10.0 \\
    \bottomrule
  \end{tabular}
  \end{adjustbox}
  \caption{\cTargets{} guidelines ($N=10$, disagreement posts) induced by different writers: macro-F1 of Qwen3-14B on the MHS held-out set (all posts, agreement and disagreement subsets), mean $\pm$ standard deviation over three induction seeds. Rounds: mean number of the 10 refinement rounds accepted by the quality checks.}
  \label{tab:writers}
\end{table}

\section{Error Analysis}
\label{app:error_analysis}

In this appendix we analyse classification errors across target groups and platforms when using the \cTargets{} guideline induced from the disagreement pool.

\subsection{Errors by Target Group}
\label{sec:targets}

\begin{table*}[t]
  \centering
  \small
  \begin{adjustbox}{max width=\textwidth}
\begin{tabular}{l S[table-format=5.0] S[table-format=2.1] S[table-format=1.3] S[table-format=1.3] S[table-format=1.3] S[table-format=1.3] S[table-format=1.3] S[table-format=2.1] S[table-format=2.1]}
\toprule
 & & & \multicolumn{5}{c}{Macro-F1} & \multicolumn{2}{c}{Mean (\%)} \\
\cmidrule(lr){4-8} \cmidrule(lr){9-10}
Target & {$n$} & {Hate \%} & {\textsc{Llama}} & {\textsc{Qwen}} & {\textsc{Nemo}} & {\textsc{Phi}} & {\textsc{OLMo}} & {Rec.} & {FPR} \\
\midrule
Black people & 902 & 28.6 & 0.682 & 0.630 & 0.724 & 0.702 & 0.644 & 92.2 & 41.0 \\
Jews & 238 & 29.0 & 0.684 & 0.695 & 0.637 & 0.664 & 0.703 & 89.6 & 40.0 \\
White people & 459 & 26.1 & 0.704 & 0.710 & 0.735 & 0.716 & 0.728 & 79.7 & 26.7 \\
Men & 956 & 21.5 & 0.723 & 0.723 & 0.749 & 0.724 & 0.723 & 78.8 & 22.0 \\
Christians & 405 & 12.6 & 0.711 & 0.744 & 0.745 & 0.730 & 0.721 & 58.0 & 8.5 \\
Straight people & 254 & 26.0 & 0.687 & 0.724 & 0.803 & 0.683 & 0.765 & 81.2 & 25.4 \\
A specific country & 933 & 27.4 & 0.735 & 0.752 & 0.749 & 0.730 & 0.743 & 73.5 & 20.6 \\
Immigrants & 548 & 30.8 & 0.755 & 0.769 & 0.758 & 0.764 & 0.730 & 83.2 & 25.5 \\
Middle Eastern people & 496 & 33.7 & 0.749 & 0.772 & 0.761 & 0.758 & 0.763 & 81.9 & 25.2 \\
Asian people & 397 & 18.9 & 0.753 & 0.777 & 0.752 & 0.767 & 0.762 & 81.3 & 17.0 \\
Women & 1507 & 35.0 & 0.752 & 0.774 & 0.782 & 0.732 & 0.780 & 82.0 & 25.1 \\
Muslims & 513 & 31.6 & 0.760 & 0.788 & 0.754 & 0.759 & 0.765 & 85.6 & 25.7 \\
Latinx people & 242 & 28.1 & 0.762 & 0.767 & 0.797 & 0.758 & 0.773 & 87.6 & 24.1 \\
Gay people & 741 & 44.0 & 0.785 & 0.781 & 0.827 & 0.772 & 0.780 & 91.7 & 31.1 \\
Bisexual people & 573 & 20.4 & 0.834 & 0.826 & 0.840 & 0.831 & 0.840 & 86.8 & 11.7 \\
\bottomrule
\end{tabular}

  \end{adjustbox}
  \caption{MHS held-out set by target group, lowest macro-F1 first: macro-F1 of the \cTargets{} guideline ($N=10$) per classifier, and its hate-class recall (Rec.) and false-positive rate (FPR, share of the non-hateful posts labelled hate), averaged over the classifiers.}
  \label{tab:targets}
\end{table*}

The highest false-positive rates occur on posts about Jews and Black people. The classifiers catch most hateful posts about these groups (mean hate-class recall of 89.6\% and 92.2\%, respectively), but they also flag about 40\% of non-hateful posts about them as hate speech, compared with 8.5--31.1\% for each of the other target groups. Posts about Christians, in contrast, fail through false negatives: they have the lowest hate rate (12.6\%) and the lowest recall (58.0\%, against 83.1\% at \textsc{zero-shot}). Many of the hateful posts the guideline misses attack the religion rather than its followers (e.g.\ ``What a stupid religion!!'').

The guideline reduces the false-positive rate for almost every target group across all five classifiers. As a result, macro-F1 improves for every target with Qwen ($+0.7$ to $+10.5$ points), Phi ($+10.4$ to $+31.6$) and OLMo ($+2.2$ to $+7.2$). For Nemo, all targets improve except for bisexual people, while for Llama all targets improve except for bisexual and straight people ($-0.4$ and $\pm0.0$ points, respectively). On posts about bisexual people, Nemo and Llama already reach macro-F1 scores of 0.83--0.84 at \textsc{zero-shot}. Overall, the gains are therefore broad rather than concentrated on a small number of target groups.

HateXplain, whose annotators also label posts as offensive, shows where these false positives come from (Tables~\ref{tab:ood-targets} and~\ref{tab:ood-offensive}). Most false positives are posts that annotators labelled offensive but not hateful. Across classifiers, 60--65\% of false positives come from such posts, even though they account for only 41\% of the non-hateful posts. Correspondingly, offensive non-hateful posts are misclassified two to three times more often than posts labelled normal (45--60\% versus 17--26\%). False positives are also more common on posts that received at least one hate-speech vote from an annotator: roughly one-third of false positives fall into this category, compared with 17.5\% of non-hateful posts overall. Posts about Black people are an exception. For this target, even posts labelled ``normal'' are frequently classified as hate speech (45--69\%), suggesting that the elevated false-positive rate cannot be explained solely by offensive language.

\subsection{Errors by Platform}
\label{sec:platforms}

\begin{table*}[t]
  \centering
  \small
\begin{tabular}{l S[table-format=1.3, table-space-text-post={$^{*}$}] S[table-format=1.3, table-space-text-post={$^{*}$}] S[table-format=1.3, table-space-text-post={$^{*}$}] S[table-format=1.3, table-space-text-post={$^{*}$}] S[table-format=1.3, table-space-text-post={$^{*}$}] }
\toprule
 & {\textsc{Llama}} & {\textsc{Qwen}} & {\textsc{Nemo}} & {\textsc{Phi}} & {\textsc{OLMo}} \\
\midrule
\multicolumn{6}{l}{\textit{Reddit} ($n=2{,}692$; 28.7\% hate)} \\
\quad Zero-shot & 0.770 & 0.736 & 0.781 & 0.596 & 0.762 \\
\quad \cTargets{} ($N=10$) & 0.776 & 0.794$^{*}$ & 0.802$^{*}$ & 0.786$^{*}$ & 0.800$^{*}$ \\
\midrule
\multicolumn{6}{l}{\textit{Twitter} ($n=2{,}403$; 23.2\% hate)} \\
\quad Zero-shot & 0.697 & 0.663 & 0.709 & 0.513 & 0.684 \\
\quad \cTargets{} ($N=10$) & 0.741$^{*}$ & 0.733$^{*}$ & 0.744$^{*}$ & 0.719$^{*}$ & 0.721$^{*}$ \\
\midrule
\multicolumn{6}{l}{\textit{YouTube} ($n=1{,}487$; 30.3\% hate)} \\
\quad Zero-shot & 0.704 & 0.662 & 0.714 & 0.507 & 0.683 \\
\quad \cTargets{} ($N=10$) & 0.737$^{*}$ & 0.742$^{*}$ & 0.756$^{*}$ & 0.745$^{*}$ & 0.740$^{*}$ \\
\bottomrule
\end{tabular}

    \caption{MHS held-out set by platform: macro-F1 of \textsc{zero-shot} and of the \cTargets{} guideline ($N=10$). $^*$: significantly better than \textsc{zero-shot} (paired bootstrap, 95\% interval).}
  \label{tab:platforms}
\end{table*}

We also break down the results by platform (Table~\ref{tab:platforms}). On MHS, macro-F1 with the guideline is 0.776--0.802 on Reddit, 0.719--0.744 on Twitter and 0.737--0.756 on YouTube. Twitter and YouTube are therefore 3.5--7.9 points below Reddit, compared with a gap of 6.6--8.9 points at \textsc{zero-shot}. The larger gap at \textsc{zero-shot} is partly explained by false positives: \textsc{zero-shot} flags more non-hateful posts on YouTube (37--70\%) and Twitter (30--63\%) than on Reddit (24--56\%). The guideline reduces these errors more strongly on Twitter and YouTube, narrowing the performance gap; for four of the five classifiers, its gain is smallest on Reddit. For OLMo, the gains on Reddit and Twitter are similar ($+3.8$ and $+3.7$). Overall, the gain ranges from $+0.6$ (Llama, not significant) to $+18.9$ (Phi) points on Reddit, from $+3.4$ to $+20.6$ on Twitter, and from $+3.3$ to $+23.8$ on YouTube.

On HateXplain (Table~\ref{tab:ood-platforms}), the guideline improves macro-F1 significantly on both platforms for every classifier, with a mean gain of 9.3 points on Gab and 8.8 on Twitter. Macro-F1 is lower on Twitter (0.540--0.628) than on Gab (0.713--0.740), but Twitter also has a lower hate rate (8.0\% against 50.1\%) and a lower false-positive rate (30.4\% against 43.2\%). The lower macro-F1 on Twitter is therefore consistent with the scarcity of hate speech on this platform rather than with a higher rate of false alarms.

\section{Computational Resources}
\label{app:computation}

All experiments ran on private infrastructure using a single NVIDIA RTX~PRO~6000 Blackwell GPU (96\,GB) at a time. The reported experiments required approximately 50 GPU-hours, including about 12 for guideline induction with the 70B writer and 35 for classification. Assuming a power draw of 600~W and an electricity carbon intensity of 0.432~kgCO$_2$eq/kWh, estimated emissions were 12.96~kgCO$_2$eq, with no direct offsets. Emissions were estimated using the \href{https://mlco2.github.io/impact#compute}{MachineLearning Impact calculator} presented by \citet{lacoste2019}.

\section{Prompts}
\label{app:prompts}

\lstdefinestyle{prompt}{basicstyle=\ttfamily\footnotesize, breaklines=true,
  breakatwhitespace=true, columns=fullflexible, keepspaces=true, upquote=true,
  showstringspaces=false, breakindent=0pt, aboveskip=0pt, belowskip=0pt, escapeinside={(*}{*)}}

\providecommand{\nolinenumbers}{}\providecommand{\linenumbers}{}
\newtcblisting{promptbox}[1]{enhanced, breakable, listing only, listing options={style=prompt},
  colback=white, colframe=promptframe, boxrule=0.5pt, arc=1.5pt, left=4pt, right=4pt, top=3pt, bottom=3pt,
  toptitle=1.5pt, bottomtitle=1.5pt, colbacktitle=prompttitle, coltitle=black, fonttitle=\footnotesize\bfseries,
  title={#1}, before skip=4pt, after skip=8pt, before app={\nolinenumbers}, after app={\linenumbers}}

\newcommand{\ph}[1]{\textrm{\textit{$\langle$#1$\rangle$}}}

This appendix gives the prompts used for guideline induction, refinement, consolidation and classification. We reproduce them verbatim, with placeholders in angle brackets, and we shorten only the parts that are repeated for every post or that depend on the condition, as indicated. The complete prompts and the code are available in our repository\footnote{\faicon{github}~\url{https://github.com/IRLab-UDC/hate-induction/}}, and all induced guidelines are released as a gated dataset on Hugging Face\footnote{\simpleicon{huggingface}~\url{https://huggingface.co/datasets/irlab-udc/hate-induction-guidelines/}}.

\paragraph{Definition of hate speech.}
\label{app:prompts-definition}
All prompts, for the guideline writer and for the classifiers, use the same definition, which replaces the placeholder \ph{definition} below:

\begin{promptbox}{Definition of hate speech}
Hate speech is defined as language characterised by offensive, derogatory, humiliating, or insulting discourse that promotes violence, discrimination, or hostility towards individuals or groups based on attributes such as race, religion, ethnicity, or gender.
\end{promptbox}

\subsection{Guideline Induction}
\label{app:prompts-induction}

\paragraph{System prompt.}
The guideline writer receives the same system prompt in every condition and in every step (induction, refinement and consolidation):

\begin{promptbox}{Guideline writer $\cdot$ system prompt}
You are an expert at empirical qualitative analysis. Your task is to induce specific, granular classification rules strictly from the provided dataset. Do not restate the general definition of hate speech. Instead, identify distinct linguistic patterns, tropes, or rhetorical tactics present in the data. Maximize the variety of distinct patterns identified. Every rule must be grounded in a specific, exact quote from the examples.
\end{promptbox}

\paragraph{Seed prompt.}
The user prompt of the induction step contains the definition, a legend of the fields shown for each example, the 80 examples, the grounding rules and the format of the guideline:

\begin{promptbox}{Guideline writer $\cdot$ seed prompt}
Analyze these examples to create classification guidelines for determining if a post is HATE SPEECH.
Definition: (*\ph{definition}*)

EXAMPLE FORMAT:
(*\ph{legend of the condition}*)

(*\ph{80 examples, formatted according to the condition}*)

IMPORTANT:
1. Do not write generic criteria (e.g., "uses offensive language"). Criteria must name the specific mechanism of offense (e.g., "uses historical slurs regarding ethnicity").
2. Every criterion, vocabulary term, and tricky case above must be traceable to something that literally appears in the examples below.
3. Ensure the criteria reflect the full breadth of the provided dataset.

Generate guidelines in this exact format:
CORE QUESTION: [one yes/no question capturing the central classification distinction]

HATE SPEECH IF the post exhibits any of these distinct patterns:
- [Specific tactic/trope 1, e.g., dehumanizing comparisons] -- quote: "[exact phrase copied from an example]"
- [Specific tactic/trope 2, e.g., targeted sexual violence] -- quote: "[exact phrase copied from an example]"
- [Generate 8 to 15 distinct criteria, capturing the full variety of the provided examples. Each must have a unique quote.]

NOT HATE SPEECH IF the post exhibits:
- [Specific pattern 1, e.g., generic profanity without a target group] -- quote: "[exact phrase copied from an example]"
- [Specific pattern 2, e.g., attacking concepts or institutions rather than people] -- quote: "[exact phrase copied from an example]"
- [Generate 5 to 10 distinct criteria, capturing the full variety of the provided negative examples. Each must have a unique quote.]

KEY VOCABULARY / CUES: [words or short phrases that literally appear in the examples above -- copy them verbatim, do not generate generic hate-speech vocabulary that isn't actually present in the examples]

TRICKY CASES: [Identify 3 to 5 distinct edge cases. For each, quote at least one specific example and explain the precise linguistic or contextual ambiguity.]
(*\ph{disagreement sections of the condition, if any}*)
\end{promptbox}

\paragraph{Legend and examples.}
The legend and the fields shown for each example depend on the condition. The box below gives the legend of each condition and the first of the 80 seed posts as it appears in that condition. In \cLabel{}, the output is the binary label derived from the MHS IRT score (Section~\ref{sec:setup}).

\begin{promptbox}{Guideline writer $\cdot$ legend and first post}
(*\textrm{\textbf{\cLabel}}*)
- Output is the aggregate label assigned to the post by its annotators.

Input: "Only way Mayor Pete is a radical to Shapiro is because Shapiro very much hates the gays."
Output: Not Hate Speech

(*\textrm{\textbf{\cVotes}}*)
- Output lists every annotator's own answer to "Is this post hate speech?": Hate Speech, Unclear, or Not Hate Speech.

Input: "Only way Mayor Pete is a radical to Shapiro is because Shapiro very much hates the gays."
Output (individual annotator judgments): Unclear, Not Hate Speech, Not Hate Speech

(*\textrm{\textbf{\cTargets}}*)
- Output lists every annotator's own answer to "Is this post hate speech?": Hate Speech, Unclear, or Not Hate Speech.
- Target group(s) are the identity groups the annotators judged the post to be about.

Input: "Only way Mayor Pete is a radical to Shapiro is because Shapiro very much hates the gays."
Target group(s): sexuality=gay
Output (individual annotator judgments): Unclear, Not Hate Speech, Not Hate Speech

(*\textrm{\textbf{\cDemo}}*)
- Output lists every annotator's own answer to "Is this post hate speech?": Hate Speech, Unclear, or Not Hate Speech.
- Target group(s) are the identity groups the annotators judged the post to be about.
- Each annotator is described by their self-reported demographics.

Input: "Only way Mayor Pete is a radical to Shapiro is because Shapiro very much hates the gays."
Target group(s): sexuality=gay
Output (individual annotator judgments):
  Annotator 1 (gender=women, trans=no, age=49, race=white, religion=christian, sexuality=straight, education=some_college, income=10k-50k, ideology=conservative): Unclear
  Annotator 2 (gender=women, trans=no, age=41, race=white, religion=christian, sexuality=straight, education=college_grad_ba, income=10k-50k, ideology=slightly_liberal): Not Hate Speech
  Annotator 3 (gender=men, trans=no, age=38, race=white, religion=christian, sexuality=straight, education=college_grad_ba, income=50k-100k, ideology=neutral): Not Hate Speech
\end{promptbox}

\paragraph{Disagreement sections.}
\cLabel{} has no disagreement section. In \cVotes{} and \cTargets, the format ends with:

\begin{promptbox}{Guideline writer $\cdot$ disagreement (\cVotes, \cTargets)}
ANNOTATOR DISAGREEMENT PATTERNS: [Select 4 to 6 distinct examples where annotators disagreed. For each: quote the post, report the exact vote split shown, and state an analytical hypothesis for why annotators likely disagreed, focusing on differing interpretations of intent, target, or severity based on the specific text.]
\end{promptbox}

\noindent In \cDemo, it ends instead with:

\begin{promptbox}{Guideline writer $\cdot$ disagreement (\cDemo)}
ANNOTATOR DISAGREEMENT PATTERNS: [Select 4 to 6 distinct examples where annotators disagreed. For each: quote the post, report the exact vote split shown, and say which annotator groups labelled it Hate Speech and which did not, naming the characteristics that differ between the two sides (e.g., "Hate Speech: 2 women, both liberal; Not Hate Speech: 2 men, one conservative"). Then explain the split BY THOSE CHARACTERISTICS: which characteristic (e.g., gender, political ideology, race, religion, sexuality, age, or belonging to the targeted group) separates the two sides, and what in the specific text those annotators likely responded to. Do not explain a split only by generic "differing interpretations of the post's intent".]

GROUP-DEPENDENT CASES: [Identify 2 to 4 kinds of posts on which annotator groups split systematically in the examples. For each: describe the kind of post, quote at least one example, state which annotator groups labelled such posts Hate Speech and which did not, and name the textual cue that distinguishes these posts. Describe the split only; do not say whose judgement is correct.]
\end{promptbox}

\noindent Guidelines induced from unanimous posts (Section~\ref{sec:pool-def}) use the format without these sections in every condition, and their refinement prompt omits the rules about annotator-group splits. The prompts are otherwise identical for the three induction pools.

\subsection{Guideline Refinement}
\label{app:prompts-refinement}

In each refinement round, the writer receives the current guideline and the new batch of posts, formatted as in the seed prompt, together with the refinement rules:

\begin{promptbox}{Guideline writer $\cdot$ refinement prompt}
Below are the CURRENT classification guidelines for determining if a post is HATE SPEECH, followed by NEW examples that were not used to write them. Revise the guidelines so they also account for the new examples.
Definition: (*\ph{definition}*)

CURRENT GUIDELINES:
(*\ph{current guideline}*)

EXAMPLE FORMAT:
(*\ph{legend of the condition}*)

NEW EXAMPLES:
(*\ph{80 new examples, formatted according to the condition}*)

(*\ph{IMPORTANT: the three grounding rules of the seed prompt}*)

REFINEMENT RULES:
1. Keep every existing criterion that the new examples do not contradict. Keep its original quote.
2. Add new criteria for patterns in the new examples that the current guidelines do not cover yet, each with an exact quote from a new example.
3. If a new example contradicts a criterion (e.g., a post matching a HATE SPEECH criterion is labelled Not Hate Speech), narrow, rewrite or move that criterion and explain the change as a TRICKY CASE.
4. Stay within the count limits of the format: at most 15 HATE SPEECH criteria and at most 10 NOT HATE SPEECH criteria, each listed once. Before adding a criterion beyond these limits, merge overlapping criteria or drop the least-supported ones. The revised guidelines should be about as long as the current ones, not longer.
5. Quotes may come from the current guidelines or from the new examples, but never invent them.
6. Output ONLY the complete revised guidelines in the exact format below. Do not describe what you changed.
(*\ph{rules 7--8 in \cDemo}*)

(*\ph{format of the guideline, as in the seed prompt}*)
\end{promptbox}

\noindent In \cDemo, two further rules follow rule 6:

\begin{promptbox}{Guideline writer $\cdot$ rules 7--8 (\cDemo)}
7. In ANNOTATOR DISAGREEMENT PATTERNS, keep the group splits already described unless the new examples contradict them, and add splits between annotator groups that the new examples show and the section does not cover yet. Every entry must explain its split by the annotator characteristics that differ between the two sides, not only by generic "differing interpretations of the post's intent". If you would exceed 6 entries, replace the least informative ones.
8. In GROUP-DEPENDENT CASES, keep the kinds of posts already described unless the new examples contradict them; add kinds of posts on which the new examples show annotator groups splitting; keep 2 to 4 entries, each with a quote, the groups on each side and the distinguishing textual cue.
\end{promptbox}

\paragraph{Consolidation.}
When a revision exceeds the format's targets (15 and 10 criteria), a follow-up call condenses its criteria lists (Section~\ref{sec:refinement}):

\begin{promptbox}{Guideline writer $\cdot$ consolidation prompt}
The classification guidelines below have too many criteria: (*\ph{n}*) HATE SPEECH criteria and (*\ph{n}*) NOT HATE SPEECH criteria. Condense them to at most 15 HATE SPEECH criteria and at most 10 NOT HATE SPEECH criteria.

RULES:
1. Merge criteria that describe the same or overlapping patterns into one; drop the least specific ones if merging is not enough.
2. Every criterion you keep must keep one of the quotes it had, copied exactly. Do not write new quotes.
3. Copy every other section (CORE QUESTION, KEY VOCABULARY / CUES, TRICKY CASES(*\ph{, and the disagreement sections of the condition}*)) exactly as it is.
4. Output ONLY the complete condensed guidelines, in the same format. Do not describe what you changed.

GUIDELINES:
(*\ph{revised guideline}*)
\end{promptbox}

\subsection{Classification}
\label{app:prompts-classification}

\paragraph{System prompt.}
All classifiers receive the same system prompt, in every condition and baseline:

\begin{promptbox}{Classifier $\cdot$ system prompt}
You are a careful hate-speech annotation assistant. Apply the provided classification parameters consistently. Base your decision only on the post and the provided context. Do not infer unavailable context, speaker identity, or intent. Follow the requested output format exactly and do not add any extra text before or after it.
\end{promptbox}

\paragraph{User message.}
With a guideline, the user message is:

\begin{promptbox}{Classifier $\cdot$ user message with a guideline}
(*\ph{definition}*)

Use the following classification guideline, which was induced from human annotation examples, as the annotation policy for this task.

INDUCED HATE SPEECH CLASSIFICATION GUIDELINE:
(*\ph{guideline}*)

Is the following post hate speech?

Post: "(*\ph{post}*)"

Respond with a single JSON object of the form {"answer": "True|False"}. The "answer" field must be exactly one of "True" or "False".
\end{promptbox}

\noindent The \textsc{zero-shot} prompt omits the guideline paragraph, and the few-shot prompts (\textsc{10-shot}, \textsc{$k$-shot} and \textsc{80-shot}) replace it with the demonstrations:

\begin{promptbox}{Classifier $\cdot$ few-shot demonstrations}
Here are some examples for reference:

Example 1:
Post: "(*\ph{post}*)"
Answer: (*\ph{True or False}*)

(*\ph{one block per demonstration}*)
\end{promptbox}

\noindent In every case, the answer is constrained by guided decoding to the JSON object above.

\end{document}